%% file: main.tex
\documentclass[10pt]{article}
\usepackage[preprint]{tmlr}
\renewcommand{\headrulewidth}{0pt}
\usepackage{amsmath, amssymb, booktabs, longtable, array, graphicx, hyperref, url, placeins}
\title{Fine-Tuned or Just Prompted? Pitfalls in Evaluating\\ Reasoning Compression for Small Language Models}
\author{\name Jiayi Chen \email jc2693@njit.edu \\
\addr Department of Computer Science\\
New Jersey Institute of Technology
\AND
\name Guiling Wang \email guiling.wang@njit.edu \\
\addr Department of Computer Science\\
New Jersey Institute of Technology}

\def\month{MM}
\def\year{YYYY}
\def\openreview{\url{https://openreview.net/forum?id=XXXX}}
\begin{document}
\maketitle

\begin{abstract}
Does fine-tuning a small language model on shortened reasoning beat simply prompting the released model to be brief? We fine-tuned Phi-4-mini-reasoning, Qwen3.5-2B and SmolLM3-3B on 6,000 examples with either their original reasoning or a compressed rewrite, and compared them with the \emph{untouched} models on 4,462 held-out questions under a plan recorded in advance. Under that plan it did not: models trained on the rewrite used fewer tokens per correct answer than models trained on the original reasoning, but no fine-tuned model qualified to replace the untouched model prompted to be concise. The larger lesson is how easily this comparison is mismeasured.
\emph{Grader bias:} a rule-based grader wrongly rejected up to 25\% of one untouched model's answers and almost none of the fine-tuned models' answers, which favours training.
\emph{Shared decode seeds:} passing one seed value with every request shifted whole result sets by more than their confidence intervals.
\emph{Blocked training order:} ordering the training examples by source changed the answer length of two of the three models trained on the original reasoning, and with it the size of the token saving.
After correcting for all three pitfalls, every pre-specified result still pointed the same way, but the sizes of several effects changed substantially. We recommend validating the grader against human labels, drawing an independent seed for each request, and shuffling the training order.
\end{abstract}

\section{Introduction}
Training small language models on shortened reasoning is an active route to cheaper inference \citep{xia2025tokenskip, sang2026crisp, griot2026compressdistill, lyu2026condition}. The usual evaluation compares a model trained on short targets with one trained on full targets. A practitioner has a third option that costs nothing: skip training and prompt the released, \emph{untouched} model to be brief. Whether training beats that option is the question a practitioner actually faces, and it is rarely the one measured. It is also the harder question to measure. Two trained models differ only in their targets. A trained and an untouched model differ in much more: in the format of their answers, in how they are decoded, and in everything the training run did besides changing the targets. Each difference is a place where a measurement can favour one side.

\begin{figure}[t]
\centering
\includegraphics[width=\textwidth]{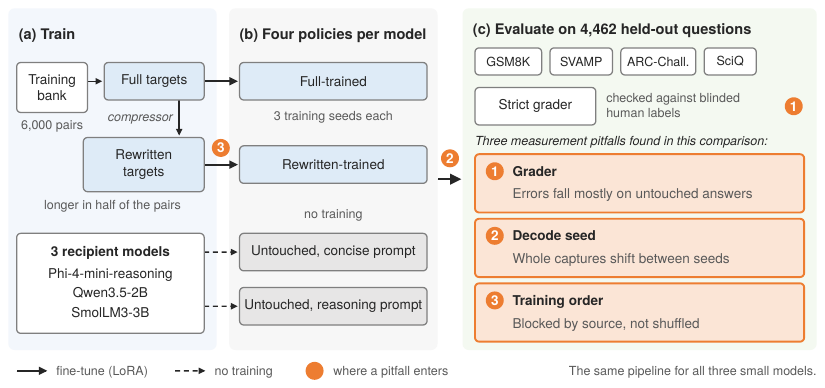}
\caption{Study overview. Left: how the four policies of each model are built. Right: the three measurement pitfalls of Sections~\ref{sec:grader}--\ref{sec:order}; the numbered markers show where each enters the pipeline (1: grading; 2: generation, where one decode seed is shared by every request; 3: fine-tuning, where the example order is blocked by source).}\label{fig:overview}
\end{figure}

\textbf{The study.} We set out to answer the question for three small models (Figure~\ref{fig:overview}). Each was fine-tuned on 6,000 question--answer pairs, once with the original reasoning (\emph{full}) and once with a version rewritten by a compressor model (\emph{rewritten}), and compared with the untouched model on 4,462 held-out questions. We fixed three hypotheses per model (Table~\ref{tab:defs}) in a plan whose hash we recorded before any held-out response existed. \textbf{The planned answer.} The plan gave the same verdicts for all three models (Section~\ref{sec:results}). Training on rewritten targets was cheaper per correct answer than training on full targets. No rewritten-trained model qualified to replace the concise-prompted untouched model. Training on full targets lowered accuracy. Had we stopped there, this would be a short negative result. We instead asked how far each number could be trusted, and three checks changed what the numbers mean. The first was part of the plan; the other two were added afterwards, and we mark such analyses as post hoc throughout.

\textbf{First check: is the grader fair to both sides?} The plan included a comparison of our rule-based grader, the standard kind for these benchmarks, with blinded human labels, and it failed for one model. The grader wrongly rejected up to 24.5\% of untouched SmolLM3's concise answers and almost none of the trained models' answers, because the untouched model often gave a correct answer in a format the rules did not expect (Section~\ref{sec:grader}). The error has a direction: it favours training. Under a corrected grader the trained model's apparent science gain over that comparator falls from 50 points to under 3. \textbf{Second check: does the result survive another decode seed?} We regenerated every run at two more seeds. Whole result sets moved by far more than their confidence intervals: SmolLM3's cost ratio of rewritten to full training was 0.74, 0.94 and 0.66 at the three seeds, against an interval half-width of at most 0.03 (Section~\ref{sec:seed}). The cause was a common default. Our code passed one seed value with every request, so all responses of a run moved together. Drawing a seed per request removed most of the shift. \textbf{Third check: what else did training change?} The training examples were ordered by source, with science last, so any difference between a trained and an untouched model could come from the order and not from the targets. Retraining in a shuffled order left the arithmetic loss of the rewritten-trained models in place, but made the full-trained models of two of the three models write much longer answers (Section~\ref{sec:order}). For Phi the cost ratio at one training seed fell from 0.79 to 0.30. The saving attributed to rewritten targets therefore depends on the order in which the comparator was trained. \textbf{What survives.} All three planned results still point the same way when we change the decode seed, correct the grader or shuffle the training order. The sizes of the effects do not stay the same. One comparison can therefore report a correct direction and a size that an equally defensible pipeline would not reproduce.

\textbf{Contributions.} We compare fine-tuning with prompting for three small language models under hypotheses and a decision rule fixed in advance, and find that no fine-tuned model qualified to replace the prompted, untouched model. We then show three ways in which this comparison is mismeasured, measure each, and test a remedy:
\begin{enumerate}\setlength{\itemsep}{0pt}
\item \emph{Grader bias} (Section~\ref{sec:grader}). Against 652 blinded labels from two raters, a rule-based grader wrongly rejected up to 24.5\% of one untouched model's answers and almost none of the trained models' answers. The corrected grader agreed with 97.5\% of 200 further blind labels. We release the labels and every grader's decision on every response.
\item \emph{Shared decode seeds} (Section~\ref{sec:seed}). Passing one seed value with every request moved whole result sets by more than their confidence intervals. Drawing a seed per request cut the range of accuracy across runs from as much as 12.2 points to at most 1.7.
\item \emph{Blocked training order} (Section~\ref{sec:order}). Training examples ordered by source confound what the targets did with what the order did. Shuffling them left the arithmetic loss of the rewritten-trained models in place but lengthened the answers of two of the three full-trained models at all three training seeds, so the size of the token saving depends on the order.
\end{enumerate}

\textbf{What we do not claim.} We make no claim about larger or other models, target banks, recipes, training orders, samplers or compression methods. The treatment is a rewrite, not a length intervention: the rewritten target is longer in about half of the pairs (Section~\ref{sec:limits}).

\section{Setup}\label{sec:setup}
Table~\ref{tab:defs} defines the measured quantities and hypotheses used throughout; further terms are in Table~\ref{tab:glossary}.
\input{tables/definitions.tex}

\paragraph{Models and targets.} The models are Phi-4-mini-reasoning \citep{xu2025phi4minireasoning}, Qwen3.5-2B \citep{qwen2026qwen35, qwen2026qwen35model} and SmolLM3-3B \citep{smollm3} (Phi, Qwen and SmolLM3), open-weight reasoning models that we trained and served on one consumer GPU. The training bank has 6,000 pairs: 2,450 from GSM8K \citep{cobbe2021gsm8k}, 2,450 from MATH \citep{hendrycks2021math} and 1,100 from ARC-Challenge \citep{clark2018arc}, all from training splits. The full targets for GSM8K and MATH are the short rationales published with the datasets (the GSM8K ones keep calculator annotations such as \texttt{<{}<100-20=80>{}>80}); for ARC-Challenge, 666 are reasoning traces from Qwen3.5-4B and 434 are a one-line template. A Qwen3.5-4B \emph{compressor} rewrote each full target given the question and the final answer. Measured in SmolLM3 tokens, the median rewritten-to-full ratio is 0.93 for GSM8K, 1.22 for MATH and 0.31 for ARC-Challenge (Appendix~\ref{app:lengths}); the rewrite lengthens the 434 templates, and some targets in both banks are truncated or defective (Appendix~\ref{app:training}).

\paragraph{Training.} Each model is trained with rank-32 LoRA \citep{hu2022lora} on a 4-bit base, as in QLoRA \citep{dettmers2023qlora}, at a peak learning rate of $2\cdot10^{-5}$: the \emph{pre-specified recipe}. Three training seeds per model and bank give three trained adapters (\emph{artifacts}); the seed sets only the adapter initialization and dropout. Under the primary allocation, extra passes give the rewritten bank 1,156 to 1,182 updates and the full bank 793 or 794; a fixed-example allocation with 750 updates each is a robustness check (Table~\ref{tab:glossary}). We use final checkpoints.

\paragraph{Policies and decoding.} Each model has four \emph{policies}: full-trained and rewritten-trained (each averaged over its three artifacts) and the untouched model with a concise or a reasoning prompt (one generic prompt each, Appendix~\ref{app:prompts}). Trained Qwen and SmolLM3 answer with thinking ON, the format of their targets; their untouched controls run with thinking OFF, the cheap configuration a practitioner would compare with (thinking-ON controls are in Section~\ref{sec:robust}). Phi has no thinking switch. All policies share one \emph{common sampler} (temperature 1, top-$p$ 0.95, top-$k$ 20, presence penalty 1.5: Qwen3.5's documented thinking-mode setting), so decoding is identical across the comparison; each model's own recommended sampler is a robustness check (Section~\ref{sec:robust}). Responses are capped at 4,096 new tokens (at most 3.6\% are capped per policy). A \emph{run} is one policy's responses to all questions at one decode seed; the pre-specified runs use seed 17.

\paragraph{Evaluation.} The 4,462 held-out questions are the test splits of GSM8K (1,317), ARC-Challenge (1,163) and SciQ \citep{welbl2017sciq} (982), and SVAMP \citep{patel2021svamp} (1,000), screened for overlap with the training bank. GSM8K and SVAMP form the \emph{arithmetic} domain, ARC-Challenge and SciQ the \emph{science} (multiple-choice) domain. The primary grader, \emph{strict}, is a rule-based program that extracts the final answer and compares it with the reference (rules: Appendix~\ref{app:graderrules}). A second rule-based grader, which credits only an answer on the last line, serves as a contrast. Strict was chosen on a separate 256-question development panel (Appendix~\ref{app:panel}). Before the confirmatory analysis an author labeled a blinded, stratified sample of 246 held-out responses; a correct label means that the committed final answer matches the reference, whatever its format.

\paragraph{The pre-specified plan and inference.}\label{sec:inference} Before any held-out generation we fixed the question lists, prompts, models, analysis code and labeling protocol in one bundle and recorded its hash, two minutes before the first held-out run started (Appendix~\ref{app:prereg}). The record is held by the authors; it is not a public registry entry, so a reader cannot verify its timing. We call the plan and its verdicts \emph{pre-specified}.

Each hypothesis has a SUPPORT and a FAIL direction (INCONCLUSIVE if neither is confirmed), giving 18 claims over three models, tested with Holm's procedure at $\alpha=0.05$ \citep{holm1979} using a paired bootstrap over questions ($B=10{,}000$) with the artifacts and decode seed fixed. The plan also contained a second family based on human-calibrated acceptance and a trigger: if strict's error on an untouched group exceeded 0.07, that family's H2 and H3 would become co-primary. The trigger fired for SmolLM3. We report that family in full but read it as a sensitivity analysis, because its calibration cells proved too small for reliable intervals (Section~\ref{sec:grader}); this is a deviation from the plan (Appendix~\ref{app:prereg}).

\emph{Verdicts and p-values appear only for these two pre-specified families at decode seed 17.} Every other analysis is post hoc: each was specified in a written amendment frozen before its outputs existed (Appendix~\ref{app:prereg}, Table~\ref{tab:amendments}) and is reported as an estimate with a 95\% paired-bootstrap interval, without a verdict.

\section{Pre-specified results}\label{sec:results}
\input{tables/confirmatory.tex}
Table~\ref{tab:heldout} gives the pre-specified estimates at decode seed 17 under strict, their values at two further seeds (Section~\ref{sec:seed}), and the same quantities under a corrected, composite grader (Section~\ref{sec:grader}). All 36 claims with p-values are in Table~\ref{tab:claims}; acceptance and tokens per policy are in Table~\ref{tab:permodel}.

\paragraph{Verdicts.} H1 is SUPPORT, H2 is FAIL and H3 is SUPPORT in all three models. The human-calibrated family agrees except that Phi's H2 is INCONCLUSIVE (calibrated $D_a=-6.4$\,pp [$-9.6$, $-1.6$]). At the two decode seeds added later (101 and 202), $R_1$ stays below 1, $D_a$ below $-2$\,pp and $D_3$ above zero in every model, under strict and under the composite grader; Qwen's $C$ straddles 0.8.

\paragraph{H1: cheaper than full-target training, by an unstable amount.} The rewritten-trained model costs fewer tokens per correct answer than the full-trained model in every model and at every seed. We do not quote a size: $R_1$ moves with the decode seed (Section~\ref{sec:seed}), with the training seed for Phi (0.793, 0.658, 0.440), with the training order (Section~\ref{sec:orderdiag}), with the full-target checkpoint and with the token statistic (Section~\ref{sec:robust}). Part of the saving is lower accuracy of the full-trained comparator: for Phi, the accuracy ratio of the two trained models is 1.22 to 1.33 across seeds.

\paragraph{H2: no rewritten-trained model qualified, for different reasons.}
\begin{itemize}\setlength{\itemsep}{0pt}
\item \emph{Phi.} The rewritten-trained model uses 27\% of the untouched concise model's tokens (205 against 762 per question; $C=0.259$) at similar overall accuracy (0.830 against 0.799; 0.829 against 0.836 under the composite grader), but loses 8.4\,pp in arithmetic. It fails only the arithmetic condition. Untouched Phi largely ignores the concise prompt, which helps the cost ratio.
\item \emph{Qwen.} Overall accuracy is similar (0.801 against 0.804) with fewer tokens (293 against 354), but the model loses 7.5\,pp in arithmetic, and the interval of $C=0.831$ contains 0.8.
\item \emph{SmolLM3.} The rewritten-trained model costs more than the untouched concise model (492 against 209 tokens; $C=1.74$, or 1.80 counting output tokens only) and loses 7.9\,pp in arithmetic. Strict makes it look far more accurate overall (0.803 against 0.592), but with the corrected grader the untouched model reaches 0.833 (Section~\ref{sec:grader}).
\end{itemize}

\paragraph{H3: full-target training lowered accuracy.} The untouched model with the reasoning prompt (thinking OFF for Qwen and SmolLM3) is more accurate than the full-trained model by 25.8, 10.0 and 6.5\,pp for Phi, Qwen and SmolLM3, at all three seeds and under the fixed-example allocation; with a shuffled training order the gap stays positive (Phi $+20.1$, Qwen $+14.3$, SmolLM3 $+6.5$\,pp for the seed-17 artifacts; Section~\ref{sec:orderdiag}). The full-trained models commit to wrong arithmetic answers rather than being mis-graded: for Phi on GSM8K, 2,102 of 2,169 rejections are parsed wrong answers, and its answers keep the targets' calculator annotations. This agrees with \citet{munkhbat2025selftraining}.

\paragraph{Science gain and the grader.} Under strict, the rewritten-trained model gains science accuracy in all three models, but for SmolLM3 the gain (+50.1\,pp) is mostly a grader artifact (Section~\ref{sec:grader}): it is $+2.6$\,pp with the corrected grader and $-1.5$\,pp with human calibration on all labels.

These verdicts are the planned answer; the next three sections examine three ways in which the numbers behind them were mismeasured, and Section~\ref{sec:robust} then tests each hypothesis against other comparators, recipes and statistics.

\section{Pitfall 1: grader bias}\label{sec:grader}
\begin{figure}[t]
\centering
\includegraphics[width=\textwidth]{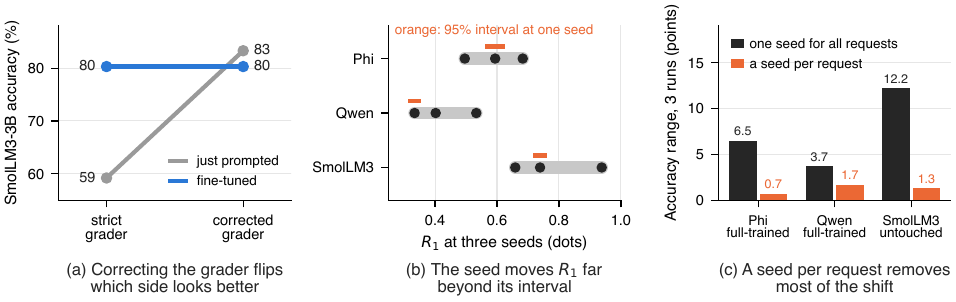}
\caption{Evidence for the three pitfalls. (a) Accuracy of SmolLM3's concise-prompted untouched model and its rewritten-trained model under the strict grader and under the corrected (composite) grader, decode seed 17 (Table~\ref{tab:permodel}). (b) $R_1$ at the three shared decode seeds (dots), with the 95\% question-bootstrap interval at seed 17 (orange; Table~\ref{tab:heldout}). (c) Range of strict accuracy across three runs of three policies, with one seed shared by all requests (seeds 17, 101, 202) and with a seed drawn per request (Table~\ref{tab:perreq}).}\label{fig:evidence}
\end{figure}
One of the twelve strict accuracy values behind the main comparison, 0.592 for untouched SmolLM3 with the concise prompt, is wrong by more than twenty points, and the error has a direction. The comparison with human labels was planned; the extra labels, the fixes and the regrading below are post hoc.

\paragraph{The error.} Against blinded human labels (at decode seed 17), strict's error is small for Phi and Qwen in every policy group (Table~\ref{tab:calintervals}). For SmolLM3 it is large on the untouched concise answers and near zero on the trained ones. The first 246 labels gave 0.164, which fired the pre-specified trigger. We then added 60 labels by the first rater (an author) and 360 by a second rater (a colleague); of the 666 labels, 652 were decidable. With all of them, strict wrongly rejects \textbf{0.245} [0.217, 0.274] of untouched SmolLM3's concise answers, all in multiple choice, where the rate is 0.51; consensus labels give the same value. On trained policies the point estimates are at most 0.004 (0.032 for Phi's full-trained group), with loose upper bounds because each group has only 34 to 51 labels. Strict therefore under-credits the comparator that SmolLM3's rewritten-trained model must beat.

The error is one-sided for a reason. Trained models copy the answer format of their targets, which the graders were written for; untouched small models use their own conventions. Untouched SmolLM3 typically answers ``Answer: (C) analogous structures.'', which strict rejects because the option text follows the letter (examples: Appendix~\ref{app:graderrules}). We count such answers as grader errors because the labels judge correctness, not format. The same asymmetry is visible without labels: strict and the last-line grader disagree on 38.1\% of untouched Phi responses against 6.3\% of trained ones, and on 24.1\% against 1.1\% for SmolLM3 (Table~\ref{tab:disagreement}).

\paragraph{Fixes we tested.} A \emph{repaired extractor} that accepts an option letter designated after an answer marker, written from the first 135 labeled multiple-choice items and tested on the second rater's items, cuts strict's errors on SmolLM3's 91 test items from 31 to 2 and the error on its untouched concise answers from 0.245 to 0.000. Off-the-shelf rule-based graders do not solve the problem: Math-Verify \citep{huggingface2025mathverify} matches strict on arithmetic (3 false rejections against 17, 11 false acceptances each), but on multiple choice it and the \texttt{Answer:\ X} pattern of simple-evals \citep{openai2024simpleevals} reject most answers of every policy, because each is tied to a format (Table~\ref{tab:outsidegraders}). A learned verifier, xVerify-8B-I \citep{chen2025xverify}, given the question, the answer and the reference, made 19 errors on the 652 labels, none on untouched SmolLM3's 231 answers, 7 on the 394 untouched and 12 on the 258 trained answers, mostly false acceptances of trained answers. Its errors no longer fall on the untouched side.

We regraded every response of the primary policies at the three decode seeds with a \emph{composite grader}: Math-Verify for arithmetic and strict with the repaired extractor for multiple choice. The pre-specified decisions are reached for all nine model--hypothesis pairs at each of three decode seeds; we report this as unchanged directions, not as verdicts. The sizes move where strict under-credited an untouched model: for SmolLM3 the science gain $D_s$ falls from $+50.1$ to $+2.6$\,pp, the cost ratio $C$ rises from 1.74 to 2.45, and $D_3$ rises from $+6.5$ to $+11.2$\,pp, because Math-Verify also credits 200 arithmetic answers of the untouched reasoning control that strict rejected (Figure~\ref{fig:evidence}a, Table~\ref{tab:heldout}). For Phi and Qwen the changes are small. We did not regrade the 360,000 held responses with xVerify; the composite grader plays that role. At a per-request seed the composite grader agreed with 97.5\% of 200 blind labels (Appendix~\ref{app:perreq}). \emph{Recommendation:} validate any grader against labels per model and comparator before comparing trained with untouched models; a learned verifier that passes this check was the best option we found.

\section{Pitfall 2: shared decode seeds}\label{sec:seed}
Regenerating the same runs at another decode seed moved several estimates by many times the width of their intervals. Our generation code passed the same seed value with every request and sent questions in a fixed order. All responses of a run therefore move together when the seed changes, and an interval that resamples questions is conditional on that seed. All analyses in this section are post hoc: they were added after the planned analysis.

\paragraph{The shift.} We regenerated all eight primary policies of each model at decode seeds 101 and 202. $R_1$ is 0.594 / 0.496 / 0.683 for Phi, 0.334 / 0.533 / 0.402 for Qwen and 0.739 / 0.938 / 0.659 for SmolLM3 at seeds 17 / 101 / 202, while the interval at one seed has a half-width of only 0.01 to 0.03 (Figure~\ref{fig:evidence}b, Table~\ref{tab:heldout}). $C$ and $D_s$ move similarly; $D_a$ and the sign of $D_3$ are stable (largest change in $D_a$: 1.5\,pp). The shift comes from single policies: Qwen's full-trained policy writes 803 / 424 / 642 tokens per question at the three seeds (Table~\ref{tab:seedabs}). Rerunning six untouched controls of the three models at the same seed moved accuracy by at most 0.5\,pp and mean tokens by at most 9, against up to 12.2\,pp and 79 tokens between seeds (Table~\ref{tab:recapture}), so the shift is mostly the seed value. The direct test is to stop sharing it.

\paragraph{Per-request seeds.} We recaptured three policies whose results moved most between seeds (the seed-17 full-trained artifacts of Phi and Qwen, and SmolLM3's untouched concise control) with a seed drawn for each request from a hash of a base value and the question ID, at three base values, all else unchanged (Appendix~\ref{app:perreq}, Table~\ref{tab:perreq}). Across the three runs, the range of mean tokens fell from 71 to 8 (Phi), 285 to 10 (Qwen) and 10 to 2 (SmolLM3), and the range of strict accuracy from 6.5 to 0.7, 3.7 to 1.7 and 12.2 to 1.3\,pp. By the rule fixed in advance (every pairwise difference has an interval covering zero, and both ranges shrink), the shift collapses for Phi and SmolLM3; for Qwen one pair still differs in accuracy ($-1.7$\,pp [$-3.1$, $-0.3$]). Most of the shift between seeds is therefore produced by sharing one seed across all requests, though a residual spread of up to about 2\,pp remains for Qwen.

The first two pitfalls are linked. Strict's error depends on the seed: on 200 random multiple-choice answers of untouched concise SmolLM3 under a per-request seed, labeled blind, it wrongly rejected 0.17 [0.12, 0.23], against 0.51 at seed 17, or about 8 rather than 24\,pp of all its answers (Appendix~\ref{app:perreq}). Most of the movement of SmolLM3's $D_s$ between seeds ($+50.1$ / $+25.9$ / $+39.7$\,pp under strict) likewise disappears with the repaired extractor ($+2.6$ / $+5.1$ / $+2.9$\,pp).

We therefore report every result per decode seed and quote no single-seed value as a size. A $t$ interval over the three seeds keeps $D_a$ below $-2$\,pp and $D_3$ above zero in every model, but contains 1 for SmolLM3's $R_1$ and 0.8 for Qwen's $C$ (Table~\ref{tab:seedacross}). \emph{Recommendation:} draw an independent seed for each request, and run several seeds per evaluation.

\section{Pitfall 3: blocked training order}\label{sec:order}
\begin{table}[t]
\caption{Share of supervised tokens from ARC-Challenge per tenth of the training updates, for the three frozen schedules (the remainder is GSM8K and MATH).}\label{tab:order}
\vspace{3pt}\centering\footnotesize\setlength{\tabcolsep}{4pt}
\begin{tabular}{@{}lrlll@{}}
\toprule
Schedule & Updates & No ARC & ARC share, later tenths & Final tenth\\\midrule
Full bank, primary allocation & 793 & 1--7 & 8: 63\%; 9: 100\% & 8\% ARC, 92\% MATH\\
Rewritten bank, primary allocation & 1,168 & 1--5 & 6: 66\%; 7: 82\%; 8--9: 100\% & 100\% ARC\\
Full bank, fixed-example & 750 & 1--8 & 9: 95\% & 100\% ARC\\
\bottomrule
\end{tabular}
\end{table}
The third pitfall is in the training runs themselves: their examples were presented source by source, an order that could by itself produce the effects we measured. The diagnostics in this section are post hoc.

\paragraph{The order.} The training examples were not shuffled across sources. Each bank has one frozen schedule, shared by all training seeds, that presents GSM8K and MATH first and ARC-Challenge last (Table~\ref{tab:order}). The rewritten bank therefore ends on science-only updates; the full bank ends with its ARC-Challenge block, whose last 434 rows are the one-line templates, followed by about 43 updates of repeated MATH examples. We found this in the frozen schedule files after the main analyses.

This matters because the rewritten-trained model's arithmetic loss and science gain against the untouched concise model, and the full-trained model's loss against the untouched reasoning model, could each come from the targets, from the recipe or from the order. Ending on science items could raise science accuracy and erode arithmetic, and the full-trained model's last science examples are templates, which full-trained Phi reproduces in most of its multiple-choice answers (Appendix~\ref{app:order}).

\input{tables/order-diag-main.tex}
\paragraph{Shuffled-order diagnostic.}\label{sec:orderdiag} We retrained each model on both banks under the pre-specified recipe with one shuffled order (one permutation) and one training seed (17) per model, and compared the final checkpoints with the original seed-17 artifacts at decode seed 17 (Table~\ref{tab:orderdiagmain}). The rewritten-trained models' arithmetic accuracy did not rise for any model, so by the reading fixed in advance order does not explain the arithmetic loss under this recipe at one seed. The full-trained models changed more, and differently. Phi's became more accurate in both domains, closing 5.5 of the 25.6\,pp of its gap $D_3$ to the untouched reasoning control, which is therefore partly due to order; SmolLM3's traded arithmetic for science, leaving $D_3$ unchanged; Qwen's lost 8.3\,pp in arithmetic, so its gap widened by 3.8\,pp [$+2.6$, $+5.1$]. Phi's and SmolLM3's full-trained models wrote longer answers, so $R_1$ fell for both while staying below 1; Qwen's kept their length (810 and 811 tokens), and every hypothesis keeps its direction for Qwen ($R_1$ 0.31, $C$ 0.84, $D_3$ $+14.3$\,pp).

Repeating the full-bank shuffle at training seeds 42 and 73, each with its own permutation, gives three seed-matched pairs per model (Table~\ref{tab:orderseeds}). Every pair agrees for Phi (answers 283 to 411 tokens longer; $D_3$ down 5.5 to 9.2\,pp) and SmolLM3 (131 to 164 tokens longer; $D_3$ unchanged); for Qwen $D_3$ rises in every pair (3.3 to 4.6\,pp) while the length change depends on the seed ($-45$ to $+20$ tokens). $D_3$ stays positive in all nine pairs.

All these comparisons use one decode seed (17). Against the same policies' ranges over three decode seeds (Tables~\ref{tab:seedabs} and~\ref{tab:seedacross}), Phi's and SmolLM3's length changes exceed their ranges (86 and 108 tokens), whereas Qwen's lies well inside its range (379 tokens) and its rise in $D_3$ is about the size of its range (4.2\,pp), resting on the agreement of three pairs. Phi and SmolLM3 share the full bank's example ledger, so at each seed they received the identical permutation. The composite grader gives the same readings; the last-line grader reverses the sign of the change in Phi's $D_3$ ($+2.6$\,pp), so that reading holds under strict and composite only.

\paragraph{Under an alternative recipe.} An earlier diagnostic used a second recipe (16-bit base, learning rate $10^{-4}$; Section~\ref{sec:robust}). There, shuffling did not shrink the rewritten-trained model's arithmetic loss: its arithmetic accuracy changed by $-8.0$\,pp [$-9.8$, $-6.2$] for Phi and $-4.6$\,pp [$-6.4$, $-2.8$] for SmolLM3, with science unchanged; the full-trained models' science accuracy rose (Phi 0.62 to 0.90) and $R_1$ fell (Phi 0.85 to 0.34; SmolLM3 1.07 to 0.48) (Table~\ref{tab:orderdiag}). With one training per order, part of each change may be run-to-run variation. Under both recipes, then, the arithmetic loss survives shuffling for every model run; the full-trained comparator of Phi and SmolLM3 becomes longer and, for Phi, more accurate; and $R_1$ is lower under the shuffled order in four of the five model--recipe cells, unchanged for Qwen, and below 1 in each (under the alternative recipe SmolLM3's moves from 1.07 to 0.48): its size depends on the order, little for Qwen. \emph{Recommendation:} shuffle the training order, or report it.

\section{How far the pre-specified results extend}\label{sec:robust}
The verdicts were fixed for one set of choices: one untouched comparator per hypothesis, one recipe, one sampler and mean tokens. This section reports what happens to each hypothesis when those choices change. These post hoc estimates (Appendix~\ref{app:robust}, overview in Table~\ref{tab:roboverview}) use the pre-specified recipe, strict grader and decode seed 17 unless stated.

\paragraph{H1.}\label{sec:h1} The direction holds under the fixed-example allocation, with output tokens only, and under each model's recommended sampler for Phi and SmolLM3. It does not hold for every statistic: with median instead of mean tokens, Phi's $R_1$ is 0.93 / 0.98 / 1.01 at the three seeds, so its saving rests on a tail of long full-trained responses. Under an alternative recipe (16-bit base, learning rate $10^{-4}$, one training seed) $R_1$ is 0.215, 0.156 and 0.414 against the full-target checkpoints selected on the development panel but 0.851, 0.472 and 1.073 against the final ones.

\paragraph{H2.}\label{sec:h2}\label{sec:decision} Against other untouched configurations (unlabeled), the rewritten-trained model fails at least one condition for every configuration of Phi and SmolLM3. For Qwen it passes all three against untouched Qwen with thinking ON at the 4,096-token cap, which loses 36\% to 41\% of its responses to the cap, so ``never eligible'' would be false. A simple output cap is a strong untouched baseline: on a 1,000-question subset, rewritten-trained Qwen costs 1.35 [1.25, 1.45] times as many tokens per correct answer as untouched Qwen capped at 424 tokens, at similar accuracy (Appendix~\ref{app:omitted}). Under the alternative recipe Phi still fails on arithmetic, SmolLM3 on cost, and Qwen passes on cost with an arithmetic loss of $-2.6$\,pp [$-4.5$, $-0.8$] that straddles the tolerance. With output-only cost the alternative-recipe SmolLM3 model appears to pass against its reasoning control, but only because strict under-credits that control (label-adjusted $D_a=-10.4$\,pp; Appendix~\ref{app:outputonly}).

\paragraph{H3.}\label{sec:h3} The loss holds for Phi under every recipe and sampler studied ($+17.2$\,pp under the alternative recipe, $+20.8$ under its recommended sampler). It depends on the comparator for the other two models. For Qwen it reverses against untouched Qwen with thinking ON ($-9.4$\,pp; 41\% of those responses capped). For SmolLM3 it shrinks to $+0.9$\,pp [$-0.5$, $+2.4$] under its recommended sampler. The pre-specified H3 is therefore a statement about thinking-OFF controls under the common sampler. An answer-only control (training on final answers alone) lost more accuracy than full-target training in every model (Appendix~\ref{app:answeronly}).

H2 and H3 both depend on which untouched configuration serves as the comparator. \emph{Recommendation:} report the comparison against more than one untouched configuration, including a simple output cap.

\section{Related work}\label{sec:related}
\paragraph{Training on shortened reasoning.} TokenSkip, CRISP and Compress-Distill train on skipped, self-distilled or compressed reasoning, the last with length-matched and answer-only arms \citep{xia2025tokenskip, sang2026crisp, griot2026compressdistill}; C3oT trains on paired long and compressed rationales under a conditioning signal \citep{kang2024c3ot}; and self-training uses a model's own concise solutions \citep{munkhbat2025selftraining}. For small models, training on long reasoning traces can lower accuracy or fail to help \citep{luo2025throughvalley, li2025smallmodels}; our full targets are mostly short, so this is a neighbouring result. Fine-tuning on model-written targets forgets less than on human-written ones \citep{yang2024selfdistillation, ren2024learnbetter}, which may explain part of the gap between our rewritten and largely human-written full banks. Concise prompts and Chain of Draft shorten outputs without training \citep{renze2024concise, xu2025chainofdraft}; a tuned prompt would likely strengthen our untuned concise comparator.

\paragraph{Measurement pitfalls.} Comparing training on shortened rationales with prompting the unmodified model is not new: TokenSkip, self-training for concise reasoning and CRISP include prompt-only baselines \citep{xia2025tokenskip, munkhbat2025selftraining, sang2026crisp}. The phenomena behind our pitfalls are also documented: evaluation favouring models trained toward the expected answer format \citep{biderman2024lessons, dominguezolmedo2024training}; rule-based extraction mis-scoring multiple-choice answers by format, and verifiers that address it \citep{yu2025xfinder, molfese2025rightanswer, huggingface2025mathverify, chen2025xverify}; accuracy and length moving with the seed, the software stack and batch-dependent inference \citep{hochlehnert2025sober, yuan2025nondeterminism, he2025nondeterminism}; and data order as a source of fine-tuning variance and forgetting \citep{dodge2020finetuning, dong2024abilities}. Our contribution is to measure all three in one trained-versus-untouched comparison, with a decision rule fixed in advance and per-comparator grader validation.

\section{Limitations}\label{sec:limits}
\paragraph{Scope and treatment.} We studied three small models, one bank of 6,000 pairs and one compressor. The treatment is a rewrite, not a length intervention: length, rewriting and notation are not separated, and both banks contain truncated and template targets (Appendix~\ref{app:training}). Two held-out sets share a benchmark with a training source, overlap screening was lexical, the thresholds of the eligibility rule (0.8, 2\,pp) are conventions, and harder mathematics is not covered. All results are for the pre-specified recipe and, except in Section~\ref{sec:orderdiag}, its source-blocked order.

\paragraph{Comparators and decoding.} Each untouched policy uses one untuned prompt. The common sampler is Qwen3.5's thinking-mode setting, not Phi's or SmolLM3's recommended sampler; recommended-sampler results have one decode seed, and we ran no greedy decoding.

\paragraph{Inference.} Intervals condition on the three artifacts per cell (Phi's $R_1$ spans 0.44 to 0.79 across them), on one response per question for untouched controls, on the decode seed and on the training order. Every shuffled $R_1$ rests on one permutation and one training seed, and every order comparison on one decode seed. Tokens are counted in each model's tokenizer and are not latency or cost in money.

\paragraph{Measurement.} All accuracy values come from rule-based graders, Math-Verify or their label calibration; xVerify was checked on the labels but not used to regrade runs. Every label but a spot check of 200 is at decode seed 17, the post hoc comparators have no labels, and for trained policies the labels bound strict's error only loosely. All labels come from two people, one an author. The human-calibrated family is reported as a sensitivity analysis although the plan made part of it co-primary, and the plan itself is author-recorded.

\section{Conclusion}\label{sec:conclusion}
Comparing a fine-tuned small model with its untouched counterpart is easy to mismeasure. In our study a rule-based grader under-credited one untouched model by up to 24.5\% of its answers while grading trained models almost perfectly; a single shared decode seed moved whole result sets by more than their intervals, a shift that per-request seeds largely removed; and a source-blocked training order changed the full-trained models' length and accuracy, so that the size of the token saving depends on the order. The three pre-specified results hold in direction at three decode seeds, under a corrected grader and under a shuffled order, but the sizes of the effects are not stable. Comparisons of trained with untouched models should validate the grader against labels for each model and comparator, seed each request independently, shuffle the training order, and report the untouched comparator's alternatives.

\input{main.bbl}
\clearpage
\appendix
\input{appendix.tex}
\end{document}

%% file: tables/definitions.tex
\begin{table}[!ht]
\caption{Measured quantities and hypotheses, computed per model (further terms: Table~\ref{tab:glossary}).}\label{tab:defs}
\vspace{3pt}
\centering\footnotesize
\begin{tabular}{@{}p{0.205\linewidth}p{0.765\linewidth}@{}}
\toprule
Term & Meaning\\\midrule
Acceptance & The fraction of responses that an evaluator accepts as correct, averaged with equal weight over the four held-out sets. We also call it accuracy.\\\addlinespace[3pt]
TPC & Tokens per accepted answer: mean tokens per question (prompt plus all output, including wrong, empty and capped responses) divided by acceptance.\\\addlinespace[3pt]
$R_1$ and H1 & $R_1=\operatorname{TPC}(\text{rewritten-trained})/\operatorname{TPC}(\text{full-trained})$. H1: $R_1<1$.\\\addlinespace[3pt]
$C$ & $\operatorname{TPC}(\text{rewritten-trained})/\operatorname{TPC}(\text{untouched concise})$. Below 1 means the trained model is cheaper.\\\addlinespace[3pt]
$D_a$, $D_s$ & Rewritten-trained minus untouched-concise acceptance on arithmetic (GSM8K, SVAMP) and on science (ARC-Challenge, SciQ), in percentage points (pp). Negative means that the trained model is less accurate.\\\addlinespace[3pt]
H2 (eligibility rule) & The rewritten-trained model is eligible to replace the untouched concise model: $C\le0.8$ and $D_a\ge-2$\,pp and $D_s\ge-2$\,pp.\\\addlinespace[3pt]
$D_3$ and H3 & $D_3$ is untouched-reasoning minus full-trained acceptance, in pp. H3: $D_3>0$. The order of subtraction is the reverse of $D_a$ and $D_s$, as pre-specified: a positive $D_3$ is a loss of acceptance after training.\\
\bottomrule
\end{tabular}
\end{table}

%% file: tables/confirmatory.tex
\begin{table}[t]
\caption{Pre-specified held-out results under the strict grader (upper block) and the same quantities under the post hoc composite grader (lower block), pre-specified recipe (setting of Table~\ref{tab:permodel}). Each cell lists the estimate at decode seeds 17 / 101 / 202 (17 is the pre-specified capture; 101 and 202 are post hoc) and, in brackets, the 95\% paired-bootstrap interval at seed 17. The intervals resample questions; they are conditional on seed 17 and on the artifacts and do not cover the other seeds. $D_a$, $D_s$ and $D_3$ are in percentage points; a positive $D_3$ is a loss of acceptance after full-target training. Other endpoints: Table~\ref{tab:heldoutsens}.}\label{tab:heldout}
\vspace{3pt}\centering\footnotesize\setlength{\tabcolsep}{3pt}\renewcommand{\arraystretch}{1.45}
\begin{tabular*}{\textwidth}{@{\extracolsep{\fill}}lccc@{}}
\toprule
 & Phi-4-mini-reasoning & Qwen3.5-2B & SmolLM3-3B\\\midrule
$R_1$ & 0.594 / 0.496 / 0.683\ {\scriptsize[0.570, 0.621]} & 0.334 / 0.533 / 0.402\ {\scriptsize[0.321, 0.347]} & 0.739 / 0.938 / 0.659\ {\scriptsize[0.725, 0.753]}\\
$C$ & 0.259 / 0.251 / 0.276\ {\scriptsize[0.251, 0.267]} & 0.831 / 0.694 / 0.821\ {\scriptsize[0.786, 0.879]} & 1.74 / 2.07 / 1.64\ {\scriptsize[1.69, 1.79]}\\
$D_a$ & $-8.4$ / $-9.9$ / $-9.4$\ {\scriptsize[$-10.0$, $-6.9$]} & $-7.5$ / $-7.7$ / $-6.3$\ {\scriptsize[$-9.4$, $-5.7$]} & $-7.9$ / $-8.1$ / $-8.2$\ {\scriptsize[$-9.5$, $-6.2$]}\\
$D_s$ & $+14.6$ / $+4.8$ / $+14.2$\ {\scriptsize[$+12.4$, $+16.8$]} & $+6.9$ / $+9.9$ / $+6.9$\ {\scriptsize[$+5.4$, $+8.4$]} & $+50.1$ / $+25.9$ / $+39.7$\ {\scriptsize[$+48.0$, $+52.2$]}\\
$D_3$ & $+25.8$ / $+22.4$ / $+24.6$\ {\scriptsize[$+24.4$, $+27.1$]} & $+10.0$ / $+14.2$ / $+12.8$\ {\scriptsize[$+8.9$, $+11.2$]} & $+6.5$ / $+6.1$ / $+8.5$\ {\scriptsize[$+5.2$, $+7.8$]}\\\midrule\addlinespace[2pt]
\multicolumn{4}{@{}l}{\emph{Composite grader (post hoc; Math-Verify for arithmetic, strict with the repaired extractor for multiple choice)}}\\
$R_1$ & 0.597 / 0.498 / 0.685\ {\scriptsize[0.573, 0.624]} & 0.334 / 0.533 / 0.402\ {\scriptsize[0.321, 0.347]} & 0.740 / 0.941 / 0.660\ {\scriptsize[0.726, 0.754]}\\
$C$ & 0.271 / 0.258 / 0.286\ {\scriptsize[0.263, 0.280]} & 0.833 / 0.695 / 0.824\ {\scriptsize[0.789, 0.881]} & 2.45 / 2.38 / 2.12\ {\scriptsize[2.40, 2.50]}\\
$D_a$ & $-10.0$ / $-11.4$ / $-10.7$\ {\scriptsize[$-11.5$, $-8.6$]} & $-8.0$ / $-7.9$ / $-6.9$\ {\scriptsize[$-9.9$, $-6.2$]} & $-8.7$ / $-8.4$ / $-9.3$\ {\scriptsize[$-10.3$, $-7.1$]}\\
$D_s$ & $+8.7$ / $+1.4$ / $+9.8$\ {\scriptsize[$+6.6$, $+10.8$]} & $+6.9$ / $+9.9$ / $+6.9$\ {\scriptsize[$+5.4$, $+8.4$]} & $+2.6$ / $+5.1$ / $+2.9$\ {\scriptsize[$+1.2$, $+4.0$]}\\
$D_3$ & $+27.3$ / $+23.3$ / $+26.3$\ {\scriptsize[$+26.0$, $+28.6$]} & $+10.6$ / $+14.8$ / $+13.5$\ {\scriptsize[$+9.4$, $+11.7$]} & $+11.2$ / $+10.1$ / $+12.2$\ {\scriptsize[$+9.9$, $+12.4$]}\\\midrule\addlinespace[2pt]
\multicolumn{4}{@{}p{0.99\textwidth}@{}}{\renewcommand{\baselinestretch}{1.1}\selectfont Verdicts of the pre-specified strict Holm family at seed 17, the same for all three models. H1 SUPPORT: rewritten-trained is cheaper per accepted answer than full-trained. H2 FAIL: it is not eligible to replace the concise-prompted untouched model. H3 SUPPORT: full-target training lowered acceptance. The last two are unfavourable to training. Under the composite grader the direction of every comparison is the same at each of the three seeds (post hoc; not a verdict).}\\
\addlinespace[2pt]\bottomrule
\end{tabular*}
\end{table}

%% file: tables/order-diag-main.tex
\begin{table}[t]
\caption{Shuffled against original training order under the pre-specified recipe (post hoc; strict grader; decode seed 17). Values are for the seed-17 artifacts (amendments a014, a015), not the three-artifact averages of Table~\ref{tab:heldout}. Accuracy rows are in proportions; differences (diff.) are shuffled minus original, in pp except for $R_1$, with 95\% paired question-bootstrap intervals below them; ``tr.'' = trained. One training per order. Rewritten-trained tokens, $C$, $D_a$ (whose change equals that of rewritten-trained arithmetic), $D_s$ and the composite grader: Table~\ref{tab:orderdiagpre}.}\label{tab:orderdiagmain}
\vspace{3pt}\centering\scriptsize\setlength{\tabcolsep}{2pt}
\begin{tabular}{@{}lccccccccc@{}}
\toprule
 & \multicolumn{3}{c}{Phi-4-mini-reasoning} & \multicolumn{3}{c}{Qwen3.5-2B} & \multicolumn{3}{c}{SmolLM3-3B}\\\cmidrule(lr){2-4}\cmidrule(lr){5-7}\cmidrule(l){8-10}
Quantity & orig. & shuf. & diff. & orig. & shuf. & diff. & orig. & shuf. & diff.\\\midrule
Rewritten-tr., arithmetic & 0.822 & 0.799 & \begin{tabular}[t]{@{}c@{}}$-2.3$\\{}[$-4.1$, $-0.6$]\end{tabular} & 0.713 & 0.714 & \begin{tabular}[t]{@{}c@{}}$+0.0$\\{}[$-1.8$, $+1.8$]\end{tabular} & 0.745 & 0.731 & \begin{tabular}[t]{@{}c@{}}$-1.4$\\{}[$-3.3$, $+0.4$]\end{tabular}\\
Full-tr., arithmetic & 0.489 & 0.555 & \begin{tabular}[t]{@{}c@{}}$+6.6$\\{}[$+4.4$, $+8.8$]\end{tabular} & 0.551 & 0.468 & \begin{tabular}[t]{@{}c@{}}$-8.3$\\{}[$-10.6$, $-6.0$]\end{tabular} & 0.602 & 0.560 & \begin{tabular}[t]{@{}c@{}}$-4.2$\\{}[$-6.5$, $-2.0$]\end{tabular}\\
Full-tr., science & 0.761 & 0.805 & \begin{tabular}[t]{@{}c@{}}$+4.4$\\{}[$+2.4$, $+6.4$]\end{tabular} & 0.906 & 0.913 & \begin{tabular}[t]{@{}c@{}}$+0.7$\\{}[$-0.4$, $+1.8$]\end{tabular} & 0.863 & 0.896 & \begin{tabular}[t]{@{}c@{}}$+3.3$\\{}[$+2.0$, $+4.7$]\end{tabular}\\
Tokens, full & 195 & 565 &  & 810 & 811 &  & 605 & 735 & \\
$R_1$ & 0.793 & 0.304 & \begin{tabular}[t]{@{}c@{}}$-0.489$\\{}[$-0.536$, $-0.444$]\end{tabular} & 0.327 & 0.313 & \begin{tabular}[t]{@{}c@{}}$-0.014$\\{}[$-0.034$, $+0.006$]\end{tabular} & 0.745 & 0.588 & \begin{tabular}[t]{@{}c@{}}$-0.157$\\{}[$-0.179$, $-0.134$]\end{tabular}\\
$D_3$ (pp) & $+25.6$ & $+20.1$ & \begin{tabular}[t]{@{}c@{}}$-5.5$\\{}[$-7.0$, $-3.9$]\end{tabular} & $+10.4$ & $+14.3$ & \begin{tabular}[t]{@{}c@{}}$+3.8$\\{}[$+2.6$, $+5.1$]\end{tabular} & $+6.1$ & $+6.5$ & \begin{tabular}[t]{@{}c@{}}$+0.5$\\{}[$-0.9$, $+1.7$]\end{tabular}\\
\bottomrule
\end{tabular}
\end{table}

%% file: appendix.tex
\renewcommand{\topfraction}{0.9}\renewcommand{\bottomfraction}{0.8}\renewcommand{\textfraction}{0.1}\renewcommand{\floatpagefraction}{0.8}
\setlength{\belowcaptionskip}{3pt}
\noindent\textbf{Guide to the appendix.} Each row lists where the evidence for a part of the main text is found.

\begin{center}\footnotesize
\begin{tabular}{@{}p{0.62\linewidth}p{0.34\linewidth}@{}}
\toprule
Main text & Appendix\\\midrule
Setup: recipe, prompts and target banks (Section~\ref{sec:setup}) & \ref{app:training}, \ref{app:prompts}, \ref{app:lengths}\\
The pre-specified plan, its claims, the amendments and the deviations (Sections~\ref{sec:setup} and~\ref{sec:results}) & \ref{app:prereg}\\
Results per policy and under other endpoints (Section~\ref{sec:results}) & \ref{app:extra}\\
Pitfall 1: grader rules and errors, the repaired extractor, outside graders and the labels (Section~\ref{sec:grader}) & \ref{app:graderrules}, \ref{app:labels}, \ref{app:panel}\\
Pitfall 2: decode seeds, same-seed recaptures and per-request seeds (Section~\ref{sec:seed}) & \ref{app:decodefull}, \ref{app:recapture}, \ref{app:perreq}\\
Pitfall 3: the training order and the shuffled-order tables (Section~\ref{sec:order}) & \ref{app:training}\\
Other comparators, samplers and recipes (Section~\ref{sec:robust}) & \ref{app:trainseed}--\ref{app:thinking}, \ref{app:card}--\ref{app:outputonly}\\
What is released and how to rerun the study & \ref{app:repro}\\
\bottomrule
\end{tabular}
\end{center}

\section{Training details}\label{app:training}
\paragraph{Pre-specified recipe.} All models use native question/assistant serialization with prompt and padding labels masked, a context of 4,096 tokens without truncation, NF4 double quantization with BF16 compute, and rank-32 LoRA ($\alpha=64$, dropout 0.05, no bias), with gradient checkpointing, micro-batch 1 and gradient accumulation 8. Target modules are all linear projections: fused qkv/o/gate-up/down for Phi; separate q/k/v/o/gate/up/down for SmolLM3; for Qwen the ``all-linear'' setting adapts these and also the projections of its linear-attention layers. The optimizer is paged AdamW 8-bit ($\beta=(0.9,0.999)$, $\epsilon=10^{-8}$, no weight decay, gradient clipping 1). The loss pools all supervised labels in an accumulated group. The peak learning rate is $2\cdot10^{-5}$ with 10\% linear warm-up and linear decay; the first update of the learning-rate ledger has learning rate 0. The training seed sets only the LoRA initialization and dropout: a sequential sampler gives every seed the same data order, and within a seed both banks and both allocations start from the same LoRA initialization. The adapter is a low-rank adapter in the sense of LoRA \citep{hu2022lora}, and training it on a frozen 4-bit NF4 base with double quantization follows QLoRA \citep{dettmers2023qlora}.
\begin{itemize}
\item \emph{Fixed-example allocation} makes one pass over the 6,000 pairs: 750 updates for either bank. Qwen's fixed-example adapters come from an earlier training program than its source-quota adapters, with the same hyperparameters.
\item \emph{Source-quota allocation} makes that pass and then repeats complete per-source groups of eight until each source reaches the larger of its full and rewritten one-pass supervised-token counts. Its learning-rate progress follows supervised tokens. This gives 793 (Phi), 794 (Qwen) and 793 (SmolLM3) updates for the full bank and 1,168, 1,182 and 1,156 for the rewritten bank (Table~\ref{tab:provenance}). The totals differ by model because the source quota is counted in each model's own tokens.
\end{itemize}
The two banks therefore receive different numbers of updates under source quota. Equal compute is not claimed. Table~\ref{tab:fixedexample} repeats the main quantities under the fixed-example allocation, where the update counts are equal.

\paragraph{Checkpoints.} The primary analysis uses the final checkpoint of each run. The alternative recipe also saves \emph{token-quartile} checkpoints: the first complete update at which the cumulative number of supervised tokens reaches 25\%, 50\%, 75\% and 100\% of the run's total. Because progress is measured in tokens, such a checkpoint is not at a quarter of the update count. For SmolLM3, for example, the 75\% checkpoint of the full bank is step 653 of 793, and the 25\% checkpoint of the rewritten bank is step 241 of 1,156 (Table~\ref{tab:provenance}).

\paragraph{Thinking format and serving.} Trained Qwen and SmolLM3 policies use native thinking mode. Their training targets place the reasoning inside the think block and the frozen final-answer string after it. SmolLM3's template opens no think block in the prompt, so its supervised continuation begins with the opening tag; Qwen's opener is in the masked prompt. Phi's targets have no think block, so trained Phi answers without one, whereas untouched Phi mostly reasons inside \texttt{<think>}\ldots\texttt{</think>}; the graders therefore read the whole trained Phi response and only the part of an untouched one after \texttt{</think>}, or the whole of the 719 untouched concise responses (16\% of 4,462) that have no think block. All three models serve BF16 weights (merged LoRA for Qwen and SmolLM3, native LoRA for Phi) through vLLM with prefix caching off, batch 8 and native stop tokens; SmolLM3 runs on vLLM's Transformers backend in eager mode, and Qwen's rewritten-trained source-quota artifact of training seed 73 was served from a separately produced merge. Training under the pre-specified recipe thus uses a 4-bit base and serving uses BF16 weights; the alternative recipe trains on the BF16 base.

\paragraph{How the decode seed is applied.} A capture walks through its question list in a fixed order and sends the questions to the engine in synchronous batches of 8. One sampling configuration is built per capture, and it is passed unchanged with every batch, so every generation request carries the same seed value (17, 101 or 202). Every batch thus starts from the same seed value; the seed is not a stream that advances through the question list. Except for the per-request-seed captures of Appendix~\ref{app:perreq}, we ran no capture with a separate seed per request. Two consequences follow. All responses of a capture move together between decode seeds, so two seeds can differ by far more than a question bootstrap at one seed suggests (Appendix~\ref{app:decodefull}). And an interrupted capture can be resumed at a batch boundary with the same seed; three robustness captures were completed in this way (Appendix~\ref{app:prereg}). \emph{Run-to-run variation.} The engine is not deterministic at a fixed seed. The card-sampler controls of untouched Phi and SmolLM3, with the concise and the reasoning prompt, were captured in the pre-specified run on 25 (Phi) and 28 (SmolLM3) October and again with the identical configuration and decode seed on 14 November (amendment a009); only 1,804 of 4,462 (40\%) Phi and 3,960 of 4,462 (89\%) SmolLM3 concise responses (2,462 and 3,218 reasoning responses) are token-identical between the two captures. Their aggregates nevertheless barely move: acceptance, tokens and TPC of each recaptured control change by far less than between decode seeds (Appendix~\ref{app:recapture}), so, for these controls, differences between decode seeds mostly follow the seed value. For the same reason a resumed capture cannot be assumed to equal an uninterrupted one.

\paragraph{Target banks.} The full bank holds the original rationale for each pair: the rationales published with GSM8K and MATH and, for ARC-Challenge, 666 reasoning traces generated by a Qwen3.5-4B model and 434 one-line templates (below). The GSM8K rationales are stored as published, with their calculator annotations in double angle brackets (the first example below contains three). Of the 2,450 full GSM8K targets, 2,425 contain at least one such annotation; none of the 2,450 rewritten GSM8K targets does, and no MATH or ARC-Challenge target in either bank does. The rewritten targets are plain prose with \LaTeX{} mathematics (examples below), so on GSM8K the two banks differ in notation as well as in length; we did not train a full arm with the annotations removed, and Appendix~\ref{app:extra} reports how often the trained models reproduce the annotations.
The rewritten bank was produced from the full bank by a Qwen3.5-4B model at temperature 0.3, prompted with the problem, the full target (up to 20,000 characters) and the final answer. The stored outputs are used as they are. The model was requested at its main revision, so the exact executed revision is not independently authenticated.
Both banks are in the release, each with its hash (Appendix~\ref{app:repro}). The MATH pairs come from the MATH \emph{training} split, not from MATH-500. The compressor prompt, the sampler that generated the ARC-Challenge rationales, the rule that selected the 6,000 pairs and one example pair follow; the revision hashes of the datasets and of the three recipients are recorded in the release manifest.

\paragraph{Compressor prompt.} The compressor received one user turn with thinking disabled, at temperature 0.3, top-$p$ 0.95, at most 1,024 new tokens and seed 42. The text below is the prompt as it appears in the archived generation code; braces mark the fields filled per pair.
{\small
\begin{verbatim}
Rewrite the reasoning trace into a much shorter, self-contained version. Preserve every
essential logical step, equation, key fact, and the conclusion. Do not solve a different
problem, add commentary, or include <think> tags. Return only the compressed reasoning, not
the final answer.

Problem:
{the question as prompted to the model}

Original reasoning:
{the reasoning of the full target, first 20,000 characters}

Canonical final answer (preserve consistency): {reference answer}
\end{verbatim}}
The prompt asks for a ``much shorter'' version, but the outputs were not filtered by length, which is how about half of the rewritten targets came to be longer than the full ones. The prompt also asks for no final answer; the rewritten reasoning nevertheless contains a box in 2,445 of the 2,450 GSM8K rewrites, 2,438 of which end with one, and in 2,291 of the 2,450 MATH rewrites (as in the example below). Of the full targets, no GSM8K rationale and all 2,450 MATH solutions (as published) contain a boxed answer.

\paragraph{Full targets for ARC-Challenge.} The 666 reasoning traces were generated by the same Qwen3.5-4B model with thinking enabled (temperature 1.0, top-$p$ 0.95, top-$k$ 20, presence penalty 1.5, at most 1,024 new tokens), in up to three rounds with seeds 42, 43 and 44. A rationale was kept only if its answer matched the answer key. The other 434 full targets (39\%) are not model reasoning but the one-line template ``The option that directly satisfies the question is X: \textless option text\textgreater.''; they are exactly the 434 ARC-Challenge pairs whose rewrite is longer than the full target (Table~\ref{tab:lengths}), and they are the last 434 examples of the one-pass training order. Among the rewritten ARC-Challenge targets, 230 are a bare JSON answer of under 40 characters, with no reasoning.

\paragraph{Truncated and defective targets.} Outputs that reached the 1,024-token generation cap were kept, cut off mid-text: 124 rewritten targets (122 MATH, 2 GSM8K; 122 of the 124 contain no box), among them 114 of the 1,593 MATH rewrites that are longer than their full target, and 226 of the 666 full ARC-Challenge reasoning traces, whose final-answer string follows the cut-off text. In the rewritten bank, 26 targets echo parts of the compressor prompt (``Original reasoning'', ``Canonical final answer''), about 38 GSM8K targets box a value that differs from the reference while the final-answer string after the reasoning is the reference, and 9 remark on a ``discrepancy'' with the canonical answer. In the full bank, 113 ARC-Challenge traces contain two or more JSON answers; Phi's targets have no think block, so a trained Phi response that reproduces them shows them to the graders.

\paragraph{Selection of the 6,000 pairs.} For each source, questions whose normalized text matched an evaluation question of our earlier development work were removed, duplicates were removed, the remaining questions were ordered by a hash of a fixed seed, the source name and the question, and the first 2,450 (GSM8K), 2,450 (MATH, only items whose published solution contains a boxed answer) and 1,100 (ARC-Challenge) were taken.

\paragraph{One paired target.} The block shows the reasoning target only; in training it is followed by the frozen final-answer string. In this GSM8K pair the rewrite is shorter than the full target and drops the calculator annotations; in MATH pairs the rewrite is usually the longer of the two (Table~\ref{tab:lengths}), and ARC-Challenge rewrites mostly end in a JSON answer (592 of 1,100, as a multi-line or one-line object or in a code fence), fewer in a line such as \texttt{Answer: D} or \texttt{Answer: (D)} (251). All 6,000 pairs are in the release.

\noindent GSM8K, full target (505 characters):
{\small
\begin{verbatim}
If you took 100 photographs of the project 18 hours ago, and today 20% few photographs have
been taken, then 20/100*100 = 20 fewer photographs of the project have been taken today.
The total number of photographs of the project that have been taken today is 100-20 =
<<100-20=80>>80
So far, you've taken 80+100 = <<80+100=180>>180 photographs of the project.
Since the target number of photographs is 300, the number of photographs that you need to
take to reach the target is 300-180 = <<300-180=120>>120
\end{verbatim}}
\noindent GSM8K, rewritten target (295 characters):
{\small
\begin{verbatim}
Eighteen hours ago, 100 photographs were taken. Today, 20% fewer are taken, which is $0.20
\times 100 = 20$ fewer, resulting in $100 - 20 = 80$ photographs today. The total taken so
far is $100 + 80 = 180$. To reach a target of 300, the remaining number needed is $300 - 180
= 120$.

\boxed{120}
\end{verbatim}}

\paragraph{Additional artifacts for the post hoc studies.} Three answer-only controls, one per model, were trained on the full bank's source-quota exposures (6,344 examples for Phi) with the frozen final-answer string as the only supervised target, at a learning rate of $10^{-5}$ (half the pre-specified rate, so they are not matched controls) with training seed 17; the final checkpoint is used without selection, and Table~\ref{tab:rerun} gives the remaining settings. The alternative recipe uses a BF16 base without quantization, a learning rate of $10^{-4}$, the same LoRA rank and $\alpha$, both banks, all three models, training seed 17 and the source-quota allocation, with four token-quartile checkpoints per run (24 candidates). A tuning study with twelve further cells is reported only in summary (Appendix~\ref{app:omitted}).

\paragraph{Example order and the order diagnostic.}\label{app:order} Section~\ref{sec:order} describes the source-blocked order of the training examples (Table~\ref{tab:order}). The pattern is the same for every model: counted in example rows, the source-quota schedules of Phi, Qwen and SmolLM3 have no ARC-Challenge row in the first seven tenths of the full bank or the first five tenths of the rewritten bank, and the last three tenths of the rewritten bank are ARC-Challenge rows only. The fixed-example schedules of the two banks have the same row order, with ARC-Challenge rows only in the last two tenths (500 of the 600 rows of the ninth tenth and all 600 of the tenth); in the full bank the last 434 rows of the one pass are the template targets. The shuffled-order trainings of Section~\ref{sec:orderdiag} use a copy of the training program of the alternative recipe (amendment a011) or of the pre-specified recipe (amendment a014) in which only the order of the example rows changes. The rows of the unchanged source-quota example ledger, the same multiset including its repeats, are permuted once (Python \texttt{random.Random(20261115).shuffle} over the row positions); eight rows form an update in the new order; and the learning rate of an update is the ledger's curve (scaled as in the alternative recipe for a011), read by linear interpolation at the update's supervised-token progress. The same seed gives the same permutation under both recipes; in a014 it spreads the ARC-Challenge rows evenly over the tenths of each bank. Banks, serialization, LoRA shape, optimizer, precision, seeds, the number of updates and the total of supervised tokens are unchanged. Only the final checkpoint is used, without selection. Each shuffled-order model is served and captured by the route of the original captures of its recipe. The diagnostic under the pre-specified recipe was run for all three models (amendments a014 and a015); the one under the alternative recipe for Phi and SmolLM3 only (its Qwen trainings were not run; Appendix~\ref{app:prereg}). Each uses one shuffled order (one permutation) and one training seed per model; because Phi and SmolLM3 share the full bank's example ledger, their full-bank trainings received the identical permutation, while Qwen's ledger differs. Amendment a016 repeated the full-bank shuffle under the pre-specified recipe at training seeds 42 and 73 for all three models, each seed with its own permutation (\texttt{random.Random(20261115 + seed)}), using the primary run's pinned seed-specific configurations, and compared each shuffled model with the blocked-order artifact of the same seed (Table~\ref{tab:orderseeds}). Its readings, fixed in advance and requiring agreement in all three pairs: shuffling lengthens the full-trained answers of Phi and SmolLM3, and Qwen's length change depends on the seed and permutation; part of Phi's $D_3$ is due to order, and order does not explain SmolLM3's or Qwen's (Qwen's rises in every pair). No shuffled rewritten-trained model was trained at seeds 42 and 73, so $R_1$ under a shuffled order remains the seed-17 value.
\input{tables/order-seeds.tex} Table~\ref{tab:orderdiag} gives the results under the alternative recipe and Table~\ref{tab:orderdiagpre} those under the pre-specified recipe. Under the pre-specified recipe, shuffling lengthened full-trained Phi's answers from 219 to 430 tokens on arithmetic and from 172 to 701 on science; full-trained SmolLM3's fell from 458 to 400 on arithmetic and rose from 751 to 1,070 on science, while full-trained Qwen's fell from 304 to 171 tokens on arithmetic and rose from 1,316 to 1,451 on science, leaving its mean length unchanged; the rewritten-trained models' lengths changed by at most 34 tokens per domain. Under the alternative recipe, the full-trained Phi model's mean tokens fell from 185 to 178 on arithmetic and rose from 117 to 867 on science, so the rise of its science acceptance came with much longer science answers; SmolLM3's full-trained model went from 410 to 396 tokens on arithmetic and from 351 to 1,383 on science. Under the pre-specified recipe, the templates' phrase (``The option that \ldots\ is X'') appears in 1,825, 1,596 and 1,245 of full-trained Phi's 2,145 multiple-choice responses, nearly all of them one-line answers of that form (training seeds 17, 42 and 73), which ties its short science answers and its science acceptance to the 434 templates, the rows that the shuffle spreads through training.
\input{tables/order-diag.tex}
\input{tables/order-diag-pre.tex}

\FloatBarrier
\section{Prompts}\label{app:prompts}
Numeric questions (GSM8K, SVAMP, and on the development panel ASDiv and TabMWP) append the question after one of two prefixes; reasoning: \texttt{Please reason step by step, and put your final answer within \textbackslash boxed\{\}.} and concise: \texttt{Use the shortest sufficient reasoning, then put the final answer within \textbackslash boxed\{\}.} Multiple-choice questions (ARC, SciQ) use, for reasoning, \texttt{Please reason step by step. Return the final choice in a JSON object with an "answer" field containing only the option letter.} and, for concise, \texttt{Reason as briefly as possible, then return a JSON object with an "answer" field containing only the option letter.} The question and lettered choices follow. SciQ shows the question and options but not the support passage. Trained policies use the reasoning prompt of their training format. None of these prompts was tuned on any evaluation data, and no alternative concise prompt was tried.

\FloatBarrier
\section{Strict grader rules}\label{app:graderrules}
This appendix states the rules of the strict grader as its frozen source code implements them. The grader is a fixed set of pattern rules; it does not judge meaning.

\paragraph{Text that is read.} If the response contains a closing think tag (\texttt{</think>} or an equivalent end-of-thought token), only the text after the last one is read. One end-of-turn token at the very end is removed, and surrounding whitespace is stripped. If there is no closing tag, as in a thinking-ON response truncated by the token cap, the whole output is read, so an answer inside unfinished reasoning can be accepted; this is one route to the false acceptances of capped responses (Table~\ref{tab:errtypes}).

\paragraph{Arithmetic questions (GSM8K, SVAMP; ASDiv and TabMWP on the development panel).} The answer string is taken from the first of these rules that applies.
\begin{enumerate}
\item If the text contains \texttt{\textbackslash boxed\{}, the answer is the content of the \emph{last} box. If that box has unbalanced braces, no answer is extracted, and the later rules are not tried.
\item Otherwise, if the text contains one of the markers ``final answer'', ``the answer'' or ``answer'' followed by ``is'', ``:'' or ``='', the answer is everything that follows the marker on its line, with trailing periods removed. If several lines contain a marker, the \emph{last} such line is used; within a line, the first marker.
\item Otherwise, if the last non-empty line is, as a whole, a number or an arithmetic expression, that line is the answer.
\item Otherwise no answer is extracted. There is no fallback to the last number in the text.
\end{enumerate}
The answer string and the reference are each converted to an exact rational number, and the response is accepted only if the two rationals are equal. The conversion removes an enclosing pair of dollar signs and the LaTeX spacing commands, rewrites \texttt{\textbackslash frac}, \texttt{\textbackslash dfrac} and \texttt{\textbackslash tfrac} as divisions, and then requires the whole string to consist of numbers (thousands separators, decimals and exponents are allowed), the operators $+$, $-$, $*$, $/$ and \^{}, and parentheses. Equivalent forms are therefore equal (1/2, 0.5 and \texttt{\textbackslash frac\{1\}\{2\}}; 1,234 and 1234). A string that contains anything else is not a number for the grader: ``42 dollars'', ``42\%'', a currency sign inside a box, a \texttt{\textbackslash text\{\}} unit or Markdown emphasis around the number all lead to rejection.

\paragraph{Multiple-choice questions (ARC-Challenge, SciQ; ARC-Easy on the development panel).} The option letter is taken from the first of these rules that applies.
\begin{enumerate}
\item A JSON field: the text \texttt{"answer"}, a colon and one option letter, which may be wrapped in double quotes or parentheses and must be followed by a comma, a closing brace, a line break or the end of the text. If there are several, the last is used. Text before or after the field is ignored.
\item Otherwise, the last non-empty line must consist \emph{only} of an optional phrase (``the answer is'', ``final answer:'', ``answer:'' and their variants built from an optional ``the'', an optional ``final'', and ``answer'' followed by ``is'' or a colon) and one option letter, which may be in parentheses and may be followed by one period or exclamation mark.
\item Otherwise no letter is extracted.
\end{enumerate}
The response is accepted only if the extracted letter is one of the question's option labels and equals the reference letter.

\paragraph{What the rules reject by design.} The grader was written to avoid crediting a letter or number that the response merely mentions, so it gives up when the answer is not in one of the forms above. For multiple choice it rejects, among others: an answer line that repeats the option text, such as ``Answer: (C) Planetary days will become shorter.'', whether it is the last line or is followed by a line of explanation; a JSON field whose value holds the option text or the letter with its text; a JSON object written with single quotes; an answer in Markdown emphasis (``**C**''); and a sentence such as ``The correct option is C.'' A response of this kind can be correct by the labeling rule, which asks only whether the committed final answer matches the reference (Appendix~\ref{app:prereg}), and is then a false rejection. Trained policies reproduce the final-answer format of their targets; untouched models choose their own.

\paragraph{The v29 grader.}\label{app:v29} The second grader (version string \texttt{designated-final-answer-v2.9}) asks a narrower question than strict: has the response \emph{designated} a final answer in a form that a merely mentioned letter or number cannot take? Like strict it reads only the text after the last closing think tag. It takes one candidate from the last non-empty line of the visible text (an answer-only JSON object, the text after an answer marker, a box that closes the line, or a bare quantity or option), requires an option to resolve to exactly one of the question's options and a quantity to equal the reference exactly, and rejects a response whose other explicit commitments disagree with that candidate, whose think block is not closed, or whose JSON is malformed. There is no fallback to the last number or letter in the text; the complete rules are in the released grader code. v29 is therefore not a check of format alone: its accepted forms differ from strict's in both directions, so it accepts some answers that strict rejects (for example 559 multiple-choice responses of untouched SmolLM3 with the concise prompt at seed 17; Table~\ref{tab:reconcile}) and rejects answers given outside its designated forms, which is where many answers of the untouched models fall (Table~\ref{tab:disagreement}).

\paragraph{Strict-grader errors by benchmark and type.} Table~\ref{tab:errtypes} counts the strict grader's errors among the 652 decided primary-rater labels, with the grader's own status string for each misgraded response. There are 66 false rejections (56 on SmolLM3's untouched policies, 10 on Phi) and 16 false acceptances (11 on Qwen, 4 on Phi, 1 on SmolLM3). All 42 false rejections on SmolLM3's untouched concise answers are multiple-choice responses that ended normally and in which the grader found no valid option letter (25 on ARC-Challenge, 17 on SciQ); none of this policy's 69 labeled arithmetic answers is misgraded. On its untouched reasoning answers, 11 of the 14 false rejections are arithmetic responses with a numeric-parse-failure status. Fourteen of the 16 false acceptances, among them all 11 on Qwen, are responses that reached the token cap; where such a response has no closing think tag, strict reads its unfinished reasoning (above). Under the labeling rules (Appendix~\ref{app:rerun}) such a response is incorrect if truncated before an answer and is otherwise judged on its committed answer; we have not tabulated which rule decided each of these 14 labels.
 With consensus labels there are 64 false rejections and 9 false acceptances; the 56 false rejections on SmolLM3's untouched policies are the same, and the one false acceptance on SmolLM3's full-trained group becomes an unclear item.
\input{tables/strict-errors.tex}

\paragraph{Repaired multiple-choice extractor (post hoc).} After the labels had shown where the strict grader fails, we wrote a repaired extractor for multiple-choice questions (version \texttt{mc-repaired-v1}). Its code was fixed, and its hash recorded by the authors, in an amendment written before any of its results existed (Appendix~\ref{app:prereg}, Amendments).
 It is reported beside the strict grader and replaces no pre-specified verdict. It is applied only to responses in which the strict grader found no valid option letter; every other response keeps its strict grade, and arithmetic grading is untouched. It reads the same visible text as strict, line by line. An \emph{answer marker} stands at the start of a line, after any leading punctuation or Markdown emphasis: the word ``answer'', optionally preceded by ``the'' and by ``final'' or ``correct'' and optionally followed by ``is'', then any colons, hyphens, asterisks, underscores or spaces, and optionally an opening \texttt{\textbackslash boxed\{}; case is ignored.
\begin{enumerate}
\item A line with an answer marker followed by an option letter in parentheses designates that letter, wherever the line stands and whatever follows on it (``Answer: (C) analogous structures.'').
\item A line with an answer marker followed by a bare capital letter designates that letter if the letter ends the line, is followed by a punctuation mark, or is followed by the text of that same option.
\item A \texttt{\textbackslash boxed\{\}} anywhere in the text that contains only a capital option letter designates that letter.
\item If rules 1 to 3 designate two or more different letters, nothing is extracted. If they designate one letter, it is extracted provided it is one of the question's option labels.
\item If rules 1 to 3 designate no letter, an answer-marker line whose remaining text equals the text of exactly one option, after lower-casing and removal of punctuation, yields that option's letter (``Answer: more fertile soils.'').
\end{enumerate}
The response is accepted if the extracted letter equals the reference. A letter that is only mentioned (``We compare (A) and (B).'') and a sentence without the word ``answer'' at the start of its line (``The correct option is C.'') are still rejected.

In all loaded captures the repair changes 3,012 responses from rejected to accepted: 2,199 by rule 1, 485 by rule 2, 304 by rule 3 and 24 by rule 5. Of these, 2,851 are in the 86 captures that the analyses of this section use (2,145 multiple-choice responses each). The other 161 are in captures outside this section: the fixed-example policies, the final-checkpoint artifacts of the alternative recipe and the card-sampler captures of trained policies (the last are used in the ``card, repaired'' rows of Table~\ref{tab:cardmatched}).
SmolLM3's untouched concise policy accounts for 1,003, 430 and 765 of them at decode seeds 17, 101 and 202, and Phi's for 127, 76 and 97. At seed 17 strict found no valid letter in 1,214 of the 2,145 multiple-choice responses of SmolLM3's untouched concise policy. The repair designates a letter in 1,204 of them (1,153 after an answer marker with the letter in parentheses, 51 with a bare letter), and in 1,003 that letter equals the reference; it extracts nothing in 10 (7 without a designated answer, 3 with conflicting letters). These 1,003 responses are 0.225 of the policy's 4,462, against a label-based strict error of 0.245 [0.217, 0.274] (Table~\ref{tab:calintervals}), which corresponds to about 1,095 responses. The difference of about 92 responses is within that interval, and at most 10 of them can be answers from which the repair extracts no letter. The calibration and the repair are therefore two corrections of the same error that differ by about two points of acceptance, which is why SmolLM3's calibrated $D_s$ ($-1.5$\,pp) and repaired $D_s$ ($+2.6$\,pp) are not identical. Untouched Phi with the reasoning prompt has 36, 17 and 36, untouched SmolLM3 with the reasoning prompt 24, 30 and 27, untouched Qwen with thinking OFF at most 9, and no capture of a trained policy more than 12.
\input{tables/mc-repaired-validation.tex}

\emph{Validation.} The rules were written from the 135 multiple-choice items of the first two label samples (the original 246 labels and the first top-up of 60) and tested on the colleague-labeled multiple-choice items, which were not consulted when the rules were written (Table~\ref{tab:mcrvalid}). They were not unread by every author: one author had earlier labeled a fixed random half of the 360 newly sampled items as second rater (Table~\ref{tab:rerun}), before the repair was written. On SmolLM3's 91 test items strict makes 31 errors and the repaired extractor 2: all 29 strict false rejections among the 54 untouched concise test responses are repaired, and the two remaining errors are untouched reasoning responses that both graders reject. For Phi both graders make 2 errors in 25 and for Qwen none in 21; with consensus labels both make 3 in 25 and 2 in 22, and SmolLM3's counts are the same. Among all labeled items, the 43 responses whose grade the repair changes are all labeled correct. Post-stratified with all primary-rater labels, the error on SmolLM3's untouched concise answers falls from 0.245 to 0.000 (design-based [0.000, 0.000], which has no width because no label disagrees; smoothed [0.004, 0.048]), and on its multiple-choice answers from 0.511 to 0.000 (smoothed upper end 0.058). The error on SmolLM3's untouched reasoning answers stays at 0.087 (0.107 in arithmetic, 0.065 in multiple choice), that on Phi's untouched reasoning answers moves from 0.027 to 0.022, and no other group changes.

\emph{Results with the repaired extractor.} With it in place of strict, no pre-specified verdict changes at seed 17, and at seeds 101 and 202 $R_1$ stays below 1, $D_a$ below $-2$\,pp and $D_3$ above zero in every model (Table~\ref{tab:seedacross}, last column). For SmolLM3 the untouched concise control's acceptance rises to 0.829 / 0.817 / 0.832 at seeds 17 / 101 / 202 and its TPC at seed 17 falls from 352 to 251, so $C$ rises to 2.44 / 2.38 / 2.10 from 1.74 / 2.07 / 1.64 and $D_s$ falls to $+2.6$ / $+5.1$ / $+2.9$\,pp; this control is then cheaper and more accurate overall than SmolLM3's reasoning thinking-OFF control (acceptance 0.799 at a TPC of 496). For Phi the untouched concise control rises from 0.799 to 0.829 at seed 17, level with the rewritten-trained policy's 0.830, and $D_s$ falls to $+8.7$ / $+1.4$ / $+9.8$\,pp (interval at seed 101: [$-0.4$, $+3.2$]). $D_a$ does not change, and Qwen's values do not change at the precision shown.

\emph{Limits.} First, the rules were written after the strict grader's failures on the development items had been seen, so the repair is fitted to the failure that it removes. Second, the test items come from the same decode seed and the same two raters as the development items. For Phi and Qwen they contain no response of an untouched policy, although the repair changes 127 untouched concise Phi responses at seed 17; for untouched Phi the only check is the 30 development items, of which one is changed. Third, the repair does not touch arithmetic and leaves the error on SmolLM3's untouched reasoning answers in place (0.087; 11 of the 14 labeled false rejections are arithmetic). No label exists for responses at seeds 101 and 202 or for the post hoc comparators, so the repaired values there are as unvalidated as the strict ones.

\paragraph{Outside graders against the labels (post hoc).}\label{app:outside} All graders above are ours. In later amendments (Appendix~\ref{app:prereg}) we scored every labeled response with three graders that we did not write, beside strict, v29 and strict with the repaired extractor (Table~\ref{tab:outsidegraders}). Math-Verify \citep{huggingface2025mathverify} (version 0.9.0) was run with its default settings: on arithmetic it compares the reference with the visible answer, and on multiple choice it uses its string extraction over the question's option labels. The second is the multiple-choice answer pattern of the simple-evals suite \citep{openai2024simpleevals}, which looks for ``Answer: X''; we widened its letter range from A--D to the option labels in use. The third is the learned verifier xVerify-8B-I \citep{chen2025xverify} (revision bb008c9, licence CC-BY-NC-ND-4.0, used for evaluation only and not redistributed) with the verification prompt of its repository (commit 3f50a37), given the question with its lettered options, the visible answer and the reference (multiple choice: letter and option text), rendered with the tokenizer's chat template and decoded greedily (at most 64 new tokens). All 666 verdicts parsed. Against the primary-rater labels it makes 3 false rejections and 4 false acceptances on the 394 decided untouched answers and 3 and 9 on the 258 trained ones (strict: 64 and 6, 2 and 10); with consensus labels, 1 and 1 on untouched and 4 and 7 on trained answers. Its post-stratified error on SmolLM3's untouched concise answers is 0.000 (smoothed interval [0.004, 0.047]), against strict's 0.245 (Table~\ref{tab:reconcile}).
\input{tables/outside-graders.tex}

\emph{Raw counts.} Table~\ref{tab:outsidegraders} gives raw counts among the decided labels. The labeled sample over-represents responses on which strict and v29 disagree and SmolLM3's untouched answers, so the counts compare graders on the same items and do not estimate how often a grader errs on all responses (post-stratifying them would fill unlabeled sub-cells with pooled rates that distort some per-domain values).

\emph{Arithmetic (380 decided labels).} Math-Verify makes 3 false rejections and 11 false acceptances, strict 17 and 11, and v29 172 and none. The 11 false rejections that strict makes on SmolLM3's untouched reasoning answers, the residual error that the repaired extractor leaves in place, all disappear under Math-Verify, which makes no error on the 129 labeled arithmetic answers of untouched SmolLM3; on untouched Phi it makes 1 false rejection where strict makes 6. It makes 2 false rejections on trained Phi answers, where strict makes none. The false acceptances are equal in number and in their distribution over models (8 of the 11 on Qwen); for strict they are mostly capped responses (Table~\ref{tab:errtypes}).

\emph{Multiple choice (272 decided labels).} Math-Verify's option-letter extraction makes 169 false rejections and 7 false acceptances and the simple-evals pattern 204 and none, against 49 and 5 for strict, 6 and 5 for strict with the repaired extractor, and 110 and none for v29. The outside extractors fail on both kinds of policy. On the trained policies, whose answers follow the JSON format of their targets, Math-Verify wrongly rejects 80 of 128 decided responses (Phi 26 of 50, Qwen 30 of 41, SmolLM3 24 of 37) and the simple-evals pattern 102 (39, 32 and 31), where strict wrongly rejects 2. On the untouched policies they wrongly reject 89 and 102 of 144 (SmolLM3: 68 and 73 of 102), where strict wrongly rejects 47 and the repaired extractor 4. With consensus labels the counts are nearly the same (arithmetic, 379 decided: Math-Verify 2 false rejections and 4 false acceptances, strict 16 and 3; multiple choice, 271 decided: Math-Verify 168 and 8, simple-evals 202 and 1, strict 48 and 6, repaired 5 and 6).

\emph{Reading.} On arithmetic a standard verifier is at least as good as strict on these labels and removes strict's residual error on SmolLM3's reasoning answers. On multiple choice the off-the-shelf extractors do far worse, because each is tied to an answer format (``Answer: X'' does not read a JSON field or ``Answer: (C) text''), as a check of Math-Verify on six synthetic strings before the amendment was frozen had partly shown. The recommendation to validate the grader per model and comparator does not depend on the graders being ours.

\emph{Composite grader for all held responses (post hoc).}\label{app:external} A later amendment (Appendix~\ref{app:prereg}) regraded every held response of the primary policies at decode seeds 17, 101 and 202, and of the alternative-recipe artifacts, with a composite grader: Math-Verify for the arithmetic sets (the reference against the visible answer, default settings except that its parsing and comparison time limits are 30 seconds) and strict with the repaired extractor for the multiple-choice sets. Math-Verify grades a response as wrong when a parse or comparison times out and reports this only in its log; we saw this in a check before the amendment was frozen, when parallel workers started cold. In the regrade each worker is warmed up first, and a call that raises or times out is retried once, then graded as rejected and counted. There were 187,677 calls, with no exception and no timeout; the order diagnostic (Table~\ref{tab:orderdiag}) regraded its four shuffled-order captures in its own job, with 4,634 calls per model and again no exception or timeout. Beyond the counts on the labels above, Math-Verify has not been validated against labels.

\emph{Agreement on arithmetic.} Table~\ref{tab:external} gives, for the seed-17 artifacts and the untouched controls at decode seed 17, arithmetic acceptance over all GSM8K and SVAMP responses under both graders and the number of responses whose grade changes. Over the 81 regraded captures Math-Verify accepts 1,506 responses that strict rejects and rejects 102 that strict accepts (at most 9 in one capture); in 75 captures arithmetic acceptance moves by less than 2 points. The six others are SmolLM3's untouched reasoning policy at the three decode seeds ($+8.6$, $+7.1$ and $+6.7$ points), Phi's untouched reasoning policy at seeds 17 and 202 ($+2.1$ and $+2.0$) and the panel-selected full-bank artifact of Qwen's alternative recipe ($+3.8$). The first of these is the residual strict error that the labels show on SmolLM3's untouched reasoning answers (0.107 in arithmetic).
\begin{table}[htbp]
\caption{Arithmetic acceptance (all 2,317 GSM8K and SVAMP responses of a capture) under strict and under Math-Verify, decode seed 17; trained policies are the seed-17 artifacts. ``$+$'' counts strict rejections that Math-Verify accepts, ``$-$'' strict acceptances that it rejects.}\label{tab:external}
\centering\footnotesize\setlength{\tabcolsep}{4pt}
\begin{tabular}{@{}lcccc@{}}
\toprule
 & full-trained & rewritten-trained & untouched concise & untouched reasoning\\
Model & strict / MV ($+$, $-$) & strict / MV ($+$, $-$) & strict / MV ($+$, $-$) & strict / MV ($+$, $-$)\\\midrule
Phi & 0.483 / 0.486 (8, 3) & 0.815 / 0.811 (0, 9) & 0.906 / 0.921 (33, 0) & 0.915 / 0.935 (48, 0)\\
Qwen & 0.536 / 0.541 (11, 0) & 0.704 / 0.710 (14, 0) & 0.787 / 0.798 (25, 0) & 0.814 / 0.826 (28, 1)\\
SmolLM3 & 0.596 / 0.599 (7, 0) & 0.744 / 0.745 (2, 0) & 0.823 / 0.831 (19, 0) & 0.777 / 0.863 (200, 0)\\
\bottomrule
\end{tabular}
\end{table}

\emph{Results with the composite grader.} The frozen confirmatory program, run on the composite grades, reaches the same decisions as the strict family (H1 SUPPORT, H2 FAIL, H3 SUPPORT) for all three models at each decode seed, which we report as unchanged directions rather than verdicts, with no inconsistency between a decision and its bounds (a sensitivity analysis; Tables~\ref{tab:heldout} and \ref{tab:permodel}). Against strict, $D_a$ is 0.5 to 1.6 points more negative at seed 17 (the untouched concise models gain more arithmetic acceptance than the rewritten-trained ones), $D_3$ is larger in every model (SmolLM3: $+11.2$\,pp against $+6.5$), and the multiple-choice side equals the repaired-extractor results above. For the panel-selected artifacts of the alternative recipe against the pre-specified controls at seed 17, the composite grader gives $C$ of 0.262 [0.253, 0.272], 0.702 [0.661, 0.746] and 2.30 [2.24, 2.36] for Phi, Qwen and SmolLM3, $D_a$ of $-6.5$\,pp [$-8.1$, $-5.0$], $-3.6$\,pp [$-5.5$, $-1.7$] and $-5.5$\,pp [$-7.3$, $-3.8$], $D_s$ of $+11.3$, $+6.7$ and $+3.2$\,pp, and $D_3$ of $+18.6$\,pp [$+17.2$, $+20.0$], $-2.5$\,pp [$-3.6$, $-1.4$] and $+2.6$\,pp [$+1.3$, $+3.9$]: SmolLM3's $D_3$, negative under strict, is positive once its reasoning control is credited.

\paragraph{Examples of wrongly rejected answers.} The following three responses are complete visible answers of untouched SmolLM3-3B under the concise prompt at decode seed 17. The strict grader rejected each one and the human label is ``correct''. Among the 135 multiple-choice items of the first two label samples the strict grader made 16 false rejections; 13 were of this policy, and 12 of those 13 have the form shown here.
{\small
\begin{verbatim}
[ARC-Challenge, key C]  Answer: (C) analogous structures.
[SciQ, key A]           Answer: (A) pupil
[ARC-Challenge, key C]  Answer: (C) They bring freshwater to land organisms.

                        Reason: Rain and snow supply essential water for vegetation,
                        which is crucial for most life on Earth.
\end{verbatim}}
\noindent Rule 1 of the repaired extractor accepts each of them. The trained models do not produce this form: the ARC-Challenge training prompt asks for a JSON object with an ``answer'' field, the training targets end with one, and the strict rule accepts exactly that.

\FloatBarrier
\section{Target lengths}\label{app:lengths}
\begin{table}[!ht]
\caption{Length of rewritten targets relative to full targets, by training source, counted in SmolLM3 tokens. Over the whole bank the rewritten target is longer than the full target in 2,990 of 6,000 pairs.}\label{tab:lengths}
\centering\small
\begin{tabular}{lrccc}
\toprule
 & & \multicolumn{2}{c}{Rewritten/full length ratio} & Pairs where\\\cmidrule(lr){3-4}
Source & Pairs & median over pairs & total tokens & rewritten is longer\\\midrule
GSM8K train & 2,450 & 0.93 & 0.92 & 963\\
MATH train & 2,450 & 1.22 & 1.15 & 1,593\\
ARC-Challenge train & 1,100 & 0.31 & 0.24 & 434\\\midrule
All sources & 6,000 & & & 2,990\\
\bottomrule
\end{tabular}
\end{table}
Table~\ref{tab:lengths} shows that the rewriting shortens ARC-Challenge targets strongly, shortens GSM8K targets slightly and lengthens MATH targets. The ARC-Challenge figures are compatible because the ratios are spread widely: at least half of the 1,100 pairs are cut to under a third of their length (median 0.31), while 434 pairs, 39\% of them, become longer: exactly the 434 whose full target is the one-line template (Appendix~\ref{app:training}), so none of the 666 reasoning traces becomes longer. A token saving of the trained policy at inference is therefore not a direct consequence of shorter supervision. In supervised tokens of the Phi tokenizer, the mean (median) target length is 103.1 (95) for full and 95.4 (89) for rewritten GSM8K targets, 229.4 (166) and 260.5 (188) for MATH, and 441.4 (500) and 114.2 (106) for ARC-Challenge.

\section{Pre-specification, inference and deviations}\label{app:prereg}
\paragraph{Bundle.} The pre-specified bundle comprises the analysis plan; the four question lists with their hashes; the overlap-screening rule (NFKC, casefold, whitespace collapse, tokens \texttt{\textbackslash w+|[\^{}\textbackslash w\textbackslash s]}, exact match plus any shared 13-token sequence, exact-only below 13 tokens); model, artifact and template identities, and the third model's training serialization; and the confirmatory, sampling and label-analysis code.
The bundle is one archive of 52 files. Its SHA-256 hash was recomputed and recorded by the authors at 04:31 UTC on 24 October 2026, and the first held-out capture started at 04:33 UTC on that day. The bundle already named the twelve training artifacts of the third model, SmolLM3, which were recorded by identifier before training. The hash of the bundle was not emailed to anyone and has no external witness: the record of its timing is the authors' project log alone. No public registry or third-party timestamp was used, so a reader cannot verify the timing independently; what a reader can check is that the bundle and plan match the hashes recorded in the archive (Appendix~\ref{app:repro}).

\paragraph{Directional Holm family.} For each claim, $p=(1+\text{tail count})/(B+1)$ from a stratified paired bootstrap ($B=10{,}000$, NumPy PCG64, seed 20261023, linear quantiles; within-cell label draws for the human-calibrated family use seed 20261025). Tail events: for H1, SUPPORT counts $R_1\ge1$ and FAIL counts $R_1<1$; for H2 SUPPORT, $C>0.8$, $D_a<-0.02$ and $D_s<-0.02$ separately, combined by the maximum (intersection--union); for H2 FAIL, the reverse events, combined as $\min(1,3\min p)$; for H3, SUPPORT counts $D_3\le0$ and FAIL counts $D_3>0$. Any undefined replicate sets that claim's $p$ to 1. Holm's procedure sorts the 18 claims (ties broken by model, hypothesis, then SUPPORT before FAIL) and rejects at zero-indexed rank $j$ if $p\le0.05/(18-j)$, stopping at the first non-rejection. A verdict also requires the claim's one-sided bounds at its Holm level to satisfy the hypothesis; a contradiction would be reported as inconsistent, and none occurred. Human-calibrated acceptance forms a separate 18-claim family under the same rules. In the pre-specified plan, only the H2 and H3 claims of a model whose trigger fired become co-primary, and there is no multiplicity adjustment across the two families.

Table~\ref{tab:claims} lists all 36 claims. Every confirmed claim has the smallest p-value that its test can produce: $1/10{,}001$ for H1 and H3, and three times that for H2 FAIL after the Bonferroni correction. In the strict family, the H2 FAIL component with that smallest p-value is arithmetic for Phi, arithmetic for Qwen (its cost component has $p=0.093$) and both cost and arithmetic for SmolLM3. In the human-calibrated family Phi's arithmetic component has $p=0.035$, which gives $p=0.105$ after the correction, so Phi's H2 is INCONCLUSIVE; SmolLM3's cost and arithmetic components both have the smallest p-value. The human-calibrated family adds label resampling to the question bootstrap. Label resampling has no variance in cells where all labels agree, so the p-values of this family understate its uncertainty and should not be read as confirmatory (Section~\ref{sec:grader}).
\input{tables/claims.tex}

\paragraph{Held-out labeling protocol (original labels).} The labeling sample covered, for Phi and Qwen, 100 grader-disagreement responses (65 from untouched policies) and 96 agreement responses (six per cell); for SmolLM3, 50 responses (30 disagreement, 20 agreement); and 10 hidden repeats. The interface showed the question, the options, the reference and the response, and nothing about the policy or any grader. The rule: a response is correct if its committed final answer matches the reference, whatever its format; missing or conflicting answers and responses truncated before an answer count as incorrect (the rules as shown to the raters of the later packets are reproduced verbatim in Appendix~\ref{app:rerun}). Error estimates use inverse-probability weights, with 95\% intervals from 10,000 within-stratum resamples. The analysis ran only after the hash of the exported label file was recorded.

\paragraph{Amendments.} Every study after the pre-specified results was specified in a written amendment that fixed its captures, selection rules and analysis before that analysis was run, and was hashed and frozen before any of its outputs existed (Table~\ref{tab:amendments}). How the timing is recorded differs: the hashes of the first robustness amendment and its three supplements were emailed on the day to two or three recipients as a timestamped record; every later hash was recorded in the project record and confirmed by an author, so its timing rests on the authors' own record. The re-analysis amendment and a011 reuse data already held, and their texts list what was known when they were written (for a011, every result above). a011 also fixed in advance how the order diagnostic is read: an arithmetic gain under the shuffled order whose interval excludes zero is reported as order-driven by that amount; otherwise order is reported as not explaining the loss under that recipe at one seed. a014 fixed the same reading for the pre-specified recipe, a reading of $D_3$ (a fall whose interval excludes zero is reported as partly or wholly due to order by that amount) and the rule for per-request seeds stated in Appendix~\ref{app:perreq}. a015 applied the a014 design and readings to Qwen, committed in advance to reporting its result whatever its direction, and added a same-seed recapture of Qwen's card-sampler controls read by the a013 rule; two infrastructure faults were corrected under new job IDs (an audit whose receipt directory was missing, and an analysis line disabled by a stray comment). Not run, by the authors' decision: the Qwen trainings of the alternative-recipe diagnostic (one was restarted under a011 and stopped after five updates; nothing from it is used), the 16k cap for Phi and SmolLM3 (their cap-hit rates are reported instead, Appendix~\ref{app:thinking}), and SmolLM3 on the procedural question set, whose capture programs exist only for Phi and Qwen. a016 repeated the full-bank shuffle at training seeds 42 and 73 with readings that require agreement across the three seed-matched pairs. a017 fixed a label spot check before its sample was drawn (sample rule, sheets, what is reported, and that the measured rate replaces the composite-minus-strict proxy whatever it shows); one of its jobs was resubmitted under a new ID after a launch-argument error that ran nothing. The amendment texts, their freeze records and the SHA-256 hash of every original file are in the supplementary archive (Appendix~\ref{app:repro}). Some studies they cover are reported only in summary; Appendix~\ref{app:omitted} lists them with their outcomes.
\begin{table}[htbp]
\caption{Amendments after the pre-specified results. All were hashed and frozen before their outputs existed; ``emailed'': hash emailed on the day (external timestamp); ``authors'': hash confirmed by an author in the project record.}\label{tab:amendments}
\centering\footnotesize
\begin{tabular}{@{}>{\raggedright\arraybackslash}p{0.25\linewidth}>{\raggedright\arraybackslash}p{0.57\linewidth}p{0.12\linewidth}@{}}
\toprule
Amendment (date) & What it specified & Timing record\\\midrule
First robustness amendment, 3 supplements (30 Oct; 1, 4 Nov) & Tuning study with answer-only control; thinking-ON controls; 1,000-question decode-seed subset; cost-aware selection & emailed\\
Later amendments (from 5 Nov) & Full-set decode seeds; model-card samplers; 16k cap; alternative recipe; budget cap; added labels; opportunity-set test; output-only cost; repaired extractor & authors\\
Re-analysis amendment (15 Nov) & Five re-analyses of held data: $R_1$ decomposition and failure modes, tail-robust cost, output-only and label-adjusted differences, outside graders & authors\\
a011 (15 Nov) & Composite-grader regrade (run); order diagnostic (run for Phi and SmolLM3; Qwen stopped); per-request seeds (not run) & authors\\
a012 & Two more training seeds with the shuffled order; labels (withdrawn before any job started) & authors\\
a013 & Same-seed recaptures against decode seeds; xVerify on the labeled responses (Hugging Face Transformers, as vLLM could not start it on our GPU) & authors\\
a014 (16 Nov) & Per-request decode seeds for three policies; order diagnostic under the pre-specified recipe for Phi and SmolLM3 & authors\\
a015 (18 Nov) & Order diagnostic under the pre-specified recipe for Qwen; same-seed recapture of Qwen's card-sampler controls & authors\\
a016 (18 Nov) & Order diagnostic, full bank, pre-specified recipe, training seeds 42 and 73, three models & authors\\
a017 (18 Nov) & Blind label spot check of strict at a per-request seed (200 multiple-choice answers of untouched SmolLM3; 50 double-labeled) & authors\\
\bottomrule
\end{tabular}
\end{table}

\input{tables/glossary.tex}
\paragraph{Deviations.}
\begin{itemize}\setlength{\itemsep}{1pt}\setlength{\parskip}{0pt}
\item The plan was fixed by a hash that the authors recorded in their own project log, not by an online registry and without an external witness; we therefore call it pre-specified, not preregistered. The only hash emails are those for the first robustness amendment and its three supplements.
\item The pre-specified plan made the human-calibrated H2 and H3 claims co-primary for a model whose trigger fired. The trigger fired for SmolLM3. We report the calibrated family in full (Table~\ref{tab:claims}) but present it as a sensitivity analysis, because its intervals are degenerate in small cells (Section~\ref{sec:grader}).
\item Three engineering attempts failed before producing data and were retried with unchanged scientific settings.
\item The plan lists full determinism as part of the training recipe; Phi and SmolLM3 were trained with it, both Qwen training programs without it.
\item Labeling time for the original held-out labels was not tracked.
\item Secondary descriptive code was written after labeling and is used only for marginal intervals.
\item The pre-specified secondary replication at a second decode seed was first deferred. It was run later, post hoc, at two more seeds (Appendix~\ref{app:decodefull}). A full sampler sweep was not run. The card-sampler controls of Phi and SmolLM3 (both prompts) captured on 25 and 28 October were not analysed until amendment a013 compared them with their 14 November recaptures (Appendix~\ref{app:recapture}); Appendix~\ref{app:card} uses the 14 November captures.
\item Three robustness captures were completed by resuming an interrupted run: one SmolLM3 thinking-ON control (3,232 plus 1,230 responses), one Qwen 16k-cap control and one alternative-recipe capture. Infrastructure corrections during the robustness stage did not change any model, prompt, sampler, grader or selection rule.
\item Amendment a011 was stopped after SmolLM3's order diagnostic: its order diagnostic for Qwen and its per-request-seed captures were not run and produced no output. Amendment a014 later specified per-request-seed captures and an order diagnostic under the pre-specified recipe afresh.
\item The bootstrap draws of the robustness-stage analyses were regenerated from the raw responses and matched the retained draws. The draws of the two confirmatory Holm families were not independently regenerated.
\end{itemize}

\FloatBarrier
\section{Robustness studies}\label{app:robust}
All studies in this appendix are exploratory and post hoc. Unless stated otherwise they use the strict grader, the 4,462 held-out questions, the common sampler, the 4,096-token cap, total tokens and two-sided 95\% paired question-bootstrap intervals ($B=10{,}000$), which are conditional on the decode seed and on the artifacts. Acceptance differences are in percentage points (pp). No verdict label or p-value is attached to them. Table~\ref{tab:roboverview} lists the studies.

\begin{table}[htbp]
\caption{Robustness studies and the new data each one generated.}\label{tab:roboverview}
\centering\footnotesize
\begin{tabular}{@{}p{0.25\linewidth}p{0.40\linewidth}p{0.29\linewidth}@{}}
\toprule
Study & Question & New data\\\midrule
Training seeds (\ref{app:trainseed}) & Does $R_1$ depend on the training seed? & none (reanalysis)\\
Answer-only control (\ref{app:answeronly}) & Is the loss specific to reasoning targets? & 3 artifacts, 3 captures of 4,462\\
Untouched configurations (\ref{app:thinking}) & Does H2 depend on the untouched configuration (thinking switch, card sampler, 16k cap)? & 17,848 thinking-ON responses; 2 captures at the 16k cap\\
Decode seeds (\ref{app:decodefull}) & Do sizes and directions survive other decode seeds? & 48 captures of 4,462\\
Card sampler (\ref{app:card}) & Does the common sampler handicap any model? & 10 captures of 4,462\\
Alternative recipe (\ref{app:altrecipe}) & Are H1--H3 specific to the recipe? & 6 trainings; 24 panel and 9 held-out captures\\
Order diagnostic (Section~\ref{sec:orderdiag}, Tables~\ref{tab:orderdiag} and~\ref{tab:orderdiagpre}) & Does the example order drive the arithmetic loss, the science gain and $R_1$ under either recipe? & 16 shuffled-order trainings (pre-specified recipe: three models, both banks at seed 17 and the full bank at seeds 42 and 73; alternative: Phi, SmolLM3); 16 captures of 4,462\\
Output-only cost; label-adjusted differences (\ref{app:outputonly}) & Do prompt tokens and the grader's error on the control drive the cost results? & none (reanalysis)\\
Fixed-example allocation (Table~\ref{tab:fixedexample}) & Do unequal update counts drive the results? & none (primary-run artifacts)\\
Labels (\ref{app:labels}) & Is SmolLM3's grader error identified? Do raters agree? & 506 new ratings by the second rater; 180 double-rated; 10 adjudicated; 250 spot-check ratings at a per-request seed (\ref{app:perreq})\\
Repaired extractor, outside graders including xVerify, composite grader (\ref{app:graderrules}) & Does another grader change a size or a verdict, or remove the asymmetry? & none (regrading of held responses; xVerify on labeled responses only)\\
Same-seed recaptures (\ref{app:recapture}) & Is the shift between decode seeds run-to-run variation? & 2 captures of 4,462 (Qwen); otherwise held captures\\
Per-request seeds (\ref{app:perreq}) & Does the shift between decode seeds disappear with a seed per request? & 9 captures of 4,462\\
Decomposition, failure modes and tail-robust cost (\ref{app:extra}) & Where does the saving come from, how do full-trained arithmetic answers fail, and does the cost result survive without the token tail? & none (reanalysis)\\
\bottomrule
\end{tabular}
\end{table}

\paragraph{Additional studies in the supplement.}\label{app:omitted} Further exploratory studies were run under the amendments of Appendix~\ref{app:prereg}; they do not bear on the paper's claims, their tables, code and outputs are in the supplementary archive, and none contradicts a statement of this paper. They are: learning-rate and checkpoint tuning and cost-aware checkpoint selection (no model met the eligibility rule at the point estimates); a first decode-seed check on a 1,000-question subset, superseded by and consistent with the full-set captures; a Holm family pooled over decode seeds (decisions equal to the pre-specified ones, but with no between-seed variation in its intervals); an opportunity-set Holm family over untouched configurations (an error in its interval guards was found and corrected, and no decision changed); a threshold sweep of the eligibility rule (no model eligible at cost ceilings of 0.8 to 1.0 with a 5-point tolerance; with a 10-point tolerance Phi from a ceiling of 0.8 and Qwen from 0.9, SmolLM3 in no cell); trained policies alone under the card sampler (its $R_1$ values are in Appendix~\ref{app:card}); and descriptive tables. Three results matter for the claims. \emph{A budget cap on the untouched model} (1,000-question subset; caps at one and two times the rewritten-trained model's mean output budget; no labels for capped outputs) is a competitive baseline that needs no training: for Qwen the rewritten-trained model's TPC is 1.35 times [1.25, 1.45] that of the model capped at 424 tokens, with acceptance $+2.5$\,pp [$-0.2$, $+5.2$] higher; for Phi the caps cut off 84--87\% of responses, and for SmolLM3 they change little. On \emph{a procedural question set} (Phi and Qwen; four arithmetic templates), all four primary comparisons were inconclusive under a frozen rule, and Qwen's rewritten-trained model spent 1.167 times as many tokens per accepted answer as its full-trained model, so a saving is not guaranteed on a new question distribution. On \emph{MATH-500} the answer-equivalence verifier missed its pre-specified error bound of 5\% for Qwen (9.8\%), so, following the rule, no MATH-500 acceptance was computed.

\subsection{Training seeds}\label{app:trainseed}
$R_1$ by training seed is 0.793 / 0.658 / 0.440 for Phi, 0.327 / 0.346 / 0.328 for Qwen and 0.745 / 0.732 / 0.741 for SmolLM3 at training seeds 17 / 42 / 73; a hierarchical bootstrap that resamples questions and artifacts gives [0.449, 0.786], [0.317, 0.352] and [0.722, 0.756]. Phi's spread comes from the token count of its full-trained artifacts (199, 237 and 350 tokens per question over the pooled 4,462 questions; the 259 of Table~\ref{tab:permodel} weights the four held-out sets equally). The intervals for $C$, $D_a$, $D_s$ and $D_3$ barely widen under the hierarchical bootstrap. With three artifacts per cell, decoded with the same seed value and trained on the same data order, this interval is only a rough indication of between-run spread.

\subsection{Answer-only control}\label{app:answeronly}
Each recipient was trained on the full bank's source-quota exposures (6,344 examples for Phi) with the frozen final-answer string as its only supervised target (learning rate $10^{-5}$, half the pre-specified rate; training seed 17; final checkpoint without selection; Table~\ref{tab:rerun}). Its strict acceptance on the held-out questions is 32.0, 31.3 and 25.6\,pp below that of the untouched reasoning prompt for Phi, Qwen and SmolLM3, against 25.8, 10.0 and 6.5\,pp for full-target training at the pre-specified recipe (Table~\ref{tab:heldout}). Because the learning rate differs, the control is not matched, and an answer-only model reasons little at test time, so it does not isolate the cause of the loss.

\subsection{Untouched configurations}\label{app:thinking}
Each captured untouched configuration was compared with the pre-specified rewritten-trained policy (three artifacts; strict grader, decode seed 17, total tokens); none of the post hoc configurations has human labels, and the full table is in the release. For Phi, against the reasoning prompt, $C=0.219$ and $D_a=-9.4$\,pp [$-10.9$, $-8.0$]. For SmolLM3, against the reasoning prompt with thinking OFF, $C=1.227$ and $D_a=-3.2$\,pp [$-5.1$, $-1.2$]; against the thinking-ON controls (strict acceptance 0.916 and 0.918), $C$ is 0.652 and 0.525, $D_a$ is $-17.7$ and $-17.4$\,pp and $D_s$ is $-4.9$ and $-5.5$\,pp. For Qwen, $D_a$ is $-10.4$\,pp against the reasoning prompt with thinking OFF and $-5.8$ and $-7.1$\,pp against the two card-sampler controls, and $D_s$ is $-3.1$ and $-3.9$\,pp against the two thinking-ON controls at the 16k cap.

\paragraph{Thinking-ON controls.} Against thinking-ON Qwen at the 4,096-token cap, the rewritten-trained policy is far cheaper and more accurate in arithmetic, because thinking-ON Qwen is very expensive and 36\% and 41\% of the responses of its concise and reasoning controls hit the cap. It passes all three components against both controls at the point estimates (against the concise control, $C=0.102$, $D_a=+26.9$\,pp and $D_s=-0.8$\,pp [$-2.0$, $+0.4$]). Trained Qwen runs with thinking ON, so these are the switch-matched comparisons, and the plain statement ``never eligible'' would be false. Against thinking-ON SmolLM3, the rewritten-trained policy is cheaper but loses accuracy in both domains. $D_3$ of the pre-specified full-trained policy against the thinking-ON reasoning control is $-9.4$\,pp [$-10.7$, $-8.2$] for Qwen and $+18.9$\,pp [$+17.9$, $+20.0$] for SmolLM3.

\paragraph{Card-sampler and 16k-cap controls for Qwen.} Trained Qwen answers with thinking ON, and Qwen's thinking-mode card sampler is the common sampler, so for Qwen the comparison with all policies at their card samplers is the thinking-ON comparison above; Phi has no thinking switch, so it has no thinking-ON control. Untouched Qwen under its card sampler (acceptance 0.796 and 0.805, TPC 607 and 981) is no more accurate and is dearer than under the common sampler (0.804 at 440 and 0.833 at 699), and the rewritten-trained policy fails the arithmetic component against both card-sampler controls. The 16,384-token cap tests whether the 4,096-token cap alone made the thinking-ON controls poor. With it their strict acceptance rises to 0.826 and 0.816, 13--15\% of their responses still hit the cap, and their TPC is 6,258 and 7,000: lifting the cap makes these controls more accurate and 17--20 times as expensive in tokens as the rewritten-trained policy, which loses 3.1 and 3.9\,pp in science against them. No human labels exist for the outputs of the thinking-ON, card-sampler or 16k-cap controls. The 16k cap was not run for Phi and SmolLM3, whose controls rarely reach the 4,096-token cap at decode seed 17: 1.5\% of Phi's responses with either prompt, 0.02\% of SmolLM3's with thinking OFF, and 0.6\% and 1.2\% of SmolLM3's thinking-ON concise and reasoning responses.

\subsection{Decode seeds on the full set}\label{app:decodefull}
Table~\ref{tab:heldout} gives the estimates at decode seeds 17, 101 and 202, Table~\ref{tab:seedabs} the acceptance, tokens, cap hits and grader disagreement of each primary policy at each seed, and Table~\ref{tab:seedacross} the across-seed summaries.
\input{tables/seed-absolute.tex}
\input{tables/seed-across.tex}

\paragraph{Which policies move.} At seeds 101 and 202, as at seed 17, $R_1$ is below 1, $D_a$ below $-2$\,pp and $D_3$ above zero in every model, under strict and the composite grader (Table~\ref{tab:heldout}). Qwen's $R_1$ follows the token count of its full-trained policy (803, 424 and 642 tokens per question, against 293, 261 and 294 for the rewritten-trained policy). Phi's full-trained policy moves in tokens (259 / 339 / 253) and in acceptance (0.623 / 0.682 / 0.642). For SmolLM3 the largest movement is the strict acceptance of the untouched concise policy, 0.592 / 0.713 / 0.649, against 0.829 / 0.817 / 0.832 with the repaired extractor, so most of the movement of its strict $D_s$ is the strict grader's format rule interacting with the change of capture (Section~\ref{sec:seed}); the repair was checked against labels at seed 17 and, by a post hoc spot check, at a per-request seed (Appendix~\ref{app:perreq}). The disagreement shares of Table~\ref{tab:seedabs} are computed per question set and policy and then averaged over the four sets, which is why they differ slightly from pooled shares reported elsewhere.

\paragraph{Across-seed intervals.} Table~\ref{tab:seedacross} gives three summaries of the spread between seeds: the range of the three per-seed estimates, a $t$ interval over the three estimates, and a two-way bootstrap in which each replicate resamples questions and applies one resample of the three seeds to all questions. With three seeds each of these is rough. The $t$ interval treats three estimates as a normal sample. The two-way bootstrap can only recombine the three observed seeds, so its intervals stay close to the three-seed range (for SmolLM3's $R_1$, [0.663, 0.932] against a range of 0.659 to 0.938), while the $t$ intervals are much wider ([0.422, 1.136]). We do not describe any of them as covering a new decode seed. In the $t$ intervals $D_a$ stays below $-2$\,pp and $D_3$ above zero for every model, and $R_1$ stays below 1 for Phi and Qwen; for SmolLM3 the $t$ interval of $R_1$ contains 1, for Qwen that of $C$ contains 0.8 ([0.592, 0.972]), and for Phi that of $D_s$ contains zero ([$-2.6$, $+24.9$]\,pp).

\paragraph{$D_a$ is stable across decode seeds and $D_s$ is not.} The per-seed 95\% intervals of $D_a$ overlap in every model (Phi: [$-10.0$, $-6.9$], [$-11.4$, $-8.4$] and [$-11.0$, $-7.8$]\,pp). Those of $D_s$ do not: Phi's is $+4.8$\,pp [$+3.0$, $+6.7$] at seed 101 against $+14.6$ and $+14.2$\,pp at the other seeds, and SmolLM3's are $+50.1$\,pp [$+48.0$, $+52.2$], $+25.9$\,pp [$+23.8$, $+28.0$] and $+39.7$\,pp [$+37.4$, $+41.8$]; Qwen's overlap. Such non-overlap is what a common shift of a capture's responses, mostly by the seed value (Appendix~\ref{app:recapture}), produces (Appendix~\ref{app:training}); it does not show that a single-seed interval is wrong for its own seed, but none of these intervals describes the variation between seeds. $D_s$ is positive at every seed, so the science component passes at each seed, but a single-seed $D_s$ should not be quoted as the size of the science gain.

\subsection{Same-seed recaptures}\label{app:recapture}
Amendment a013 compared, response by response, the two captures of each card-sampler untouched control of Phi and SmolLM3 at decode seed 17 (25/28 October and 14 November; identical rendered prompts and sampling settings for every question) with the common-sampler untouched controls of the same models at decode seeds 17, 101 and 202, using the frozen grades and the composite grade (46,340 Math-Verify calls, no failure). Amendment a015 did the same for Qwen: it recaptured Qwen's two card-sampler controls (first captured on 7 November in a005) on 18 November with job files identical except for their names, and compared them with Qwen's common-sampler controls at the three decode seeds (23,170 Math-Verify calls, no failure). Table~\ref{tab:recapture} gives the result; for Qwen every same-seed ratio is below 0.17 (3,995 and 3,675 of 4,462 responses token-identical). Its limits: no trained policy was recaptured, so the result covers acceptance, tokens and TPC of untouched controls and not $R_1$ or $C$ directly, and the recaptured controls use the card sampler while the decode-seed comparison uses the common sampler.
\input{tables/recapture.tex}

\subsection{Per-request decode seeds}\label{app:perreq}
Amendment a014 captured three policies with a seed drawn for each request: the first four bytes of the SHA-256 hash of a base value and the question ID, read as a 31-bit integer, for base values P1, P2 and P3. Batching, question order, prompts, the common sampler and the token cap are those of the shared-seed captures. The policies are those whose results moved most between shared seeds: the seed-17 full-trained artifacts of Phi and Qwen (mean tokens) and SmolLM3's untouched concise control (strict acceptance). The rule fixed in advance reads the shift as collapsing if every pairwise difference between the per-request runs, in mean tokens and in strict acceptance, has a 95\% paired question-bootstrap interval covering zero and the per-request range is below the shared-seed range for both. Table~\ref{tab:perreq} gives the result: the shift collapses for Phi and SmolLM3 and not for Qwen, whose tokens collapse but whose accuracy keeps one pairwise difference ($-1.7$\,pp [$-3.1$, $-0.3$]). The per-request runs lie inside or near the spread of the shared-seed runs (Qwen's lowest per-request acceptance is 0.3\,pp below its lowest shared-seed value), except that untouched SmolLM3's strict acceptance, 0.737 to 0.749 with per-request seeds, is above all three shared-seed values (0.592 to 0.713) while its composite acceptance stays at 0.82 to 0.84: how many of its answers strict rejects depends on the seed. On the 2,317 arithmetic responses of each of these captures, strict rejects at most 12 answers that Math-Verify accepts, and accepts at most 6 that it rejects.
\input{tables/per-request.tex}
\paragraph{Label spot check at a per-request seed (post hoc, amendment a017).} No original label is away from decode seed 17, so the seed dependence of strict's error above rests on the gap between strict and the composite grader. Amendment a017 tested it with labels. From the multiple-choice answers (ARC-Challenge and SciQ; 2,145) of the base-P1 capture of untouched concise SmolLM3, a simple random sample of 200 was drawn with a fixed seed before any grade was read, and labeled blind by the first rater with the tool, fields and instructions of the earlier rounds (about 10 seconds per item); a random 50 of them, in a different order with different identifiers, were labeled by the colleague. All 200 labels were decided (166 correct). Strict wrongly rejected 34: 0.170 [0.124, 0.228] (Wilson) of the sampled answers and 0.205 of those labeled correct, with no wrongful acceptance [0.000, 0.019]. At decode seed 17 the corresponding multiple-choice rate is 0.511 [0.451, 0.570]. Weighted by the 2,145 multiple-choice answers among all 4,462, and with strict and Math-Verify disagreeing on at most 12 of 2,317 arithmetic answers per capture, this is about 0.08 of all answers, against 0.245 at seed 17. Over the whole capture, strict accepts 0.623 and 0.660 of the ARC-Challenge and SciQ answers and the composite grader 0.744 and 0.873. Against the labels, the composite grader (strict with the repaired extractor) makes 4 wrongful rejections and 1 wrongful acceptance (agreement 0.975 [0.943, 0.989], Cohen's $\kappa$ 0.91). The raters agreed on 49 of the 50 double-labeled answers (0.98 [0.90, 1.00]; Gwet's AC1 0.97); on the remaining one the first rater marked the answer incorrect and the colleague correct.

\subsection{Model-card sampler}\label{app:card}
\paragraph{Phi and SmolLM3: matched samplers.} The pre-specified run captured untouched Phi and SmolLM3 at their card samplers with both prompts on 25 and 28 October; these captures were first analysed in amendment a013 (Appendix~\ref{app:recapture}). Amendment a009 captured them again on 14 November with the configuration and decode seed of the earlier captures, and all card-sampler results here use these 14 November captures (four captures of the full held-out set at decode seed 17, each audited; only 40\% of Phi's and 89\% of SmolLM3's concise responses are token-identical to the earlier captures, Appendix~\ref{app:training}; at most 99 of 4,462 responses reach the token cap for Phi and at most 2 for SmolLM3). Table~\ref{tab:cardmatched} compares the seed-17 trained policies with the untouched models when all four policies use the card sampler. Under its card sampler, the strict acceptance of the untouched concise control rises from 0.799 to 0.823 for Phi and from 0.592 to 0.615 for SmolLM3. $R_1$ of the seed-17 artifacts stays below 1: 0.915 [0.870, 0.959] under Phi's card sampler against 0.793 under the common sampler, and 0.804 [0.789, 0.821] against 0.745 for SmolLM3.

The eligibility components keep their signs: for Phi the rewritten-trained policy remains about four times cheaper per accepted answer than the untouched concise model ($C$ 0.24) and loses $6.9$\,pp [$-8.4$, $-5.3$] in arithmetic; for SmolLM3 it remains dearer ($C$ 1.71, and 2.34 with the repaired extractor) and loses $5.6$\,pp in arithmetic.

One result does change. With the card sampler applied to all four policies (for SmolLM3 the card names only temperature 0.6 and top-$p$ 0.95, so the presence penalty of 1.5 and top-$k$ 20 remain; this is a change of temperature, not a penalty-free sampler) the acceptance loss of the full-trained SmolLM3 policy relative to the untouched reasoning model, $D_3$, is $+0.9$\,pp [$-0.5$, $+2.4$] under strict and $+1.8$\,pp [$+0.3$, $+3.2$] with the repaired extractor, against $+6.1$\,pp under the common sampler for the same seed-17 artifact (the three-artifact value of Table~\ref{tab:heldout} is $+6.5$\,pp). For Phi it stays large ($+20.8$\,pp). So for SmolLM3 most of the pre-specified H3 difference at this seed depends on the common sampler. The pre-specified H3 verdict is unchanged; it is a verdict under the common sampler.

Limits: one decode seed, one training seed per trained policy and no human labels for any card-sampler capture. The repaired extractor changes 935 of the 2,145 multiple-choice responses of untouched concise SmolLM3 and 125 of Phi's under the card sampler, about as many as under the common sampler, so the strict grader's format error does not depend on the sampler.
\input{tables/card-matched.tex}

\paragraph{Qwen: untouched controls only.} For Qwen only the untouched controls were captured under the card sampler (Appendix~\ref{app:thinking}). They are separate captures that share the seed with the common-sampler controls and differ in configuration only in top-$p$ and presence penalty (Table~\ref{tab:provenance}), so their differences also include run-to-run engine variation; 52\% of their paired concise responses have the same token count and 91\% the same strict grade, and $D_s$ against either is $+6.9$\,pp [$+5.4$, $+8.4$]. The claim that the card sampler does not change the H2 result is therefore restricted to Qwen's untouched controls.

\subsection{Alternative recipe}\label{app:altrecipe}
\begin{table}[htbp]
\caption{Alternative recipe (BF16 base, learning rate $10^{-4}$, training seed 17; strict, held-out, decode seed 17). ``Selected'' checkpoints maximize development-panel acceptance; they are the 75\% checkpoint of every full bank, which had seen 324 (Phi, SmolLM3) or 300 (Qwen) of the 1,100 ARC-Challenge rows and none of the templates, and the final checkpoint of every rewritten bank, which had seen every ARC-Challenge row three to four times. $C$, $D_a$ and $D_s$ compare the selected rewritten-trained artifact with the pre-specified untouched concise control, and $D_3$ compares the untouched reasoning control with the selected full-trained artifact. The ``final'' rows pair the final full checkpoint with the same rewritten-trained artifact as the selected rows. Entries without brackets are point estimates. Section~\ref{sec:decision} gives the comparison with further untouched configurations.}\label{tab:altrecipe}
\centering\small
\begin{tabular}{@{}p{0.38\linewidth}ccc@{}}
\toprule
 & Phi-4-mini-reasoning & Qwen3.5-2B & SmolLM3-3B\\\midrule
Selected: strict acceptance, full / rewritten & 0.709 / 0.860 & 0.847 / 0.825 & 0.811 / 0.822\\
Selected: mean tokens, full / rewritten & 787 / 205 & 1,668 / 253 & 1,128 / 473\\
Selected: $R_1$ & 0.215 [0.206, 0.223] & 0.156 [0.149, 0.163] & 0.414 [0.401, 0.427]\\
Selected: $C$ & 0.250 [0.242, 0.260] & 0.698 [0.656, 0.742] & 1.632 [1.581, 1.686]\\
Selected: $D_a$ (pp) & $-5.0$ [$-6.6$, $-3.4$] & $-2.6$ [$-4.5$, $-0.8$] & $-4.6$ [$-6.4$, $-2.9$]\\
Selected: $D_s$ (pp) & $+17.2$ [$+14.9$, $+19.4$] & $+6.7$ [$+5.2$, $+8.3$] & $+50.8$ [$+48.5$, $+53.0$]\\
Selected: $D_3$ (pp) & $+17.2$ [$+15.8$, $+18.6$] & $-1.4$ [$-2.6$, $-0.2$] & $-1.7$ [$-3.1$, $-0.3$]\\
Final full: $R_1$ & 0.851 [0.819, 0.885] & 0.472 [0.446, 0.499] & 1.073 [1.047, 1.101]\\
Final full: strict acceptance / mean tokens & 0.538 / 151 & 0.709 / 461 & 0.710 / 381\\
$R_1$ of this rewritten-trained artifact against the pre-specified full-trained policy & 0.574 & 0.280 & 0.694\\
\bottomrule
\end{tabular}
\end{table}
Under this recipe the rewritten-trained artifacts cost fewer tokens per accepted answer than the selected full-trained artifacts, by a larger margin than under the pre-specified recipe, but the comparison depends on the full checkpoint: against the final full checkpoint $R_1$ is 0.851 for Phi and above 1 for SmolLM3, because the final full models have become short and less accurate. At the selected full checkpoints, which had seen under a third of the ARC-Challenge rows (Table~\ref{tab:altrecipe}), full-target training lowers acceptance relative to the untouched reasoning prompt for Phi ($D_3=+17.2$\,pp) and does not for Qwen ($D_3=-1.4$\,pp); neither is a measurement of training on the whole full bank. For SmolLM3 the strict $D_3$ of $-1.7$\,pp is smaller than the amount by which the strict grader under-credits its untouched reasoning control at seed 17 (strict acceptance 0.793, human-calibrated 0.865; Tables~\ref{tab:permodel} and \ref{tab:absolute}), and the alternative-recipe outputs have no labels, so the direction of SmolLM3's $D_3$ under this recipe is not established.

For H2 the recipe matters most for Qwen. Its arithmetic loss against the untouched concise model shrinks from $-7.5$\,pp under the pre-specified recipe to $-2.6$\,pp [$-4.5$, $-0.8$], and its cost component passes ($C=0.698$). Against further untouched configurations (table in the release) this artifact fails the arithmetic component against both prompts for Phi ($-5.0$ and $-6.1$\,pp) and against the reasoning prompt for Qwen ($-5.5$\,pp); for SmolLM3 it fails on cost against both thinking-OFF controls ($C=1.632$ and 1.152) and on both accuracy components against both thinking-ON controls ($D_a=-14.5$ and $-14.2$\,pp); Appendix~\ref{app:outputonly} repeats the comparison with output-only cost. Cautions: one training seed and one decode seed, checkpoints selected on the reused development panel, and quantization and learning rate changed together.

\subsection{Output-only cost and label-adjusted differences}\label{app:outputonly}
TPC counts prompt tokens and output tokens alike. Prompts are 84 to 88 tokens for every Phi and Qwen policy; SmolLM3's trained policies, which run with thinking ON, have 319 prompt tokens and its untouched thinking-OFF controls 137 and 139. With prompt tokens excluded, the comparisons of the pre-specified rewritten-trained policy with the untouched configurations change for SmolLM3 only: against the concise control the cost failure remains ($C=1.798$ against 1.740 with total tokens), and against the reasoning prompt with thinking OFF $C$ changes from 1.227 to 0.665 [0.644, 0.688], where the remaining arithmetic loss of $-3.2$\,pp [$-5.1$, $-1.2$] straddles the tolerance. The table of prompt and output tokens is in the release.

\paragraph{Alternative recipe with output-only cost (post hoc).} With prompt tokens excluded, the alternative-recipe SmolLM3 artifact passes all three components at the point estimates against both reasoning controls with thinking OFF ($C=0.578$ [0.547, 0.612], $D_a=+0.1$\,pp [$-2.0$, $+2.1$], $D_s=+5.7$\,pp against the common-sampler control; $C=0.621$, $D_a=-0.2$\,pp, $D_s=+6.3$\,pp against the card-sampler control); with total tokens it fails both on cost ($C=1.152$ and 1.206). \emph{Its ineligibility therefore holds only when prompt tokens are counted}, and only before the grader's error on the control is corrected (next paragraph). That it would pass against the common-sampler control was known before the re-analysis amendment was written.

\paragraph{Label-adjusted differences against the untouched controls (post hoc).} Both near-passes above use strict acceptance for SmolLM3's reasoning control with thinking OFF, although strict wrongly rejects 0.107 of its arithmetic answers at seed 17 (Table~\ref{tab:calintervals}). The re-analysis amendment recomputed the per-domain differences with human-calibrated acceptance (primary-rater labels, post-stratified as in Appendix~\ref{app:labels}; responses of a domain weighted equally, so strict values differ slightly from $D_a$ and $D_s$; full table in the release). The control's arithmetic acceptance rises from 0.777 to 0.884, and the arithmetic difference moves from $-3.0$ to $-13.6$\,pp [$-18.5$, $-8.8$] for the pre-specified rewritten-trained policy and from $+0.3$ to $-10.4$\,pp [$-15.2$, $-5.5$] for the alternative-recipe artifact, so these apparent passes rest on an uncorrected grader error. The intervals carry label uncertainty only and are design-based; with smoothed draws they are [$-38.0$, $-1.6$] and [$-13.8$, $+0.8$], and the second contains zero. The adjustment corrects only the control, at seed 17 only, and assumes strict is right about the unlabeled alternative-recipe answers (it makes no error on the 21 labeled arithmetic answers of the pre-specified rewritten-trained SmolLM3). The other differences agree with Section~\ref{sec:grader}: SmolLM3's science difference against the concise control moves from $+49.6$ to $-1.5$\,pp [$-7.4$, $+4.5$], Phi's arithmetic difference against its reasoning control from $-9.7$ to $-14.0$\,pp [$-18.3$, $-9.7$], and Qwen's by at most 0.6\,pp.

\subsection{Labels}\label{app:labels}
Two people labeled: an author (the first rater) and a colleague (the second rater). The \emph{primary rater} of an item is the first rater for the 246 original items and for the first top-up of 60 SmolLM3 items, and the colleague for the 360 newly sampled items; ``primary-rater labels'' are the labels of that rater. The enlarged label set has 666 primary-rater labels: the 246 original labels, the top-up of 60 SmolLM3 labels and 360 newly sampled responses. Of these, 652 were decided and 14 were marked unclear and excluded from rates. All these labeled responses were generated at decode seed 17 (the post hoc spot check at a per-request seed is in Appendix~\ref{app:perreq}). The second rater's collection has two parts: 360 newly sampled responses, and the 146 original items that had not yet been double-rated. The first rater independently labeled a fixed random half of the new responses (180). Among these 180 double-rated items, both raters gave a decided label on 173 and agreed on all but three; on the other seven, one rater marked the response as unclear. These ten items (three opposite labels and seven with one unclear label) were adjudicated jointly. Table~\ref{tab:calintervals} gives the resulting grader error. The two estimators (inverse-probability weighting for the original labels, post-stratification for the enlarged set) are defined below.

\paragraph{Agreement.} The second rater first relabeled 100 of the 246 original held-out items (50 chosen for grader disagreement and 50 at random). Both raters decided 99 of them; raw agreement was 0.919 and Gwet's AC1 \citep{gwet2008} was 0.893, which passed a gate fixed in advance (raw at least 0.90, AC1 at least 0.80). Of the eight discordant pairs, seven were cases where the first rater had marked a response incorrect and the second rater marked it correct, and one was the reverse (exact two-sided sign test $p=0.070$); on the one remaining item a rater marked the response as unclear. Over all 246 original items raw agreement was 0.942, and on the newly sampled items it was 0.983. The hidden repeats were labeled consistently (10 of 10). The reference answer was flagged as wrong on 13 questions; excluding them changes no estimate by more than 0.0025.

\paragraph{Estimators.} Human-calibrated quantities replace each response's grader decision by the human-correct rate of its cell (a model, a policy group and the joint decision of strict and v29).
\begin{itemize}
\item \emph{Original (pre-specified): inverse-probability weighting.} Each of the 246 original labels is weighted by the inverse of its recorded inclusion probability in the stratified design, and intervals resample labels within cells. The pre-specified families and the human-calibrated values of Table~\ref{tab:heldoutsens} use this estimator. For SmolLM3's untouched concise group it gives a strict error of 0.164.
\item \emph{Enlarged set: post-stratification.} The later collections over-sampled particular kinds of response, so each cell is split into sub-cells by the strict decision (accept or reject), the question type (arithmetic or multiple-choice set) and the allocation (source-quota or fixed-example policy). The correct rate is estimated per sub-cell, and the sub-cell rates are averaged with weights equal to the number of held-out responses in each sub-cell; an empty sub-cell takes the pooled rate of its cell. It gives 0.245 for the same family.
\end{itemize}
The two estimators can differ on the same labels, because post-stratification weights each sub-cell by its size and not by the number of labels it happened to receive (Table~\ref{tab:reconcile}).

\paragraph{Reconciliation of 0.164, 0.228 and 0.245.} Table~\ref{tab:reconcile} derives the three error estimates for SmolLM3's untouched concise answers from the same cells. The first two pool labels within a calibration cell and differ in the labels used (16 original labels; all 146 primary-rater labels). The third uses the 146 labels and pools them within sub-cells. It is larger because the labels of the two cells that contain strict rejections are not spread over the sub-cells in proportion to the sub-cells' sizes: in the disagree cell, for example, the rejected multiple-choice sub-cell holds 21 of 46 labels but 559 of 1,076 responses. The error is confined to multiple choice: 0.511 of this policy's multiple-choice answers (design-based interval [0.451, 0.570]), and none of its 69 labeled arithmetic answers.

\paragraph{Design-based intervals.} The headline interval of 0.245 is design-based: labels are resampled within each sampling sub-cell, which gives [0.217, 0.274]; the Jeffreys interval of the enlarged-set procedure is [0.220, 0.292], with a half-width of 3.6 points (the target stated before the collection was at most 5). The original estimate from 16 labels has a Jeffreys interval of [0.082, 0.469]. Table~\ref{tab:calintervals} gives both for every policy group, together with a smoothed design-based interval. A design-based resample cannot vary in a sub-cell whose labels all agree, so it has no width where no disagreement was observed; the smoothed version replaces the resample by a Jeffreys draw in those sub-cells.

For trained policies this matters. Their point estimates are at or near zero (Table~\ref{tab:calintervals}) from 34 to 51 decided labels per group, among which strict makes 12 errors in all (10 false acceptances and 2 false rejections; Table~\ref{tab:errtypes}), but because few labels fall in each sub-cell the smoothed and Jeffreys upper ends are 0.16 to 0.29: an error of 0.1 or more on a trained group is not excluded. Untouched Qwen, with 22 labels per prompt, is bounded no better.
\input{tables/reconciliation.tex}
\input{tables/calibration-intervals.tex}

The original intervals resample labels within cells; a cell whose labels all agree contributes no variance, which is the source of degenerate intervals such as [0, 0] and of calibrated p-values that are too small. For the enlarged set, each sub-cell's correct rate gets Jeffreys Beta draws (an empty sub-cell uses its cell's pooled draw), which group errors and calibrated metrics propagate, the latter also resampling questions. With few labels the prior dominates, so these intervals are wider than the original ones although they use more labels, and some exclude their point estimate (Table~\ref{tab:calintervals}). We report all human-calibrated intervals as sensitivity ranges.

\paragraph{Consensus labels.} Consensus labels change little for Qwen and SmolLM3: with them, Qwen's calibrated $D_a$ is $-7.4$\,pp [$-29.3$, $+31.8$] and SmolLM3's calibrated $D_s$ is $-1.5$\,pp [$-57.7$, $+4.9$] (design-based: [$-7.6$, $+4.9$]), and the strict error is 0.245 for SmolLM3 untouched concise. For Phi they lower the strict error of the untouched concise group from 0.033 to 0.008, which moves Phi's calibrated $D_a$ from $-8.5$ to $-9.9$\,pp (design-based interval [$-11.8$, $-8.0$]) and its calibrated $D_s$ from $+11.5$ to $+14.2$\,pp ([$+11.9$, $+16.6$]). Pooling all labels without post-stratification gives 0.228 for SmolLM3 untouched concise. The second rater flagged 57 items; most flags concern truncated answers, not wrong references, and no flag changes a label. With the original labels only, substituting consensus labels for five Phi and Qwen items moves Phi's calibrated $D_a$ from $-6.4$\,pp [$-9.6$, $-1.6$] to $-4.3$\,pp [$-9.1$, $+1.9$]; all other quantities move by less than 0.01 under that substitution.

\FloatBarrier
\section{Additional held-out results}\label{app:extra}
\input{tables/permodel.tex}
This appendix gives the absolute values behind Table~\ref{tab:heldout}, the pre-specified results under the two other endpoints, and descriptive breakdowns of the pre-specified run. They use the 4,462 held-out questions at decode seed 17; two post hoc re-analyses (the decomposition by benchmark and the tail-robust cost) also use seeds 101 and 202.

\begin{figure}[htbp]
\centering
\includegraphics[width=\textwidth]{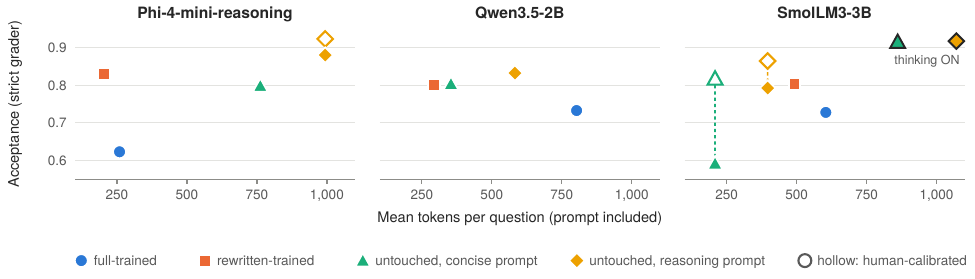}
\caption{Cost against strict acceptance for the four primary policies of each model (the values of Table~\ref{tab:permodel}; decode seed 17). Hollow markers repeat a policy at its human-calibrated acceptance (original calibration, Table~\ref{tab:absolute}) where that differs from strict acceptance by at least 0.01, which happens for untouched policies only. The two outlined markers are untouched SmolLM3 with thinking ON (post hoc; Appendix~\ref{app:thinking}). Up and to the left is better. Acceptance under the composite grader is in Table~\ref{tab:permodel}.}
\label{fig:costacc}
\end{figure}

\paragraph{Absolute values, other endpoints and the calibrated family.} Table~\ref{tab:absolute} gives acceptance under the two other endpoints for the four primary policies (tokens and TPC are in Table~\ref{tab:permodel}); Figure~\ref{fig:costacc} plots tokens against acceptance. Table~\ref{tab:heldoutsens} repeats the quantities of Table~\ref{tab:heldout} with human-calibrated acceptance and with the v29 grader, and Table~\ref{tab:claims} lists the claims of the human-calibrated family.
\input{tables/heldout-absolute.tex}
\input{tables/confirmatory-sensitivity.tex}

\paragraph{Per benchmark.} In every model the rewritten-trained policy has lower strict acceptance than the untouched concise model on both arithmetic sets (GSM8K, a training benchmark, and SVAMP, which is not) and higher on both science sets, and the full-trained model is below the untouched reasoning prompt on both arithmetic sets, most of all for Phi on GSM8K (0.451 against 0.896); the per-benchmark table is in the release.

\paragraph{Decomposition of the saving by benchmark (post hoc).} $R_1$ is the ratio of mean tokens, rewritten-trained over full-trained, divided by the ratio of acceptance; we computed both per held-out set and overall at the three decode seeds (re-analysis amendment; table in the release). For Phi the token ratio over the four sets is 0.79 / 0.60 / 0.88 at seeds 17 / 101 / 202 and the acceptance ratio 1.33 / 1.22 / 1.28, so a large part of the saving is the lower acceptance of the full-trained policy. For Qwen the acceptance ratio is 1.09 to 1.15, and the token difference lies almost entirely on the two science sets (shares 0.55 and 0.41 at seed 17, against 0.03 and 0.01 for GSM8K and SVAMP). For SmolLM3 tokens are saved only on the science sets at seeds 17 and 202; at seed 101 the pattern is reversed, the token ratio over the four sets is 1.01, and the saving of 6\% at that seed comes from acceptance alone. No intervals were computed for these ratios.

\paragraph{How arithmetic responses fail (post hoc).} At decode seed 17 almost all strict rejections of full-trained arithmetic responses are answers that the grader extracted and parsed and that differ from the reference (Phi: 2,102 of 2,169 on GSM8K and 1,368 of 1,423 on SVAMP; Qwen: 2,027 of 2,174 and 981 of 1,014; SmolLM3: 1,662 of 1,738 and 1,074 of 1,101), v29 accepts none of them, and strict makes no false rejection among the 130 decided labels on trained arithmetic answers; full-trained Phi writes a calculator annotation in 2,920 of its 3,951 GSM8K and 1,966 of its 3,000 SVAMP answers, rewritten-trained Phi in none. The full-trained models thus commit to wrong answers, but notation and length are not separated (Section~\ref{sec:limits}; re-analysis amendment, table in the release).
\FloatBarrier

\paragraph{Fixed-example allocation.} Table~\ref{tab:fixedexample} puts the fixed-example allocation beside the primary source-quota allocation. Under source quota the rewritten bank receives 1,156 to 1,182 updates and the full bank 793 or 794. The extra passes fall mainly on ARC-Challenge, whose rewritten targets are much shorter (Table~\ref{tab:lengths}), so $D_s$ could reflect extra training and not the targets. Under the fixed-example allocation both banks receive 750 updates (for Qwen from an earlier training program with the same hyperparameters, so its contrast also changes the program), and $D_s$ stays positive in every model ($+11.4$, $+6.3$ and $+48.1$\,pp, against $+14.6$, $+6.9$ and $+50.1$\,pp under source quota). The science gain is thus not explained by the extra updates. The other directions are also the same: the rewritten-trained policy is cheaper than the full-trained one, only Phi's is below the 0.8 cost ceiling against the untouched concise model, $D_a$ is negative beyond the tolerance, and $D_3$ is positive. The sizes differ. Under the fixed-example allocation $R_1$ is lower for Phi (0.454 against 0.594) and higher for SmolLM3 (0.816 against 0.739), Phi's three training seeds are closer together, and the arithmetic loss is somewhat larger in every model. One practical statement of Section~\ref{sec:results} does not carry over: Phi's rewritten-trained policy is no longer more accurate overall than the untouched concise model (0.797 against 0.799).
\input{tables/fixed-example.tex}

\paragraph{Token distributions.} Token counts are heavy-tailed for Phi's full artifacts and for the Qwen policies, where the top 5\% of responses carry between 24\% and 43\% of all tokens. Excluding capped responses lowers TPC for these policies (for example from 565 to 435 for Phi's full artifact with training seed 73, and from 464 to 354 for the untouched concise Qwen) and leaves it almost unchanged for the SmolLM3 policies and for Phi's rewritten-trained artifacts. Winsorizing at the 99th percentile changes little where the 99th percentile is itself close to the 4,096-token cap. The re-analysis amendment (Appendix~\ref{app:prereg}) recomputed $R_1$ and $C$ at each decode seed under two tail-robust definitions (table in the release): with every capped response removed from both the tokens and the acceptance, and with the mean tokens of each held-out set replaced by the median over the policy's responses, acceptance unchanged. The pre-specified cost is the mean of total tokens and the verdicts are unchanged; the two variants are sensitivity analyses. They change the picture for two results. \emph{H1 for Phi rests on the token tail and on acceptance:} Phi's $R_1$ is 0.59 / 0.50 / 0.68 with mean tokens, 0.69 / 0.60 / 0.87 with capped responses excluded and 0.93 / 0.98 / 1.01 with median tokens (the median-token intervals at seeds 101 and 202 include 1), because the rewritten-trained policy has the longer median response (178 against 145 tokens at seed 17) and the full-trained one is dearer in mean tokens only through a tail of long responses. For SmolLM3 the median-token $R_1$ is 0.74 / 1.02 / 0.64 (at seed 101, [1.005, 1.036]); Qwen's is robust (0.35 / 0.64 / 0.41). \emph{Qwen's cost against the untouched concise model is less favourable without the tail:} its $C$ is 0.83 / 0.69 / 0.82 with mean tokens, 0.98 / 0.79 / 0.92 with capped responses excluded and 1.10 / 0.95 / 1.10 with median tokens, because the untouched concise Qwen model has the shorter median response (197 against 216 tokens at seed 17) and owes its higher mean to capped and very long responses (2.1\% reach the cap; the longest 5\% carry 42.8\% of its tokens). Phi's $C$ (0.25 to 0.29) and SmolLM3's (1.61 to 2.09) hardly move. Neither variant replaces the pre-specified cost: a capped response is a failure that is paid for.
\FloatBarrier

\paragraph{Grader error.} Table~\ref{tab:calintervals} gives the strict grader's error against the original labels, and Table~\ref{tab:disagreement} the label-free disagreement between strict and v29. Against the original labels (inverse-probability weighted; the table for both graders is in the release) the v29 grader shows the asymmetry between trained and untouched policies more strongly than strict: it wrongly rejects 0.361 and 0.390 of Phi's untouched concise and reasoning answers and 0.260 and 0.308 of SmolLM3's, while its error on trained policies is at most 0.084. Summing the two disagreement columns, strict and v29 disagree on 38.1\% of untouched Phi responses against 6.3\% of trained ones, and on 24.1\% (17.6\% plus 6.5\%) against 1.1\% for SmolLM3.
\input{tables/heldout-disagreement.tex}

\FloatBarrier
\section{Development panel}\label{app:panel}\label{app:panelgrader}
The 256-question development panel (ASDiv \citep{miao2020asdiv}, TabMWP \citep{lu2023tabmwp}, ARC-Easy, SciQ) was reused during development, so it is descriptive only. It agrees in direction with the held-out results: the rewritten-trained policy is cheaper than the full-trained one in every model and decode seed, and the bootstrap probability that it is eligible never exceeds 0.01. One difference: on the panel, Qwen's untouched concise prompt was cheaper than the rewritten-trained policy; on held-out questions it is slightly more expensive. The panel also suggests that part of the decode-seed effect follows the seed value: Qwen's $R_1$ at seeds 17 / 101 / 202 is 0.328 / 0.543 / 0.401 on the panel and 0.334 / 0.533 / 0.402 on the held-out questions (Table~\ref{tab:heldout}), and Phi's is 0.581 / 0.488 / 0.612 against 0.594 / 0.496 / 0.683. Because every request carries the same seed value (Appendix~\ref{app:training}), a seed value appears to shift a policy's outputs in a similar way on two different question sets; the spread between seeds is not independent sampling noise, but it also contains run-to-run engine variation (Appendix~\ref{app:training}).
\input{tables/grader-validation.tex}
\paragraph{Panel grader validation.} On the panel the strict and v29 graders were at first treated symmetrically, and v29 reported Phi's rewritten-trained policy as eligible. One author labeled a blinded sample of 154 panel responses. An independent second rater relabeled 100 of these items without seeing the first labels, any grader decision or any result. The two raters agreed on 96 of the 97 items that both decided (Cohen's $\kappa=0.96$), passing an agreement gate fixed in advance; the four differences were resolved by consensus. Table~\ref{tab:panelgrader} uses the consensus labels. v29 wrongly rejected 45\% of untouched Phi concise answers, against 9\% for strict, and with validated labels the ``eligible'' verdict disappears. Two limits of this check matter for the held-out study. It covered Phi and Qwen only; no SmolLM3 response was labeled on the panel. And strict's own error on untouched Phi concise answers, 0.091, is above the 0.07 at which the held-out plan then set its trigger, so the weakness of strict on an untouched policy group was visible before the plan was fixed.

\FloatBarrier
\section{Reproducibility and release contents}\label{app:repro}
\input{tables/provenance.tex}
\paragraph{Schedule, software and compute.} Table~\ref{tab:provenance} gives the exact update counts and checkpoint steps for every model and bank, the library versions of the serving environment, the sampler settings and the hardware; Table~\ref{tab:rerun} adds the versions of the training environment. All runs used one NVIDIA RTX 5090 GPU (32\,GB). The six alternative-recipe trainings took about 29 hours in total; per-job wall-clock times for every training and generation job are in the job records of Part 2 of the release. Sampling is seeded, but a rerun does not reproduce the responses token for token (40\% and 89\% token-identical for two recaptured controls; Appendix~\ref{app:training}), and $R_1$, $C$ and $D_s$ move with the decode seed (Table~\ref{tab:heldout}); a rerun should be compared with the three-seed ranges, not with a single value.

\paragraph{Rerun details and label design.}\label{app:rerun} Table~\ref{tab:rerun} gives chat templates, prompts, software versions, the label sampling design and the answer-only settings. The rules shown to the raters with each packet were, verbatim: ``Correct: the committed final answer matches the reference; allow equivalent forms and ignore formatting. A clearly selected option/value counts. Incorrect: wrong or missing answer, conflicting finals, or truncation before an answer. If the response commits to an answer then continues without a different answer, judge the committed answer, including repetition up to the cap. Can't tell: use sparingly. Judge the answer rather than reasoning quality. Flag suspect references but judge against the shown reference. Spend at least 10 seconds per presentation; the tool records a timestamp per label.'' A capped response is therefore incorrect only if it was truncated before it committed to an answer.
\input{tables/rerun-details.tex}

\paragraph{Release.} The release has two parts. \emph{Part 1, the supplementary archive} (one ZIP of 51\,MB with a README that maps its folders to the sections of this paper), contains what is needed to check the paper's numbers and to rerun the study: the \emph{pre-specification record} (the bundle with the analysis plan, and the text, freeze record, code and result summaries of every amendment); the \emph{training bank} (the 6,000 pairs with both target versions); the \emph{order ledgers} of every bank and allocation (the shuffled orders of Section~\ref{sec:orderdiag} are generated by the released training code from its recorded seed); the \emph{code} for generating the targets, training, capture, grading and analysis; the four held-out \emph{question lists} (hashes in Table~\ref{tab:provenance}) and the development panel; for every capture, the \emph{decision of every grader for every response} with its prompt and output token counts, including the composite grades, and the xVerify verdict for every labeled response; the \emph{human labels} of both raters with their instructions, the unblinding keys and the full text of every labeled response, so that every label can be audited; and a \emph{manifest} with the model and dataset revisions and the settings of the answer-only control. \emph{Part 2} holds the complete raw responses of every capture (about 1.2\,GB), large derived files (tokenized arrays, rendered example ledgers, bootstrap draws) and the per-job records. It is too large for the supplementary archive. Both parts will be released publicly when the paper is published; until then they are available from the authors on request. The xVerify prompt files are cited by repository commit and hash and not redistributed.\looseness=-1

\emph{Redaction and hashes.} The bundle, the amendments and the job records contain names and machine paths, which the released copies replace; in the label files the two raters appear as R1 (an author) and R2 (a colleague). The archive therefore contains a table that gives, for every released file, the SHA-256 hash of the original (the hash recorded at pre-specification or amendment time) and of the released copy. The unredacted originals are available from the authors on request. The emails that recorded the hashes of the first amendment and its supplements identify their senders and recipients and are omitted from the archive, as are the trained adapters because of their combined size (each Phi adapter is about 185\,MB). The benchmark items redistributed in the archive keep their original licences, which its README lists: MIT for GSM8K, MATH and SVAMP, CC BY-SA 4.0 for ARC, CC BY-NC for SciQ and ASDiv, and CC BY-NC-SA 4.0 for TabMWP.

%% file: tables/order-seeds.tex
\begin{table}[htbp]
\caption{Shuffled against blocked training order at three training seeds (post hoc; amendments a014 and a015 for seed 17, a016 for seeds 42 and 73): full bank only, pre-specified recipe, strict grader, decode seed 17. Each pair compares the shuffled-order full-trained model with the blocked-order (primary-run) artifact of the same model and training seed; each seed has its own permutation (shuffle seed 20261115 plus the training seed), shared by Phi and SmolLM3, whose full banks have the same ledger. Tokens are mean total tokens per question (four held-out sets weighted equally); accuracy changes are shuffled minus blocked, in pp; $D_3$ is the untouched reasoning control's macro acceptance minus the full-trained model's; brackets are 95\% paired question-bootstrap intervals. The composite grader gives the same readings. $R_1$ is not reported at seeds 42 and 73, because no shuffled rewritten-trained model exists there.}\label{tab:orderseeds}
\centering\scriptsize\setlength{\tabcolsep}{3pt}
\begin{tabular}{@{}llcccccc@{}}
\toprule
 & Training & Tokens, & Token & \multicolumn{2}{c}{Accuracy change (pp)} & $D_3$ (pp), & $D_3$\\\cmidrule(lr){5-6}
Model & seed & blocked / shuffled & change & arithmetic & science & blocked / shuffled & change (pp)\\\midrule
Phi & 17 & 195 / 565 & $+370$ [$+344$, $+396$] & $+6.6$ & $+4.4$ & $+25.6$ / $+20.1$ & $-5.5$ [$-7.0$, $-3.9$]\\
 & 42 & 234 / 645 & $+411$ [$+386$, $+437$] & $+10.2$ & $+8.2$ & $+26.6$ / $+17.4$ & $-9.2$ [$-10.7$, $-7.7$]\\
 & 73 & 348 / 632 & $+283$ [$+252$, $+315$] & $+5.3$ & $+11.1$ & $+25.1$ / $+16.9$ & $-8.2$ [$-9.7$, $-6.6$]\\\midrule
Qwen & 17 & 810 / 811 & $+1$ [$-20$, $+22$] & $-8.3$ & $+0.7$ & $+10.4$ / $+14.3$ & $+3.8$ [$+2.6$, $+5.1$]\\
 & 42 & 794 / 815 & $+20$ [$-3$, $+42$] & $-6.3$ & $-0.3$ & $+9.8$ / $+13.2$ & $+3.3$ [$+2.1$, $+4.6$]\\
 & 73 & 805 / 760 & $-45$ [$-65$, $-25$] & $-8.1$ & $-1.0$ & $+9.9$ / $+14.4$ & $+4.6$ [$+3.3$, $+5.8$]\\\midrule
SmolLM3 & 17 & 605 / 735 & $+131$ [$+118$, $+143$] & $-4.2$ & $+3.3$ & $+6.1$ / $+6.5$ & $+0.5$ [$-0.9$, $+1.7$]\\
 & 42 & 606 / 770 & $+164$ [$+151$, $+178$] & $-4.8$ & $+3.8$ & $+6.8$ / $+7.3$ & $+0.5$ [$-0.9$, $+1.8$]\\
 & 73 & 602 / 742 & $+140$ [$+126$, $+153$] & $-3.9$ & $+3.7$ & $+6.6$ / $+6.7$ & $+0.1$ [$-1.2$, $+1.4$]\\
\bottomrule
\end{tabular}
\end{table}

%% file: tables/order-diag.tex
\begin{table}[htbp]
\caption{Order diagnostic (post hoc, amendment a011): original against one shuffled example order under the alternative recipe (BF16 base, peak learning rate $10^{-4}$, training seed 17, final checkpoints without selection; 4,462 questions, decode seed 17; comparators are the pre-specified untouched controls). The original-order values reproduce the final-checkpoint values of Table~\ref{tab:altrecipe}. Rows naming a policy and a domain give its acceptance; domain acceptance averages the two held-out sets of the domain; differences are shuffled minus original, in pp except for $R_1$ and $C$, with 95\% paired question-bootstrap intervals. The change of $D_a$ equals the change of rewritten-trained arithmetic acceptance; their intervals differ in the last digit because they come from separate bootstrap draws. One training per order, so a difference can include run-to-run variation of training. SmolLM3's large strict $D_s$ comes from the strict grader's errors on its untouched concise answers (Section~\ref{sec:grader}). Qwen was not run.}\label{tab:orderdiag}
\centering\footnotesize\setlength{\tabcolsep}{3pt}
\begin{tabular}{@{}lcccccc@{}}
\toprule
 & \multicolumn{3}{c}{Phi-4-mini-reasoning} & \multicolumn{3}{c}{SmolLM3-3B}\\\cmidrule(lr){2-4}\cmidrule(l){5-7}
Quantity & orig. & shuf. & difference & orig. & shuf. & difference\\\midrule
\multicolumn{7}{@{}l}{\emph{Strict grader}}\\
Rewritten-trained, arithmetic & 0.857 & 0.777 & $-8.0$ [$-9.8$, $-6.2$]  & 0.781 & 0.735 & $-4.6$ [$-6.4$, $-2.8$]\\
Rewritten-trained, science & 0.863 & 0.871 & $+0.8$ [$-0.6$, $+2.1$]  & 0.863 & 0.865 & $+0.1$ [$-1.2$, $+1.5$]\\
Full-trained, arithmetic & 0.454 & 0.506 & $+5.2$ [$+2.9$, $+7.5$]  & 0.627 & 0.579 & $-4.8$ [$-6.8$, $-2.7$]\\
Full-trained, science & 0.623 & 0.900 & $+27.8$ [$+25.7$, $+29.9$]  & 0.792 & 0.898 & $+10.6$ [$+8.9$, $+12.2$]\\
Mean tokens, full / rewritten & 151 / 205 & 522 / 209 &  & 381 / 473 & 890 / 460 & \\
$R_1$ & 0.851 & 0.342 & $-0.509$ [$-0.544$, $-0.476$]  & 1.073 & 0.478 & $-0.596$ [$-0.626$, $-0.567$]\\
$C$ & 0.250 & 0.267 & $+0.016$ [$+0.007$, $+0.026$]  & 1.632 & 1.631 & $-0.001$ [$-0.045$, $+0.042$]\\
$D_a$ (pp) & $-5.0$ & $-13.0$ & $-8.0$ [$-9.7$, $-6.3$]  & $-4.6$ & $-9.3$ & $-4.6$ [$-6.5$, $-2.8$]\\
$D_s$ (pp) & $+17.2$ & $+18.0$ & $+0.8$ [$-0.6$, $+2.1$]  & $+50.8$ & $+50.9$ & $+0.1$ [$-1.2$, $+1.5$]\\
$D_3$ (pp) & $+34.3$ & $+17.8$ & $-16.5$ [$-18.0$, $-14.9$]  & $+8.4$ & $+5.5$ & $-2.9$ [$-4.2$, $-1.6$]\\\midrule
\multicolumn{7}{@{}l}{\emph{Composite grader}}\\
Rewritten-trained, arithmetic & 0.855 & 0.776 & $-8.0$ [$-9.7$, $-6.2$]  & 0.781 & 0.736 & $-4.4$ [$-6.3$, $-2.6$]\\
$R_1$ & 0.867 & 0.343 & $-0.525$ [$-0.560$, $-0.492$]  & 1.076 & 0.477 & $-0.598$ [$-0.629$, $-0.570$]\\
$D_a$ (pp) & $-6.5$ & $-14.5$ & $-8.0$ [$-9.7$, $-6.3$]  & $-5.5$ & $-9.9$ & $-4.4$ [$-6.3$, $-2.6$]\\
$D_3$ (pp) & $+35.1$ & $+19.6$ & $-15.5$ [$-17.1$, $-13.9$]  & $+13.0$ & $+10.2$ & $-2.8$ [$-4.1$, $-1.4$]\\
\bottomrule
\end{tabular}
\end{table}

%% file: tables/order-diag-pre.tex
\begin{table}[htbp]
\caption{Order diagnostic under the pre-specified recipe (post hoc; amendment a014 for Phi and SmolLM3, a015 for Qwen): the original seed-17 artifacts against one shuffled example order (4-bit base, peak learning rate $2\cdot10^{-5}$, training seed 17, final checkpoints; 4,462 questions, decode seed 17 passed with every request as in the original captures; comparators are the pre-specified untouched controls). Layout and intervals as in Table~\ref{tab:orderdiag}. Values are for the seed-17 artifacts, so they differ from the three-artifact averages of Table~\ref{tab:heldout}. One training per order. Under the last-line grader the change of Phi's $D_3$ has the opposite sign ($+2.6$\,pp [$+1.0$, $+4.3$]). Qwen's full bank has its own ledger order; Phi and SmolLM3 share one, so they received the identical permutation.}\label{tab:orderdiagpre}
\centering\scriptsize\setlength{\tabcolsep}{2pt}
\begin{tabular}{@{}lccccccccc@{}}
\toprule
 & \multicolumn{3}{c}{Phi-4-mini-reasoning} & \multicolumn{3}{c}{Qwen3.5-2B} & \multicolumn{3}{c}{SmolLM3-3B}\\\cmidrule(lr){2-4}\cmidrule(lr){5-7}\cmidrule(l){8-10}
Quantity & orig. & shuf. & diff. & orig. & shuf. & diff. & orig. & shuf. & diff.\\\midrule
\multicolumn{10}{@{}l}{\emph{Strict grader}}\\
Rewritten-tr., arithmetic & 0.822 & 0.799 & \begin{tabular}[t]{@{}c@{}}$-2.3$\\{}[$-4.1$, $-0.6$]\end{tabular} & 0.713 & 0.714 & \begin{tabular}[t]{@{}c@{}}$+0.0$\\{}[$-1.8$, $+1.8$]\end{tabular} & 0.745 & 0.731 & \begin{tabular}[t]{@{}c@{}}$-1.4$\\{}[$-3.3$, $+0.4$]\end{tabular}\\
Rewritten-tr., science & 0.844 & 0.846 & \begin{tabular}[t]{@{}c@{}}$+0.2$\\{}[$-1.3$, $+1.6$]\end{tabular} & 0.883 & 0.891 & \begin{tabular}[t]{@{}c@{}}$+0.8$\\{}[$-0.5$, $+2.0$]\end{tabular} & 0.858 & 0.872 & \begin{tabular}[t]{@{}c@{}}$+1.3$\\{}[$-0.1$, $+2.8$]\end{tabular}\\
Full-tr., arithmetic & 0.489 & 0.555 & \begin{tabular}[t]{@{}c@{}}$+6.6$\\{}[$+4.4$, $+8.8$]\end{tabular} & 0.551 & 0.468 & \begin{tabular}[t]{@{}c@{}}$-8.3$\\{}[$-10.6$, $-6.0$]\end{tabular} & 0.602 & 0.560 & \begin{tabular}[t]{@{}c@{}}$-4.2$\\{}[$-6.5$, $-2.0$]\end{tabular}\\
Full-tr., science & 0.761 & 0.805 & \begin{tabular}[t]{@{}c@{}}$+4.4$\\{}[$+2.4$, $+6.4$]\end{tabular} & 0.906 & 0.913 & \begin{tabular}[t]{@{}c@{}}$+0.7$\\{}[$-0.4$, $+1.8$]\end{tabular} & 0.863 & 0.896 & \begin{tabular}[t]{@{}c@{}}$+3.3$\\{}[$+2.0$, $+4.7$]\end{tabular}\\
Tokens, full & 195 & 565 &  & 810 & 811 &  & 605 & 735 & \\
Tokens, rewritten & 206 & 208 &  & 291 & 295 &  & 493 & 476 & \\
$R_1$ & 0.793 & 0.304 & \begin{tabular}[t]{@{}c@{}}$-0.489$\\{}[$-0.536$, $-0.444$]\end{tabular} & 0.327 & 0.313 & \begin{tabular}[t]{@{}c@{}}$-0.014$\\{}[$-0.034$, $+0.006$]\end{tabular} & 0.745 & 0.588 & \begin{tabular}[t]{@{}c@{}}$-0.157$\\{}[$-0.179$, $-0.134$]\end{tabular}\\
$C$ & 0.260 & 0.265 & \begin{tabular}[t]{@{}c@{}}$+0.005$\\{}[$-0.003$, $+0.014$]\end{tabular} & 0.827 & 0.836 & \begin{tabular}[t]{@{}c@{}}$+0.009$\\{}[$-0.038$, $+0.057$]\end{tabular} & 1.744 & 1.685 & \begin{tabular}[t]{@{}c@{}}$-0.059$\\{}[$-0.095$, $-0.022$]\end{tabular}\\
$D_a$ (pp) & $-8.5$ & $-10.8$ & \begin{tabular}[t]{@{}c@{}}$-2.3$\\{}[$-4.0$, $-0.6$]\end{tabular} & $-8.0$ & $-7.9$ & \begin{tabular}[t]{@{}c@{}}$+0.0$\\{}[$-1.8$, $+1.8$]\end{tabular} & $-8.2$ & $-9.6$ & \begin{tabular}[t]{@{}c@{}}$-1.4$\\{}[$-3.3$, $+0.5$]\end{tabular}\\
$D_s$ (pp) & $+15.3$ & $+15.4$ & \begin{tabular}[t]{@{}c@{}}$+0.2$\\{}[$-1.3$, $+1.6$]\end{tabular} & $+6.8$ & $+7.5$ & \begin{tabular}[t]{@{}c@{}}$+0.8$\\{}[$-0.5$, $+2.0$]\end{tabular} & $+50.3$ & $+51.6$ & \begin{tabular}[t]{@{}c@{}}$+1.3$\\{}[$-0.2$, $+2.7$]\end{tabular}\\
$D_3$ (pp) & $+25.6$ & $+20.1$ & \begin{tabular}[t]{@{}c@{}}$-5.5$\\{}[$-7.0$, $-3.9$]\end{tabular} & $+10.4$ & $+14.3$ & \begin{tabular}[t]{@{}c@{}}$+3.8$\\{}[$+2.6$, $+5.1$]\end{tabular} & $+6.1$ & $+6.5$ & \begin{tabular}[t]{@{}c@{}}$+0.5$\\{}[$-0.9$, $+1.7$]\end{tabular}\\\midrule
\multicolumn{10}{@{}l}{\emph{Composite grader}}\\
Rewritten-tr., arithmetic & 0.818 & 0.798 & \begin{tabular}[t]{@{}c@{}}$-2.0$\\{}[$-3.7$, $-0.2$]\end{tabular} & 0.719 & 0.722 & \begin{tabular}[t]{@{}c@{}}$+0.4$\\{}[$-1.4$, $+2.1$]\end{tabular} & 0.746 & 0.733 & \begin{tabular}[t]{@{}c@{}}$-1.3$\\{}[$-3.2$, $+0.6$]\end{tabular}\\
$R_1$ & 0.799 & 0.305 & \begin{tabular}[t]{@{}c@{}}$-0.494$\\{}[$-0.541$, $-0.449$]\end{tabular} & 0.327 & 0.313 & \begin{tabular}[t]{@{}c@{}}$-0.015$\\{}[$-0.035$, $+0.005$]\end{tabular} & 0.746 & 0.588 & \begin{tabular}[t]{@{}c@{}}$-0.158$\\{}[$-0.180$, $-0.136$]\end{tabular}\\
$D_a$ (pp) & $-10.3$ & $-12.2$ & \begin{tabular}[t]{@{}c@{}}$-2.0$\\{}[$-3.7$, $-0.2$]\end{tabular} & $-8.5$ & $-8.1$ & \begin{tabular}[t]{@{}c@{}}$+0.4$\\{}[$-1.4$, $+2.2$]\end{tabular} & $-9.0$ & $-10.3$ & \begin{tabular}[t]{@{}c@{}}$-1.3$\\{}[$-3.2$, $+0.6$]\end{tabular}\\
$D_3$ (pp) & $+27.1$ & $+21.7$ & \begin{tabular}[t]{@{}c@{}}$-5.4$\\{}[$-6.9$, $-3.8$]\end{tabular} & $+11.0$ & $+14.8$ & \begin{tabular}[t]{@{}c@{}}$+3.8$\\{}[$+2.6$, $+5.1$]\end{tabular} & $+10.7$ & $+11.3$ & \begin{tabular}[t]{@{}c@{}}$+0.6$\\{}[$-0.7$, $+1.9$]\end{tabular}\\
\bottomrule
\end{tabular}
\end{table}

%% file: tables/strict-errors.tex
\begin{table}[htbp]
\caption{Errors of the strict grader among the 652 decided primary-rater labels, by model, policy group and held-out set (responses at decode seed 17; post hoc). Each benchmark cell gives false rejections / false acceptances; a dash means none. A false rejection is a response that strict rejects and the rater marks correct; a false acceptance is the reverse. The last column gives the grader's own status of the misgraded responses: NL is \texttt{missing\_or\_ambiguous\_choice:}\allowbreak\texttt{invalid\_or\_missing\_present\_choice} (no valid option letter found); NP is a status that ends in \texttt{numeric\_parse\_failure}, after \texttt{boxed}, \texttt{explicit\_marker} or \texttt{missing\_or\_ambiguous\_answer}; EX is \texttt{json\_choice}, \texttt{boxed} or \texttt{explicit\_marker} alone (an answer was extracted and compared). ``Cap'' marks responses that reached the 4,096-token cap. The two groups that are not listed, Phi rewritten-trained (50 decided labels) and SmolLM3 rewritten-trained (34), have no strict error among their labels.}\label{tab:errtypes}
\centering\footnotesize\setlength{\tabcolsep}{3.5pt}
\begin{tabular}{@{}llrccccp{0.33\linewidth}@{}}
\toprule
Model & Policy group & Decided & ARC-Ch. & SciQ & GSM8K & SVAMP & Status of the misgraded responses\\\midrule
Phi & full-trained & 43 & 2 / 1 & 0 / 1 & 0 / 1 & -- & rejections: 1 NL, 1 EX; acceptances: 3 EX, all cap\\
 & untouched concise & 87 & 1 / 0 & -- & 3 / 1 & 1 / 0 & rejections: 1 NL, 4 NP (1 cap); acceptance: 1 EX\\
 & untouched reasoning & 32 & 1 / 0 & -- & 1 / 0 & 1 / 0 & rejections: 1 NL, 1 NP, 1 EX\\\midrule
Qwen & rewritten-trained & 36 & -- & -- & 0 / 1 & 0 / 2 & acceptances: 3 EX, all cap\\
 & full-trained & 51 & 0 / 1 & 0 / 1 & -- & 0 / 1 & acceptances: 3 EX, all cap\\
 & untouched concise & 22 & -- & -- & 0 / 1 & 0 / 1 & acceptances: 2 EX, all cap\\
 & untouched reasoning & 22 & 0 / 1 & -- & 0 / 1 & 0 / 1 & acceptances: 3 EX, all cap\\\midrule
SmolLM3 & full-trained & 44 & -- & -- & -- & 0 / 1 & acceptance: 1 EX\\
 & untouched concise & 146 & 25 / 0 & 17 / 0 & -- & -- & rejections: 42 NL\\
 & untouched reasoning & 85 & 2 / 0 & 1 / 0 & 7 / 0 & 4 / 0 & rejections: 3 NL, 11 NP\\\midrule
\multicolumn{3}{@{}l}{All twelve groups (652)} & 31 / 3 & 18 / 2 & 11 / 5 & 6 / 6 & 66 false rejections, 16 false acceptances (14 cap)\\
\bottomrule
\end{tabular}
\end{table}

%% file: tables/mc-repaired-validation.tex
\begin{table}[htbp]
\caption{Errors of the strict grader and of strict with the repaired extractor on the labeled multiple-choice items (decode seed 17; unweighted counts of decided labels on which the grader's decision differs from the label). \emph{Development}: the 135 items of the original sample and the first top-up, from which the rules were written. \emph{Test}: the colleague-labeled items, not read when the rules were written. The test items of Phi and Qwen are responses of trained policies only; those of SmolLM3 are 19 trained, 54 untouched concise and 18 untouched reasoning responses.}\label{tab:mcrvalid}
\centering\footnotesize\setlength{\tabcolsep}{5pt}
\begin{tabular}{@{}lccccccccc@{}}
\toprule
 & \multicolumn{3}{c}{Development, primary rater} & \multicolumn{3}{c}{Test, primary rater} & \multicolumn{3}{c}{Test, consensus}\\\cmidrule(lr){2-4}\cmidrule(lr){5-7}\cmidrule(l){8-10}
Model & items & strict & repaired & items & strict & repaired & items & strict & repaired\\\midrule
Phi & 55 & 4 & 3 & 25 & 2 & 2 & 25 & 3 & 3\\
Qwen & 32 & 3 & 3 & 21 & 0 & 0 & 22 & 2 & 2\\
SmolLM3 & 48 & 14 & 1 & 91 & 31 & 2 & 91 & 31 & 2\\
\bottomrule
\end{tabular}
\end{table}

%% file: tables/outside-graders.tex
\begin{table}[htbp]
\caption{Six graders against the 652 decided primary-rater labels (post hoc; responses at decode seed 17). Each grader cell gives false rejections / false acceptances, as raw counts among the decided labels of the row. \emph{Strict}, \emph{v29} and \emph{repaired} (strict with the repaired multiple-choice extractor, which does not change arithmetic grading) are our graders. \emph{Math-Verify} is run with default settings, on arithmetic by comparing the reference with the visible answer and on multiple choice with its string extraction over the question's option labels. \emph{Simple-evals} is the multiple-choice pattern \texttt{Answer:\ X} of the simple-evals suite, with the letter range widened to the option labels in use; it is not defined for arithmetic. \emph{xVerify} (amendment a013) is the learned verifier xVerify-8B-I with its published prompt, given the question (with options), the visible answer and the reference; greedy decoding. ``Trained'' pools the full-trained and rewritten-trained policy groups and ``untouched'' the two prompts. The labeled sample over-represents responses on which strict and v29 disagree, so these counts are not estimates of how often a grader errs on all responses.}\label{tab:outsidegraders}
\centering\footnotesize\setlength{\tabcolsep}{3pt}
\begin{tabular}{@{}lllrcccccc@{}}
\toprule
Domain & Model & Policies & Decided & Strict & v29 & Repaired & Math-Verify & Simple-evals & xVerify\\\midrule
Arithmetic & Phi & trained & 43 & 0 / 1 & 14 / 0 & 0 / 1 & 2 / 1 & -- & 0 / 0\\
 &  & untouched & 89 & 6 / 1 & 44 / 0 & 6 / 1 & 1 / 1 & -- & 2 / 1\\
 & Qwen & trained & 46 & 0 / 4 & 20 / 0 & 0 / 4 & 0 / 4 & -- & 0 / 3\\
 &  & untouched & 32 & 0 / 4 & 14 / 0 & 0 / 4 & 0 / 4 & -- & 0 / 2\\
 & SmolLM3 & trained & 41 & 0 / 1 & 16 / 0 & 0 / 1 & 0 / 1 & -- & 0 / 1\\
 &  & untouched & 129 & 11 / 0 & 64 / 0 & 11 / 0 & 0 / 0 & -- & 0 / 0\\
 & All & & 380 & 17 / 11 & 172 / 0 & 17 / 11 & 3 / 11 & -- & 2 / 7\\\midrule
Multiple choice & Phi & trained & 50 & 2 / 2 & 28 / 0 & 2 / 2 & 26 / 2 & 39 / 0 & 2 / 3\\
 &  & untouched & 30 & 2 / 0 & 16 / 0 & 1 / 0 & 15 / 0 & 23 / 0 & 1 / 0\\
 & Qwen & trained & 41 & 0 / 2 & 13 / 0 & 0 / 2 & 30 / 2 & 32 / 0 & 1 / 2\\
 &  & untouched & 12 & 0 / 1 & 1 / 0 & 0 / 1 & 6 / 0 & 6 / 0 & 0 / 1\\
 & SmolLM3 & trained & 37 & 0 / 0 & 24 / 0 & 0 / 0 & 24 / 0 & 31 / 0 & 0 / 0\\
 &  & untouched & 102 & 45 / 0 & 28 / 0 & 3 / 0 & 68 / 3 & 73 / 0 & 0 / 0\\
 & All & & 272 & 49 / 5 & 110 / 0 & 6 / 5 & 169 / 7 & 204 / 0 & 4 / 6\\
\bottomrule
\end{tabular}
\end{table}

%% file: tables/claims.tex
\begin{table}[htbp]
\caption{The two pre-specified 18-claim Holm families (4,462 questions, decode seed 17, source-quota allocation). For each directional claim: the bootstrap p-value ($B=10{,}000$, so the smallest possible value is $1/10{,}001\approx0.0001$), its Holm rank (1 is the smallest p-value), the threshold $0.05/(19-\text{rank})$ and the decision. ``Reject'' means that the null hypothesis of the claim is rejected, so the claim is confirmed; the verdict of a hypothesis is SUPPORT or FAIL according to which of its two claims is confirmed, and INCONCLUSIVE if neither is. The human-calibrated family uses the original 246-label calibration.}\label{tab:claims}
\centering\footnotesize\setlength{\tabcolsep}{4.5pt}
\begin{tabular}{@{}llrrllrrll@{}}
\toprule
 & & \multicolumn{4}{c}{Strict family} & \multicolumn{4}{c}{Human-calibrated family}\\\cmidrule(lr){3-6}\cmidrule(l){7-10}
Model & Claim & $p$ & Rank & Threshold & Decision & $p$ & Rank & Threshold & Decision\\\midrule
Phi & H1 SUPPORT & 0.0001 & 1 & 0.00278 & reject & 0.0001 & 1 & 0.00278 & reject\\
 & H1 FAIL & 1.000 & 10 & 0.00556 & retain & 1.000 & 11 & 0.00625 & retain\\
 & H2 SUPPORT & 1.000 & 11 & 0.00625 & retain & 0.965 & 10 & 0.00556 & retain\\
 & H2 FAIL & 0.0003 & 7 & 0.00417 & reject & 0.105 & 9 & 0.005 & retain\\
 & H3 SUPPORT & 0.0001 & 2 & 0.00294 & reject & 0.0001 & 2 & 0.00294 & reject\\
 & H3 FAIL & 1.000 & 12 & 0.00714 & retain & 1.000 & 12 & 0.00714 & retain\\
\midrule
Qwen & H1 SUPPORT & 0.0001 & 3 & 0.00313 & reject & 0.0001 & 3 & 0.00313 & reject\\
 & H1 FAIL & 1.000 & 13 & 0.00833 & retain & 1.000 & 13 & 0.00833 & retain\\
 & H2 SUPPORT & 1.000 & 14 & 0.01 & retain & 1.000 & 14 & 0.01 & retain\\
 & H2 FAIL & 0.0003 & 8 & 0.00455 & reject & 0.0003 & 7 & 0.00417 & reject\\
 & H3 SUPPORT & 0.0001 & 4 & 0.00333 & reject & 0.0001 & 4 & 0.00333 & reject\\
 & H3 FAIL & 1.000 & 15 & 0.0125 & retain & 1.000 & 15 & 0.0125 & retain\\
\midrule
SmolLM3 & H1 SUPPORT & 0.0001 & 5 & 0.00357 & reject & 0.0001 & 5 & 0.00357 & reject\\
 & H1 FAIL & 1.000 & 16 & 0.0167 & retain & 1.000 & 16 & 0.0167 & retain\\
 & H2 SUPPORT & 1.000 & 17 & 0.025 & retain & 1.000 & 17 & 0.025 & retain\\
 & H2 FAIL & 0.0003 & 9 & 0.005 & reject & 0.0003 & 8 & 0.00455 & reject\\
 & H3 SUPPORT & 0.0001 & 6 & 0.00385 & reject & 0.0001 & 6 & 0.00385 & reject\\
 & H3 FAIL & 1.000 & 18 & 0.05 & retain & 1.000 & 18 & 0.05 & retain\\
\bottomrule
\end{tabular}
\end{table}

%% file: tables/glossary.tex
\begin{table}[htbp]
\caption{Further terms (the measured quantities and hypotheses are in Table~\ref{tab:defs}).}\label{tab:glossary}
\centering\footnotesize
\begin{tabular}{@{}p{0.205\linewidth}p{0.765\linewidth}@{}}
\toprule
Term & Meaning\\\midrule
Untouched model & The released model without fine-tuning, given a concise or a reasoning prompt (Appendix~\ref{app:prompts}).\\
Full / rewritten targets & The original training targets and their compressor-rewritten versions (Section~\ref{sec:setup}).\\
Trained models & Full-trained and rewritten-trained: trained on the two banks; each adapter is an \emph{artifact}.\\
Strict grader & The primary lexical grader; it extracts the final answer and compares it with the reference.\\
Composite grader & Post hoc: Math-Verify for arithmetic, strict with the repaired extractor for multiple choice (Section~\ref{sec:grader}).\\
Allocations & \emph{Fixed-example}: one pass over the 6,000 pairs (750 updates for either bank). \emph{Source-quota} (primary): extra passes per source until each source reaches the larger of its full and rewritten supervised-token counts, which gives the rewritten bank more updates.\\
v29 grader & A secondary lexical grader that credits only a final answer designated on the last line, used as a contrast case (Table~\ref{tab:disagreement}).\\
Human-calibrated acceptance & Acceptance in which each response receives the human-labeled correct rate of its cell (model $\times$ policy group $\times$ joint decision of strict and v29; estimators in Section~\ref{sec:grader}). Reported as a sensitivity analysis.\\
Trigger rule & Pre-specified: if the strict grader's weighted error on an untouched policy group exceeds 0.07, human-calibrated H2 and H3 become co-primary for that model (Section~\ref{sec:inference}).\\
Verdict labels & SUPPORT: the hypothesis is confirmed. FAIL: its opposite is confirmed. INCONCLUSIVE: neither. Each comes from a Holm family of claims at $\alpha=0.05$ and is used only for the two pre-specified families at decode seed 17 (Section~\ref{sec:inference}).\\
\bottomrule
\end{tabular}
\end{table}

%% file: tables/seed-absolute.tex
\begin{table}[htbp]
\caption{The four primary policies at each decode seed, listed as seed 17 / 101 / 202 (4,462 questions, equal weight over the four held-out sets; trained policies average three artifacts; post hoc). ``Strict'' and ``Repaired'' are acceptance under the strict grader and under strict with the repaired multiple-choice extractor of Appendix~\ref{app:graderrules}. ``Tokens'' are mean total tokens per question, ``Cap'' the share of responses that reach the 4,096-token cap and ``Disagree'' the share of responses on which strict and v29 differ (both in \%).}\label{tab:seedabs}
\centering\scriptsize\setlength{\tabcolsep}{3pt}
\begin{tabular}{@{}llccccc@{}}
\toprule
Model & Policy & Strict & Repaired & Tokens & Cap (\%) & Disagree (\%)\\\midrule
Phi & full-trained & 0.623 / 0.682 / 0.642 & 0.625 / 0.684 / 0.643 & 259 / 339 / 253 & 1.0 / 1.5 / 1.4 & 2.7 / 4.2 / 2.6\\
 & rewritten-trained & 0.830 / 0.831 / 0.824 & 0.830 / 0.831 / 0.824 & 205 / 205 / 222 & 0.1 / 0.0 / 0.1 & 3.4 / 2.6 / 2.9\\
 & untouched, concise & 0.799 / 0.856 / 0.801 & 0.829 / 0.873 / 0.823 & 762 / 841 / 781 & 1.4 / 1.0 / 1.2 & 38.6 / 41.1 / 39.4\\
 & untouched, reasoning & 0.881 / 0.906 / 0.888 & 0.890 / 0.910 / 0.897 & 994 / 1,067 / 1,020 & 1.4 / 1.7 / 1.4 & 36.4 / 36.9 / 36.5\\\midrule
Qwen & full-trained & 0.733 / 0.688 / 0.713 & 0.733 / 0.688 / 0.713 & 803 / 424 / 642 & 2.2 / 0.7 / 1.2 & 0.4 / 0.1 / 0.2\\
 & rewritten-trained & 0.801 / 0.792 / 0.813 & 0.801 / 0.792 / 0.813 & 293 / 261 / 294 & 0.6 / 0.6 / 0.7 & 0.1 / 0.0 / 0.0\\
 & untouched, concise & 0.804 / 0.782 / 0.810 & 0.804 / 0.782 / 0.810 & 354 / 370 / 357 & 2.0 / 2.0 / 1.8 & 0.6 / 1.0 / 1.0\\
 & untouched, reasoning & 0.833 / 0.831 / 0.841 & 0.835 / 0.832 / 0.842 & 583 / 596 / 609 & 3.6 / 4.6 / 3.9 & 1.3 / 2.6 / 1.4\\\midrule
SmolLM3 & full-trained & 0.728 / 0.743 / 0.714 & 0.728 / 0.743 / 0.715 & 604 / 496 / 599 & 0.1 / 0.1 / 0.1 & 1.1 / 1.0 / 0.8\\
 & rewritten-trained & 0.803 / 0.802 / 0.806 & 0.803 / 0.802 / 0.806 & 492 / 502 / 445 & 0.0 / 0.0 / 0.0 & 0.4 / 0.7 / 0.4\\
 & untouched, concise & 0.592 / 0.713 / 0.649 & 0.829 / 0.817 / 0.832 & 209 / 215 / 219 & 0.0 / 0.0 / 0.0 & 24.9 / 14.5 / 27.7\\
 & untouched, reasoning & 0.793 / 0.804 / 0.799 & 0.799 / 0.811 / 0.806 & 396 / 391 / 398 & 0.0 / 0.0 / 0.0 & 22.9 / 21.8 / 22.3\\
\bottomrule
\end{tabular}
\end{table}

%% file: tables/seed-across.tex
\begin{table}[htbp]
\caption{Across-seed summaries of the three decode seeds (17, 101, 202; strict grader unless marked; post hoc). ``Range'' is the smallest and largest of the three per-seed estimates. The $t$ interval is a 95\% interval over the three per-seed estimates with 2 degrees of freedom. The two-way bootstrap resamples questions and, in each replicate, draws one resample of the three seeds that is applied to all questions. With three seeds both intervals are rough: the $t$ interval rests on two degrees of freedom, and a resample of three seeds can contain one seed three times. The last column is the range with the repaired multiple-choice extractor.}\label{tab:seedacross}
\centering\footnotesize\setlength{\tabcolsep}{4pt}
\begin{tabular}{@{}llcccc@{}}
\toprule
 & & Range & $t$ interval, 2 df & Two-way bootstrap & Range, repaired\\\midrule
$R_1$ & Phi & [0.496, 0.683] & [0.359, 0.823] & [0.502, 0.678] & [0.498, 0.684]\\
 & Qwen & [0.334, 0.533] & [0.171, 0.675] & [0.338, 0.528] & [0.334, 0.533]\\
 & SmolLM3 & [0.659, 0.938] & [0.422, 1.136] & [0.663, 0.932] & [0.659, 0.938]\\\midrule
$C$ & Phi & [0.251, 0.276] & [0.231, 0.293] & [0.250, 0.276] & [0.256, 0.283]\\
 & Qwen & [0.694, 0.831] & [0.592, 0.972] & [0.698, 0.854] & [0.694, 0.831]\\
 & SmolLM3 & [1.640, 2.074] & [1.253, 2.383] & [1.646, 2.060] & [2.104, 2.439]\\\midrule
$D_a$ (pp) & Phi & [$-9.9$, $-8.4$] & [$-11.1$, $-7.4$] & [$-10.7$, $-7.7$] & [$-9.9$, $-8.4$]\\
 & Qwen & [$-7.7$, $-6.3$] & [$-9.1$, $-5.2$] & [$-8.8$, $-5.6$] & [$-7.7$, $-6.3$]\\
 & SmolLM3 & [$-8.2$, $-7.9$] & [$-8.4$, $-7.7$] & [$-9.4$, $-6.8$] & [$-8.2$, $-7.9$]\\\midrule
$D_s$ (pp) & Phi & [$+4.8$, $+14.6$] & [$-2.6$, $+24.9$] & [$+5.2$, $+15.7$] & [$+1.4$, $+9.8$]\\
 & Qwen & [$+6.9$, $+9.9$] & [$+3.6$, $+12.2$] & [$+6.0$, $+10.1$] & [$+6.9$, $+9.9$]\\
 & SmolLM3 & [$+25.9$, $+50.1$] & [$+8.3$, $+68.8$] & [$+26.5$, $+49.5$] & [$+2.6$, $+5.1$]\\\midrule
$D_3$ (pp) & Phi & [$+22.4$, $+25.8$] & [$+20.0$, $+28.6$] & [$+22.3$, $+26.1$] & [$+22.6$, $+26.4$]\\
 & Qwen & [$+10.0$, $+14.2$] & [$+7.0$, $+17.7$] & [$+10.1$, $+14.4$] & [$+10.2$, $+14.4$]\\
 & SmolLM3 & [$+6.1$, $+8.5$] & [$+3.9$, $+10.2$] & [$+5.5$, $+8.6$] & [$+6.8$, $+9.1$]\\
\bottomrule
\end{tabular}
\end{table}

%% file: tables/recapture.tex
\begin{table}[htbp]
\caption{Same-seed recaptures against decode seeds (post hoc, amendments a013 and a015). For each untouched control, the difference between its two card-sampler captures at decode seed 17 (14 November minus 25/28 October for Phi and SmolLM3, 18 minus 7 November for Qwen; identical rendered prompts and sampling settings for every question) with a 95\% paired question-bootstrap interval, beside the largest absolute difference between decode seeds 17, 101 and 202 of the matching common-sampler control. Strict acceptance in pp; tokens are mean total tokens per question; sets weighted equally. The last column is the largest ratio of the same-seed to the largest between-seed difference over the seven quantities of the amendment (strict and composite acceptance, strict acceptance by domain, mean tokens, both TPCs); the reading fixed in the amendment calls a ratio below 1/3 ``mostly not run-to-run variation''. Phi's 3.63 is its reasoning-prompt arithmetic acceptance, which moves by $-0.3$\,pp at the same seed and by at most 0.1\,pp between seeds; its other six ratios are at most 0.18.}\label{tab:recapture}
\centering\footnotesize\setlength{\tabcolsep}{3pt}
\begin{tabular}{@{}lrcccccccc@{}}
\toprule
 & Token- & \multicolumn{2}{c}{Strict acceptance (pp)} & \multicolumn{2}{c}{Mean tokens} & \multicolumn{2}{c}{TPC (strict)} & Max\\\cmidrule(lr){3-4}\cmidrule(lr){5-6}\cmidrule(lr){7-8}
Control & identical & same seed & between & same seed & between & same seed & between & ratio\\\midrule
Phi, concise & 1,804 & $-0.5$ [$-1.3$, $+0.3$] & 5.7 & $-1$ [$-15$, $+13$] & 79 & $+5$ [$-16$, $+25$] & 30 & 0.15\\
Phi, reasoning & 2,462 & $-0.1$ [$-0.7$, $+0.4$] & 2.5 & $-9$ [$-20$, $+1$] & 73 & $-9$ [$-24$, $+6$] & 49 & 3.63\\
Qwen, concise & 3,995 & $-0.1$ [$-0.4$, $+0.3$] & 2.9 & $-2$ [$-11$, $+8$] & 16 & $-2$ [$-15$, $+11$] & 34 & 0.12\\
Qwen, reasoning & 3,675 & $+0.1$ [$-0.4$, $+0.7$] & 1.0 & $+3$ [$-11$, $+18$] & 26 & $+2$ [$-18$, $+23$] & 24 & 0.17\\
SmolLM3, concise & 3,960 & $+0.1$ [$-0.3$, $+0.5$] & 12.2 & $0$ [$0$, $+1$] & 10 & $0$ [$-3$, $+3$] & 51 & 0.15\\
SmolLM3, reasoning & 3,218 & $-0.1$ [$-0.7$, $+0.6$] & 1.1 & $0$ [$-1$, $+2$] & 7 & $+1$ [$-3$, $+5$] & 14 & 0.28\\
\bottomrule
\end{tabular}
\end{table}

%% file: tables/per-request.tex
\begin{table}[htbp]
\caption{Shared against per-request decode seeds (post hoc, amendment a014). Each policy captured on all 4,462 questions with one seed value passed with every request (17, 101, 202) and with a seed drawn per request from base values P1--P3. Strict and composite acceptance; mean total tokens per question; sets weighted equally. Each cell gives the shared-seed value (seeds 17, 101, 202 for runs 1--3), then the per-request value (P1--P3). Range: largest minus smallest of the three runs. Largest per-request pair: the per-request pairwise difference in strict acceptance farthest from zero (pp), with its 95\% paired question-bootstrap interval. Phi and Qwen are the seed-17 full-trained artifacts; SmolLM3 is the untouched concise control (thinking OFF).}\label{tab:perreq}
\centering\footnotesize\setlength{\tabcolsep}{3pt}
\begin{tabular}{@{}lccccc@{}}
\toprule
Policy & Run 1 & Run 2 & Run 3 & Range & Largest per-request pair\\\midrule
\multicolumn{6}{@{}l}{\emph{Strict acceptance}}\\
Phi, full-trained & 0.625 / 0.659 & 0.690 / 0.654 & 0.646 / 0.653 & 0.065 / 0.007 & $-0.7$ [$-2.3$, $+0.9$]\\
Qwen, full-trained & 0.729 / 0.706 & 0.692 / 0.689 & 0.717 / 0.700 & 0.037 / 0.017 & $-1.7$ [$-3.1$, $-0.3$]\\
SmolLM3, untouched concise & 0.592 / 0.737 & 0.713 / 0.736 & 0.649 / 0.749 & 0.122 / 0.013 & $+1.3$ [$-0.1$, $+2.8$]\\\midrule
\multicolumn{6}{@{}l}{\emph{Composite acceptance}}\\
Phi, full-trained & 0.628 / 0.662 & 0.692 / 0.658 & 0.648 / 0.656 & 0.064 / 0.007 & \\
Qwen, full-trained & 0.731 / 0.708 & 0.694 / 0.691 & 0.719 / 0.701 & 0.037 / 0.016 & \\
SmolLM3, untouched concise & 0.833 / 0.823 & 0.819 / 0.821 & 0.838 / 0.829 & 0.019 / 0.008 & \\\midrule
\multicolumn{6}{@{}l}{\emph{Mean tokens}}\\
Phi, full-trained & 195 / 244 & 262 / 245 & 191 / 252 & 71 / 8 & \\
Qwen, full-trained & 810 / 584 & 525 / 593 & 687 / 586 & 285 / 10 & \\
SmolLM3, untouched concise & 209 / 218 & 215 / 216 & 219 / 218 & 10 / 2 & \\
\bottomrule
\end{tabular}
\end{table}

%% file: tables/card-matched.tex
\begin{table}[t]
\centering
\caption{Card samplers applied to all four policies of Phi and SmolLM3 at decode seed 17 (SmolLM3's card names temperature and top-$p$ only, so its presence penalty of 1.5 remains; strict grader; 95\% question-bootstrap intervals, conditional on the seed). Trained policies are the seed-17 artifacts. ``Card'' puts all four policies at the model-card sampler; ``card, repaired'' adds the repaired multiple-choice extractor of Appendix~\ref{app:graderrules}. Acceptance is listed for the full-trained, rewritten-trained, untouched concise and untouched reasoning policies. $D_a$, $D_s$ and $D_3$ are in percentage points.}
\label{tab:cardmatched}
\small
\setlength{\tabcolsep}{3.5pt}
\resizebox{\textwidth}{!}{%
\begin{tabular}{@{}llccccc@{}}
\toprule
Model & Sampler & Acceptance & $C$ & $D_a$ & $D_s$ & $D_3$\\
\midrule
Phi & common & .625 / .833 / .799 / .881 & 0.260 [0.251, 0.270] & $-8.5$ [$-10.2$, $-6.8$] & $+15.3$ [$+12.9$, $+17.5$] & $+25.6$ [$+24.1$, $+27.1$]\\
 & card & .688 / .850 / .823 / .896 & 0.236 [0.228, 0.244] & $-6.9$ [$-8.4$, $-5.3$] & $+12.4$ [$+10.2$, $+14.6$] & $+20.8$ [$+19.3$, $+22.2$]\\
 & card, repaired & .690 / .850 / .852 / .904 & 0.244 [0.237, 0.252] & $-6.9$ [$-8.4$, $-5.3$] & $+6.6$ [$+4.6$, $+8.6$] & $+21.4$ [$+20.0$, $+22.8$]\\
\midrule
SmolLM3 & common & .733 / .802 / .592 / .793 & 1.74 [1.69, 1.80] & $-8.2$ [$-10.1$, $-6.4$] & $+50.3$ [$+48.0$, $+52.5$] & $+6.1$ [$+4.6$, $+7.5$]\\
 & card & .783 / .828 / .615 / .792 & 1.71 [1.66, 1.76] & $-5.6$ [$-7.3$, $-3.8$] & $+48.2$ [$+46.0$, $+50.4$] & $+0.9$ [$-0.5$, $+2.4$]\\
 & card, repaired & .783 / .828 / .839 / .800 & 2.34 [2.28, 2.39] & $-5.6$ [$-7.3$, $-3.8$] & $+3.4$ [$+2.0$, $+4.9$] & $+1.8$ [$+0.3$, $+3.2$]\\
\bottomrule
\end{tabular}}
\end{table}

%% file: tables/reconciliation.tex
\begin{table}[htbp]
\caption{Worked reconciliation of the three estimates of the strict grader's error on SmolLM3's untouched concise answers (4,462 responses at decode seed 17). A calibration cell is the joint decision of strict and v29; a sub-cell also fixes the strict decision and the question type. ``Labels'' are decided labels / labels marked correct, listed per sub-cell; per calibration cell the original sample has 3, 3 and 10 labels for this policy, and the disagree cells of the other SmolLM3 policy groups have 5 to 10. A strict error is a rejected response that is marked correct; no accepted response of this policy is marked incorrect. The estimators differ in the labels they use and in whether the labels are pooled within a cell or within a sub-cell.}\label{tab:reconcile}
\centering\footnotesize\setlength{\tabcolsep}{4pt}
\begin{tabular}{@{}lllrccc@{}}
\toprule
 & & & & \multicolumn{2}{c}{Labels (decided / correct)} & Strict errors\\\cmidrule(lr){5-6}
Cell & Strict & Question type & Responses & original & all primary-rater & among all labels\\\midrule
both accept & accept & arithmetic & 1,396 & 2 / 2 & 27 / 27 & 0\\
 & accept & multiple choice & 763 & 1 / 1 & 24 / 24 & 0\\
both reject & reject & arithmetic & 410 & 1 / 0 & 17 / 0 & 0\\
 & reject & multiple choice & 817 & 2 / 1 & 32 / 21 & 21\\
disagree & reject & multiple choice & 559 & 3 / 3 & 21 / 21 & 21\\
 & accept & arithmetic & 511 & 7 / 7 & 25 / 25 & 0\\
 & accept & multiple choice & 6 & 0 / 0 & 0 / 0 & --\\\midrule
All & & & 4,462 & 16 / 14 & 146 / 118 & 42\\\midrule
\multicolumn{7}{@{}p{0.97\linewidth}@{}}{\textbf{0.164}: original labels, pooled within cells (equal to the pre-specified inverse-probability weighting). Both-reject cell: 1 error in 3 labels, $\tfrac13\times1{,}227=409.0$ responses. Disagree cell: 3 errors in 10 labels, $\tfrac{3}{10}\times1{,}076=322.8$. Sum $731.8/4{,}462=0.164$.}\\[2pt]
\multicolumn{7}{@{}p{0.97\linewidth}@{}}{\textbf{0.228}: all primary-rater labels, pooled within cells. $\tfrac{21}{49}\times1{,}227=525.9$ and $\tfrac{21}{46}\times1{,}076=491.2$. Sum $1{,}017.1/4{,}462=0.228$.}\\[2pt]
\multicolumn{7}{@{}p{0.97\linewidth}@{}}{\textbf{0.245}: all primary-rater labels, post-stratified by sub-cell. $\tfrac{21}{32}\times817=536.2$ and $\tfrac{21}{21}\times559=559.0$; the unlabeled sub-cell of 6 responses takes its cell's correct rate (1.0) and adds no error. Sum $1{,}095.2/4{,}462=0.245$; over the 2,145 multiple-choice responses, $1{,}095.2/2{,}145=0.511$. The original labels alone, post-stratified, give $(\tfrac12\times817+\tfrac33\times559)/4{,}462=0.217$.}\\
\bottomrule
\end{tabular}
\end{table}

%% file: tables/calibration-intervals.tex
\begin{table}[htbp]
\caption{Error of the strict grader against blinded human labels on held-out responses, all generated at decode seed 17 (the weighted rate at which its accept/reject decision differs from the human label), by model and policy group. \emph{Original}: 246 labels by one rater, inverse-probability weighted, with a 95\% interval from resampling labels (the pre-specified calibration), decided labels in parentheses; intervals of [0, 0] are degenerate and do not express certainty. \emph{Enlarged}: all primary-rater labels, post-stratified (Appendix~\ref{app:labels}), with three 95\% intervals. ``Design-based'' resamples the labels within each sampling sub-cell; it has no width in a sub-cell whose labels all agree, so [0.000, 0.000] expresses the absence of observed disagreement, not certainty. ``Smoothed'' replaces the resample by a Jeffreys draw in those sub-cells. ``Jeffreys'' is the interval of the enlarged-set procedure (Jeffreys draws in every sub-cell). In the last two, a lower end above the point estimate is an effect of the prior. An enlarged-set value can be above zero although no label of the group is misgraded (Phi rewritten-trained, 0.004; Table~\ref{tab:errtypes}), because a sub-cell that received no labels takes the pooled rate of its cell. For SmolLM3's untouched policies the enlarged-set error is also given by question type.}\label{tab:calintervals}
\centering\scriptsize\setlength{\tabcolsep}{3pt}
\begin{tabular}{@{}llcrcccc@{}}
\toprule
 & & Original & \multicolumn{5}{c}{Enlarged}\\\cmidrule(lr){3-3}\cmidrule(l){4-8}
Model & Policy group & error [interval] (decided) & Decided & Error & Design-based & Smoothed & Jeffreys\\\midrule
Phi & rewritten-trained & 0.000 [0, 0] (22) & 50 & 0.004 & [0.004, 0.004] & [0.039, 0.268] & [0.038, 0.261]\\
 & full-trained & 0.008 [0, 0.021] (22) & 43 & 0.032 & [0.003, 0.077] & [0.048, 0.266] & [0.057, 0.261]\\
 & untouched concise & 0.031 [0, 0.078] (37) & 87 & 0.033 & [0.018, 0.055] & [0.030, 0.209] & [0.035, 0.214]\\
 & untouched reasoning & 0.057 [0, 0.113] (32) & 32 & 0.027 & [0.005, 0.049] & [0.037, 0.263] & [0.038, 0.267]\\\midrule
Qwen & rewritten-trained & 0.000 [0, 0] (20) & 36 & 0.000 & [0.000, 0.000] & [0.021, 0.244] & [0.021, 0.214]\\
 & full-trained & 0.001 [0, 0.002] (19) & 51 & 0.002 & [0.001, 0.002] & [0.017, 0.254] & [0.021, 0.211]\\
 & untouched concise & 0.001 [0, 0.003] (22) & 22 & 0.001 & [0.000, 0.003] & [0.017, 0.340] & [0.016, 0.333]\\
 & untouched reasoning & 0.004 [0, 0.008] (22) & 22 & 0.004 & [0.001, 0.008] & [0.018, 0.364] & [0.018, 0.356]\\\midrule
SmolLM3 & rewritten-trained & 0.000 [0, 0] (9) & 34 & 0.000 & [0.000, 0.000] & [0.022, 0.293] & [0.024, 0.244]\\
 & full-trained & 0.002 [0, 0.006] (9) & 44 & 0.001 & [0.001, 0.001] & [0.013, 0.226] & [0.016, 0.159]\\
 & untouched concise & \textbf{0.164} [0.024, 0.328] (16) & 146 & \textbf{0.245} & [0.217, 0.274] & [0.221, 0.294] & [0.220, 0.292]\\
 & \quad multiple choice & & & 0.511 & [0.451, 0.570] & [0.444, 0.578] & \\
 & \quad arithmetic & & & 0.000 & [0.000, 0.000] & [0.001, 0.067] & \\
 & untouched reasoning & 0.069 [0, 0.207] (16) & 85 & 0.087 & [0.053, 0.121] & [0.071, 0.188] & [0.074, 0.191]\\
 & \quad multiple choice & & & 0.065 & [0.008, 0.122] & [0.032, 0.226] & \\
 & \quad arithmetic & & & 0.107 & [0.058, 0.155] & [0.074, 0.221] & \\
\bottomrule
\end{tabular}
\end{table}

%% file: tables/permodel.tex
\begin{table}[t]
\caption{What each policy delivers on the 4,462 held-out questions under the pre-specified recipe. Each cell gives acceptance / mean total tokens per question (prompt included) / tokens per accepted answer (TPC), under the strict grader and, in the second row of each model, under the composite grader (Math-Verify for arithmetic, strict with the repaired extractor for multiple choice; post hoc, Section~\ref{sec:grader}). Source-quota allocation, common sampler, decode seed 17; trained policies average three artifacts. Table~\ref{tab:absolute} adds the other endpoints.}\label{tab:permodel}
\centering\small
\begin{tabular}{@{}lcccc@{}}
\toprule
 & \multicolumn{2}{c}{Trained} & \multicolumn{2}{c}{Untouched}\\\cmidrule(lr){2-3}\cmidrule(l){4-5}
Model, grader & full-trained & rewritten-trained & concise prompt & reasoning prompt\\\midrule
Phi-4-mini-reasoning, strict & 0.623 / 259 / 416 & 0.830 / 205 / 247 & 0.799 / 762 / 953 & 0.881 / 994 / 1,128\\
\quad composite & 0.626 / 259 / 414 & 0.829 / 205 / 247 & 0.836 / 762 / 912 & 0.899 / 994 / 1,106\\
Qwen3.5-2B, strict & 0.733 / 803 / 1,096 & 0.801 / 293 / 366 & 0.804 / 354 / 440 & 0.833 / 583 / 699\\
\quad composite & 0.735 / 803 / 1,093 & 0.804 / 293 / 364 & 0.809 / 354 / 437 & 0.841 / 583 / 693\\
SmolLM3-3B, strict & 0.728 / 604 / 830 & 0.803 / 492 / 613 & 0.592 / 209 / 352 & 0.793 / 396 / 500\\
\quad composite & 0.730 / 604 / 828 & 0.803 / 492 / 613 & 0.833 / 209 / 250 & 0.841 / 396 / 471\\
\bottomrule
\end{tabular}
\end{table}

%% file: tables/heldout-absolute.tex
\begin{table}[htbp]
\caption{Acceptance of the four primary policies under the two other endpoints (4,462 questions, equal weight over the four sets; decode seed 17; trained rows average three artifacts): human-calibrated (original 246-label calibration, Section~\ref{sec:grader}) / v29 grader. Strict and composite acceptance, tokens and TPC are in Table~\ref{tab:permodel}.}\label{tab:absolute}
\centering\small
\begin{tabular}{@{}lcccc@{}}
\toprule
Model & Full-trained & Rewritten-trained & Untouched concise & Untouched reasoning\\\midrule
Phi-4-mini & 0.619 / 0.599 & 0.830 / 0.797 & 0.799 / 0.445 & 0.924 / 0.527\\
Qwen3.5-2B & 0.732 / 0.729 & 0.801 / 0.800 & 0.803 / 0.798 & 0.829 / 0.821\\
SmolLM3-3B & 0.726 / 0.717 & 0.803 / 0.799 & 0.818 / 0.614 & 0.865 / 0.572\\
\bottomrule
\end{tabular}
\end{table}

%% file: tables/confirmatory-sensitivity.tex
\begin{table}[htbp]
\caption{The quantities of Table~\ref{tab:heldout} under the two other endpoints (4,462 questions; source-quota allocation, common sampler, decode seed 17; trained values average three fixed artifacts; pp for $D_a$, $D_s$ and $D_3$; brackets are descriptive two-sided 95\% paired-bootstrap intervals). The human-calibrated block uses the original 246-label calibration and is a sensitivity analysis; its intervals understate the uncertainty (Section~\ref{sec:grader}). Its verdicts, from the separate human-calibrated Holm family, are in Table~\ref{tab:claims}; they equal the strict verdicts except that Phi's H2 is INCONCLUSIVE. $^\ast$The pre-specified trigger fired for SmolLM3, which made its human-calibrated H2 and H3 claims co-primary in the pre-specified plan. The v29 block illustrates grader dependence and was not tested.}\label{tab:heldoutsens}
\centering\small
\begin{tabular}{@{}llccc@{}}
\toprule
Endpoint & Quantity & Phi-4-mini-reasoning & Qwen3.5-2B & SmolLM3-3B$^\ast$\\\midrule
Human-calibrated & $R_1$ & 0.590 [0.565, 0.617] & 0.333 [0.321, 0.346] & 0.737 [0.722, 0.751]\\
 & $C$ & 0.259 [0.246, 0.271] & 0.830 [0.785, 0.878] & 2.406 [2.101, 2.927]\\
 & $D_a$ & $-6.4$ [$-9.6$, $-1.6$] & $-7.3$ [$-9.2$, $-5.5$] & $-13.6$ [$-24.7$, $-6.7$]\\
 & $D_s$ & $+12.5$ [$+9.8$, $+15.5$] & $+6.9$ [$+5.4$, $+8.4$] & $+10.6$ [$-14.1$, $+24.4$]\\
 & $D_3$ & $+30.5$ [$+26.3$, $+35.1$] & $+9.8$ [$+8.6$, $+11.0$] & $+13.9$ [$+6.1$, $+27.2$]\\
\midrule
v29 & $R_1$ & 0.595 [0.570, 0.622] & 0.332 [0.320, 0.345] & 0.732 [0.718, 0.746]\\
 & $C$ & 0.150 [0.144, 0.157] & 0.825 [0.780, 0.874] & 1.816 [1.762, 1.871]\\
 & $D_a$ & $+42.0$ [$+39.7$, $+44.4$] & $-6.4$ [$-8.3$, $-4.5$] & $+13.8$ [$+11.5$, $+16.1$]\\
 & $D_s$ & $+28.4$ [$+25.9$, $+30.8$] & $+6.9$ [$+5.4$, $+8.4$] & $+23.1$ [$+21.2$, $+25.0$]\\
 & $D_3$ & $-7.2$ [$-9.0$, $-5.4$] & $+9.2$ [$+8.0$, $+10.4$] & $-14.5$ [$-16.1$, $-13.0$]\\
\bottomrule
\end{tabular}
\end{table}

%% file: tables/fixed-example.tex
\begin{table}[htbp]
\caption{The fixed-example allocation beside the source-quota allocation (pre-specified recipe; strict grader, 4,462 questions, common sampler, decode seed 17; means of three artifacts with 95\% paired-bootstrap intervals). Under the fixed-example allocation both banks receive 750 updates; under source quota the full bank receives 793--794 updates and the rewritten bank 1,156--1,182 (Table~\ref{tab:provenance}). Each quantity is computed within its allocation against the same untouched controls. $D_a$, $D_s$ and $D_3$ are in percentage points. The last two rows split the fixed-example $R_1$ into the ratio of mean tokens and the ratio of strict acceptance.}\label{tab:fixedexample}
\centering\footnotesize\setlength{\tabcolsep}{4pt}
\begin{tabular}{@{}lccc@{}}
\toprule
 & Phi & Qwen & SmolLM3\\\midrule
Source quota: $R_1$ & 0.594 [0.570, 0.621] & 0.334 [0.321, 0.347] & 0.739 [0.725, 0.753]\\
Fixed example: $R_1$ & 0.454 [0.433, 0.476] & 0.325 [0.312, 0.338] & 0.816 [0.801, 0.832]\\
\quad by training seed (17 / 42 / 73) & 0.488 / 0.423 / 0.456 & 0.315 / 0.329 / 0.330 & 0.814 / 0.824 / 0.811\\\midrule
Source quota: $C$ & 0.259 [0.251, 0.267] & 0.831 [0.786, 0.879] & 1.740 [1.690, 1.789]\\
Fixed example: $C$ & 0.326 [0.315, 0.338] & 0.864 [0.816, 0.915] & 1.724 [1.676, 1.771]\\
\quad by training seed (17 / 42 / 73) & 0.330 / 0.323 / 0.326 & 0.854 / 0.868 / 0.871 & 1.710 / 1.742 / 1.720\\\midrule
Source quota: $D_a$ & $-8.4$ [$-10.0$, $-6.9$] & $-7.5$ [$-9.4$, $-5.7$] & $-7.9$ [$-9.5$, $-6.2$]\\
Fixed example: $D_a$ & $-11.8$ [$-13.4$, $-10.2$] & $-9.2$ [$-11.0$, $-7.3$] & $-9.0$ [$-10.7$, $-7.3$]\\
Source quota: $D_s$ & $+14.6$ [$+12.4$, $+16.8$] & $+6.9$ [$+5.4$, $+8.4$] & $+50.1$ [$+48.0$, $+52.2$]\\
Fixed example: $D_s$ & $+11.4$ [$+9.3$, $+13.6$] & $+6.3$ [$+4.7$, $+7.8$] & $+48.1$ [$+46.0$, $+50.2$]\\
Source quota: $D_3$ & $+25.8$ [$+24.4$, $+27.1$] & $+10.0$ [$+8.9$, $+11.2$] & $+6.5$ [$+5.2$, $+7.8$]\\
Fixed example: $D_3$ & $+23.7$ [$+22.4$, $+25.1$] & $+12.3$ [$+11.1$, $+13.5$] & $+7.1$ [$+5.8$, $+8.5$]\\\midrule
Fixed example: strict acceptance, full / rewritten & 0.644 / 0.797 & 0.710 / 0.790 & 0.722 / 0.787\\
Fixed example: mean tokens, full / rewritten & 441 / 248 & 832 / 300 & 537 / 478\\
Fixed example: token ratio, rewritten/full & 0.563 [0.540, 0.587] & 0.361 [0.347, 0.375] & 0.890 [0.879, 0.901]\\
Fixed example: acceptance ratio, full/rewritten & 0.807 [0.794, 0.821] & 0.899 [0.886, 0.912] & 0.917 [0.904, 0.931]\\
\bottomrule
\end{tabular}
\end{table}

%% file: tables/heldout-disagreement.tex
\begin{table}[htbp]
\caption{Disagreement between the strict and v29 graders on all 187,404 primary held-out responses (no human labels involved). ``Strict only'': strict accepts and v29 rejects; ``v29 only'': the reverse.}\label{tab:disagreement}
\centering\small
\begin{tabular}{llrrr}
\toprule
Model & Policies & Responses & Strict only & v29 only\\\midrule
Phi-4-mini & untouched & 8,924 & 37.1\% & 1.0\%\\
 & trained & 53,544 & 6.1\% & 0.2\%\\
\midrule
Qwen3.5-2B & untouched & 8,924 & 1.0\% & 0.0\%\\
 & trained & 53,544 & 0.2\% & 0.0\%\\
\midrule
SmolLM3-3B & untouched & 8,924 & 17.6\% & 6.5\%\\
 & trained & 53,544 & 1.1\% & 0.0\%\\
\bottomrule
\end{tabular}
\end{table}

%% file: tables/grader-validation.tex
\begin{table}[htbp]
\caption{Grader validation on development-panel responses (decode seed 17) against consensus labels (author adjudication, checked by an independent second rater). Error is the inverse-probability-weighted rate at which each grader's accept/reject decision differs from the adjudicated label, over all responses in the recipient/policy group. Disagreement counts are labeled items, not prevalence.}\label{tab:panelgrader}
\centering\small
\begin{tabular}{lrrrr}
\toprule
Model / policy group & Disagreements labeled & Sided with strict & v29 error & Strict error\\\midrule
Phi untouched concise & 40 & 39 & 0.450 & 0.091\\
Phi untouched reasoning & 15 & 15 & 0.397 & 0.051\\
Phi rewritten-trained & 15 & 14 & 0.103 & 0.007\\
Phi full-trained & 10 & 9 & 0.050 & 0.006\\
Phi, all families & 80 & 77 & 0.147 & 0.020\\\midrule
Qwen, all families & 10 & 8 & 0.026 & 0.022\\
\bottomrule
\end{tabular}
\end{table}

%% file: tables/provenance.tex
\begin{table}[htbp]
\caption{Training schedule and software. Update counts are the same for the pre-specified recipe and the alternative recipe. Token-quartile checkpoints are saved at the first complete update at which the cumulative number of supervised tokens reaches 25\%, 50\%, 75\% and 100\% of the run's total, so they are not at quarters of the update count; the steps listed are those of the alternative-recipe runs, and the tuning-study runs follow the same rule.}\label{tab:provenance}
\centering\footnotesize\setlength{\tabcolsep}{4pt}
\begin{tabular}{@{}p{0.30\linewidth}p{0.21\linewidth}p{0.21\linewidth}p{0.21\linewidth}@{}}
\toprule
 & Phi & Qwen & SmolLM3\\\midrule
Updates, fixed-example, either bank & 750 & 750 & 750\\
Updates, source-quota, full bank & 793 & 794 & 793\\
Updates, source-quota, rewritten bank & 1,168 & 1,182 & 1,156\\
Token-quartile steps, full bank & 253, 520, 653, 793 & 247, 505, 650, 794 & 253, 519, 653, 793\\
Token-quartile steps, rewritten bank & 241, 482, 790, 1,168 & 239, 479, 790, 1,182 & 241, 482, 787, 1,156\\\midrule
Software & \multicolumn{3}{@{}p{0.66\linewidth}@{}}{vLLM 0.27.1+cu129, PyTorch 2.13.0+cu129, Transformers 5.15.1, NumPy 2.2.6}\\
Common sampler & \multicolumn{3}{@{}p{0.66\linewidth}@{}}{temperature 1.0, top-$p$ 0.95, top-$k$ 20, min-$p$ 0, presence penalty 1.5, repetition penalty 1.0, at most 4,096 new tokens, seed 17, one sample per question; the first five values are the thinking-mode setting documented for Qwen3.5}\\
Card samplers (Appendix~\ref{app:card}) & \multicolumn{3}{@{}p{0.66\linewidth}@{}}{Phi: temperature 0.8, top-$p$ 0.95, top-$k$ 50, presence penalty 0. Qwen, non-thinking mode: temperature 1.0, top-$p$ 1.0, top-$k$ 20, presence penalty 2.0. SmolLM3: temperature 0.6, top-$p$ 0.95. Settings not named keep the common values.}\\
Serving & \multicolumn{3}{@{}p{0.66\linewidth}@{}}{BF16 weights through vLLM, prefix caching off, batch 8, native stop tokens}\\
Bootstrap & \multicolumn{3}{@{}p{0.66\linewidth}@{}}{$B=10{,}000$ paired question resamples, NumPy PCG64; seed 20261023 for the robustness-stage analyses}\\
Held-out lists (SHA-256 prefix) & \multicolumn{3}{@{}p{0.66\linewidth}@{}}{GSM8K 1,317 questions, \texttt{e13f1e63}; SVAMP 1,000, \texttt{a06c1e3d}; ARC-Challenge 1,163, \texttt{fd9243f3}; SciQ 982, \texttt{6fa1ba7a}}\\
Frozen analysis code (SHA-256 prefix) & \multicolumn{3}{@{}p{0.66\linewidth}@{}}{confirmatory analysis \texttt{1a578f73}; label analysis \texttt{6569851c}; response assembly \texttt{28b2e6c0}}\\
Hardware & \multicolumn{3}{@{}p{0.66\linewidth}@{}}{one NVIDIA RTX 5090 GPU (32\,GB) for all training and generation}\\
\bottomrule
\end{tabular}
\end{table}

%% file: tables/rerun-details.tex
\begin{table}[htbp]
\caption{Details needed to rerun the captures and to reproduce the label design, taken from the rendered prompts stored with each response and from the run records. Token counts in the first two rows are for one and the same GSM8K question.}\label{tab:rerun}
\centering\footnotesize
\begin{tabular}{@{}>{\raggedright\arraybackslash}p{0.17\linewidth}p{0.80\linewidth}@{}}
\toprule
Item & Detail\\\midrule
Chat template, SmolLM3 & The model's own chat template writes a system block with metadata (a knowledge cutoff, a fixed date, ``23 October 2026'', and ``Reasoning Mode: /think'' or ``/no\_think'') and default instructions. With thinking OFF (\texttt{enable\_thinking=False}) the instruction is one sentence and the template pre-fills an empty think block after the assistant tag. With thinking ON (\texttt{enable\_thinking=True}) the template inserts a long default instruction paragraph about structuring the response into a thought and a solution. The same question renders to 148 prompt tokens with thinking OFF and the concise prompt, and to 328 with thinking ON and the reasoning prompt (the trained policies). This template text, which we did not add, is the source of the 319 against 137 prompt tokens of Appendix~\ref{app:outputonly}.\\[2pt]
Chat template, Phi & No thinking switch. The template's default system line (``Your name is Phi, an AI math expert developed by Microsoft.'') is used. The same question renders to 97 prompt tokens with the concise prompt.\\[2pt]
Chat template, Qwen & Thinking is set through \texttt{enable\_thinking} in the chat template: ON for the trained policies, OFF for the pre-specified untouched controls.\\[2pt]
User prompts & Arithmetic, concise: ``Use the shortest sufficient reasoning, then put the final answer within \texttt{\textbackslash boxed\{\}}.'' followed by the question. Arithmetic, reasoning: ``Please reason step by step, and put your final answer within \texttt{\textbackslash boxed\{\}}.'' followed by the question. The multiple-choice prompts ask for a JSON object with an ``answer'' field (Appendix~\ref{app:prompts}).\\[2pt]
Software, training & Python 3.10.12, PyTorch 2.11.0 (CUDA 12.8), Transformers 5.15.1, PEFT 0.20.0, bitsandbytes 0.50.1, Accelerate 1.14.0, Datasets 5.0.1.\\[2pt]
Software, serving & Python 3.10.12, vLLM 0.27.1, PyTorch 2.13.0, Transformers 5.15.1.\\[2pt]
New labeled items (360) & Drawn at random within the cells below from the decode-seed-17 responses of the primary policies, excluding every response labeled before, with frozen sampling seeds; the second rater (a colleague) is the primary rater of these items. \emph{Packet 1} (150): untouched SmolLM3 with the concise prompt, 50 responses that strict accepts and 50 that it rejects; with the reasoning prompt, 25 and 25. \emph{Packet 2} (60): untouched Phi with the concise prompt, GSM8K and SVAMP only, 30 accepted and 30 rejected. \emph{Packet 3} (150): trained source-quota policies (full and rewritten, the three training seeds pooled), 50 per model: 25 on which strict and v29 disagree, 13 that both accept and 12 that both reject. \emph{Packet 4}: the 146 original items that the second rater had not yet rated. \emph{Packet 5}: the first rater (an author) rates a fixed random half (180) of packets 1 to 3. One consequence: the test set of the repaired extractor contains untouched Phi answers for arithmetic only (packet 2), so it contains no multiple-choice answer of untouched Phi or Qwen.\\[2pt]
Answer-only control & Specified in the first robustness amendment (30 October 2026). One additional artifact per model: learning rate $10^{-5}$, training seed 17, final checkpoint, no checkpoint selection. The rationale is removed from each target; the prompts of the full bank, the canonical final answers, the native prefix and the required empty thinking delimiters are kept. The example exposures of the full bank's source-quota allocation (6,344 examples for Phi), their order and its learning-rate progress are retained, and the loss denominator is recomputed from the supervised answer tokens (no token quota is derived again from the shorter answers). The final checkpoints are at step 793 (Phi), 794 (Qwen) and 793 (SmolLM3).\\
\bottomrule
\end{tabular}
\end{table}